\documentclass[10pt,twocolumn,letterpaper]{article}

\usepackage[pagenumbers]{cvpr}

\usepackage[T1]{fontenc}

\newcommand{\paper}{$\Omega$-GS\xspace}

\usepackage{array}

\newcommand{\omegatablestyle}{%
  \footnotesize
  \setlength{\tabcolsep}{1.25pt}%
  \renewcommand{\arraystretch}{0.96}%
  \setlength{\aboverulesep}{0.3ex}%
  \setlength{\belowrulesep}{0.45ex}%
}
\renewcommand{\topfraction}{0.8}
\renewcommand{\dbltopfraction}{0.85}
\renewcommand{\textfraction}{0.1}

\definecolor{omegaTableGreen}{RGB}{0,137,72}
\newcommand{\best}[1]{{\color{omegaTableGreen}\bfseries\boldmath #1}}

\definecolor{cvprblue}{rgb}{0.21,0.49,0.74}
\usepackage[pagebackref,breaklinks,colorlinks,allcolors=cvprblue]{hyperref}

\def\confName{CVPR}
\def\confYear{2027}
\title{\texorpdfstring{$\Omega$-GS}{Omega-GS}: Learned Directional Culling for 3D Gaussian Splatting}

\author{%
  Ziqi Li\({}^{1}\), Zilong Hu\({}^{2}\), Ruihan Hu\({}^{3}\),
  Ngai Wong\({}^{1}\), Runpeng Wang\({}^{4}\)\\[3pt]
  {\small \({}^{1}\)The University of Hong Kong}\\
  {\small \({}^{2}\)Taiyuan University of Technology}\\
  {\small \({}^{3}\)Harbin Institute of Technology}\\
  {\small \({}^{4}\)Harbin Electric Machinery Company Limited}%
}

\begin{document}
\maketitle
\begin{abstract}
Global pruning speeds up 3D Gaussian Splatting (3DGS) by reducing the set of primitives shared across all views. Yet a primitive that preserves detail in one view may contribute little in another. To save more work through per-view culling, we need to skip primitives that still contribute while limiting quality loss.
We present \paper, which gives each primitive a first-order spherical harmonic gate. The gate defines a cone of viewing directions and skips the primitive before projection when the direction falls outside the cone. Starting from a pruned model, we train soft gates and Gaussian attributes together. A tile-weighted penalty pushes gates closed, and the remaining primitives learn to recover lost contributions. We then switch to hard gates, freeze their parameters, and refine the Gaussian attributes.
In the projection kernel, the gate adds $0.4$--$2.5\%$ to frame time compared with rendering the same subset prepared in advance. At matched 8K rendering speeds (an average $1.50\times$ speedup over the fine-tuned model without gates), \paper achieves $0.50$\,dB higher mean PSNR than further pruning from the same starting point (13 scenes, evaluation resolution). On nine Mip-NeRF 360 scenes, gating high-resolution MaskGaussian models gives a $1.87\times$ speedup at 4K over ungated refits, with a $0.15$\,dB PSNR loss on the original photographs.
With global pruning and HiGS, \paper achieves a speedup of up to $11.9\times$ over unpruned 3DGS on gsplat (evaluation resolution).
\end{abstract}
    
\section{Introduction}
\label{sec:intro}

\begin{figure}[t]
  \centering
  \includegraphics[width=\linewidth]{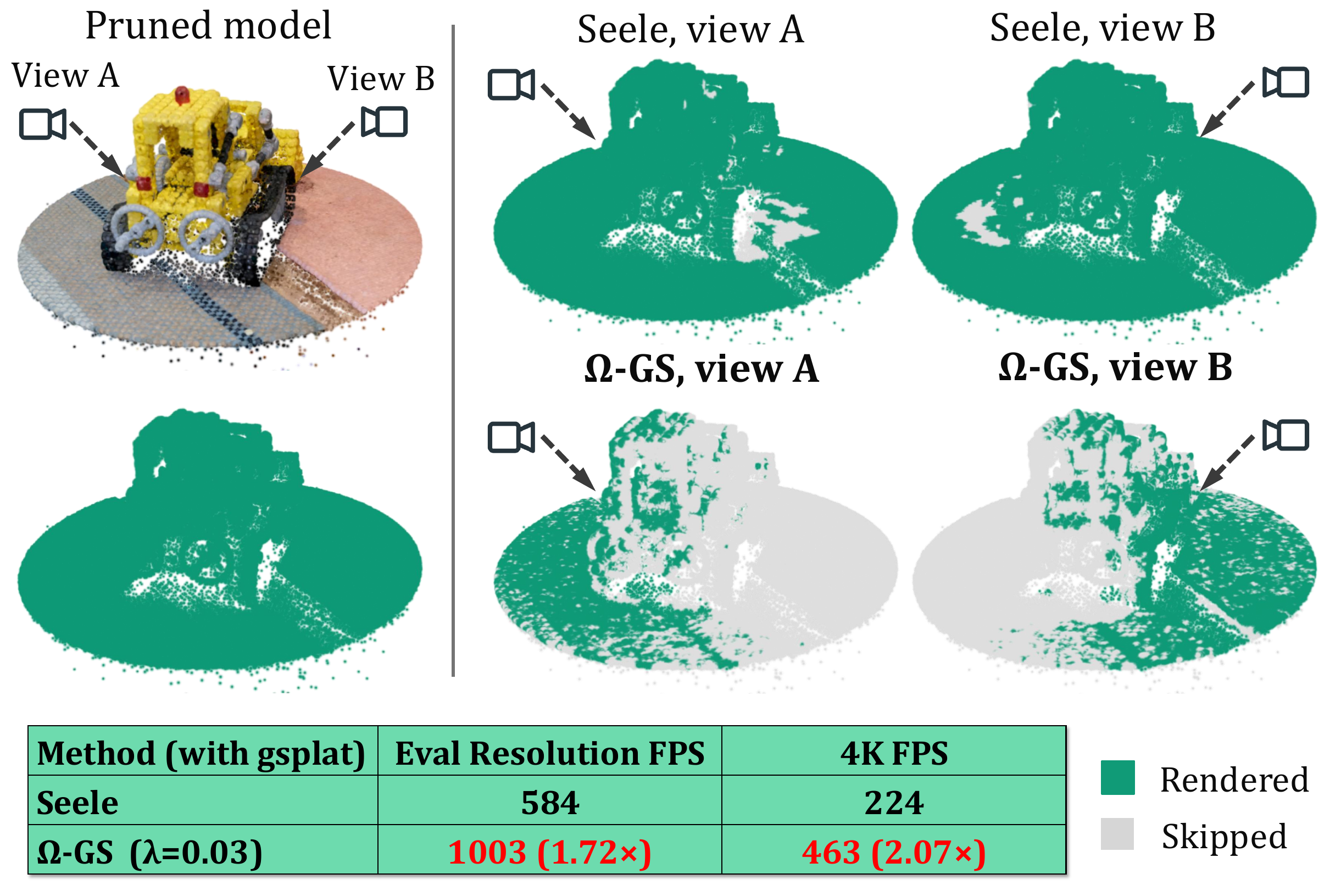}
  \caption{Pruning decides \emph{whether} a Gaussian primitive is needed; \paper decides \emph{from where} it is needed. Each primitive keeps a retention cone of viewing directions, and primitives outside their cone skip the rendering pipeline of the current view. Measured on Kitchen with MaskGaussian as the starting point (35 test views on gsplat; see \cref{tab:supp_teaser_kitchen}).}
  \label{fig:teaser}
\end{figure}

3D Gaussian Splatting (3DGS)~\cite{kerbl2023gaussiansplatting} represents scenes with explicit anisotropic Gaussian primitives and achieves real-time novel view synthesis through differentiable tile-based rasterization~\cite{ye2024gsplatopensourcelibrarygaussian}.
It provides rendering quality comparable to Neural Radiance Fields (NeRF)~\cite{mildenhall2020nerf} while greatly reducing training and rendering time. It has been widely adopted in autonomous driving~\cite{gaussianpro2024}, virtual and augmented reality~\cite{l3gs2025,mobilegs2026}, and digital twins~\cite{guo2025articulatedgs}.
However, the rendering cost of 3DGS grows rapidly with the number of Gaussian primitives and the number of pixels each one covers~\cite{speedysplat2025,fragmentpruning2024}. In each frame, every Gaussian primitive that may appear in the image is projected, sorted, and blended, even when it contributes little to the image.
At high resolutions, the same Gaussian primitive covers more pixels and tiles, further increasing the rendering workload~\cite{flashgs2025}.
Reducing unnecessary processing of Gaussian primitives and lowering the per-frame rendering cost therefore remain important for the efficient use of 3DGS~\cite{mobilegs2026,seele2026}.

Compacting the scene representation is a major way to reduce rendering cost: it reduces the number of Gaussian primitives processed in each frame while aiming to preserve reconstruction quality.
Existing methods reduce primitive counts through importance-based pruning~\cite{lightgaussian2024,minisplatting2024,pup2025,rap2026}, masks~\cite{compact3dgs2024,maskgaussian2025}, sparsity constraints~\cite{gaussianspa2025}, and densification control~\cite{mcmc3dgs2024,revisingdensification2024,cdcgs2025}, while attribute compression reduces storage~\cite{compressed3dgs2024,hac2024}.
The compact representation is shared across views. If a primitive is needed to reconstruct a fine texture or a thin structure in any view, the model must retain it~\cite{pup2025,gaussianherding2025}, even if it is occluded or contributes little in other views~\cite{seele2026,radsplat2025,countingcontributions2026}.
Per-view culling exploits this change in contribution across views by skipping primitives outside the view frustum or with negligible contributions to the current image~\cite{seele2026,proxygs2026,opacityculling2026,catgs2026}.
This further reduces computation after compaction and complements rasterizer optimizations that improve sorting~\cite{stopthepop2024}, primitive--tile intersection tests~\cite{flashgs2025,speedysplat2025}, and parallel scheduling~\cite{higs2026,balanced3dgs2024,localgs2026}.
The remaining challenge is to quickly identify which primitives the current view needs while keeping the selection cost below the rendering cost it saves~\cite{opacityculling2026,nvgs2026}.

A Gaussian primitive’s contribution is its opacity scaled by the light reaching it after passing through preceding primitives~\cite{kerbl2023gaussiansplatting}.
Changes in viewing direction can alter a primitive’s projection and occlusion, and therefore its individual contribution to the reconstructed image~\cite{nvgs2026,seele2026}.
Per-view culling uses visibility information to determine which parts of the scene are relevant to the current view direction.
This spatial information lets the renderer cull primitives before projection, reducing the work done at render time~\cite{occlugaussian2025,radsplat2025,nvgs2026}.
Precomputed visibility moves part of the visibility computation offline, reducing the cost of making these decisions between frames~\cite{seele2026}.
Visibility estimates derived from spatial statistics can be stored by spatial region~\cite{occlugaussian2025} or camera group~\cite{radsplat2025,seele2026}, or encoded in a lightweight network~\cite{nvgs2026}.
At render time, the renderer queries these estimates to select candidates for projection, then refines the selection through online culling~\cite{seele2026,opacityculling2026,catgs2026}.
Finer precomputed estimates generally improve culling accuracy but increase storage, query, and switching costs.
To preserve reconstruction quality, these methods cull only primitives whose contributions are zero or below a fixed threshold~\cite{radsplat2025,seele2026,nvgs2026}.
Even ideally removing all zero-contribution primitives in each view yields only about a $1.08\times$ speedup.
Some methods~\cite{seele2026} try to compensate for this loss by fine-tuning the Gaussian representation. However, this process is often driven only by reconstruction quality, and the culling decisions are made separately using spatial information.
It is therefore worth investigating how to adjust per-view culling decisions and Gaussian attributes together. This would allow culling to adapt to how well the remaining Gaussian primitives can recover lost color and detail.

To this end, we propose $\Omega$-GS (Observation-conditioned Masking for Efficient Gaussian Activation), a visibility gating framework based on viewing direction.
$\Omega$-GS gives each Gaussian primitive a trainable range of activation directions. This directly encodes its visibility as a first-order spherical harmonic function of the viewing direction before projection.
Specifically, each Gaussian primitive receives a lightweight directional gate based on spherical harmonics, and learns its effective activation range through a compact parameterization. We introduce a differentiable regularizer on rendering cost based on expected tile coverage. During a gradual transition from soft to hard gating, the activation directions are optimized together with the geometry and color of the Gaussian primitives. The remaining Gaussian primitives can then simultaneously compensate for the contributions of deactivated primitives. This reduces the number of Gaussian primitives entering projection in each view, while preserving reconstruction quality.

Our main contributions are as follows:
\begin{itemize}
\item We propose an adaptive visibility culling method driven by a first-order spherical harmonic gate. The gate uses the viewing direction to determine whether each Gaussian primitive is active. During training, the gate can shrink or expand its retention cone of harmonic function to adjust the range of viewing directions for which the primitive remains active.
\item We train the gates with a two-phase soft-to-hard scheme. Soft gating makes culling decisions differentiable and reversible while the Gaussian attributes are updated to compensate for the resulting reconstruction error, and hard gating then refines the primitives to the exact activation pattern used at rendering.
\item We design a culling decision guidance mechanism that penalizes the estimated fraction of tile entries retained by the gates. In each view, this penalty favors closing gates for primitives that cover more tiles, while the reconstruction loss favors keeping gates open when the remaining primitives cannot compensate. Each culling decision can therefore be optimized together with the quality it produces.
\end{itemize}

\begin{figure*}[t]
  \centering
  \includegraphics[width=\linewidth]{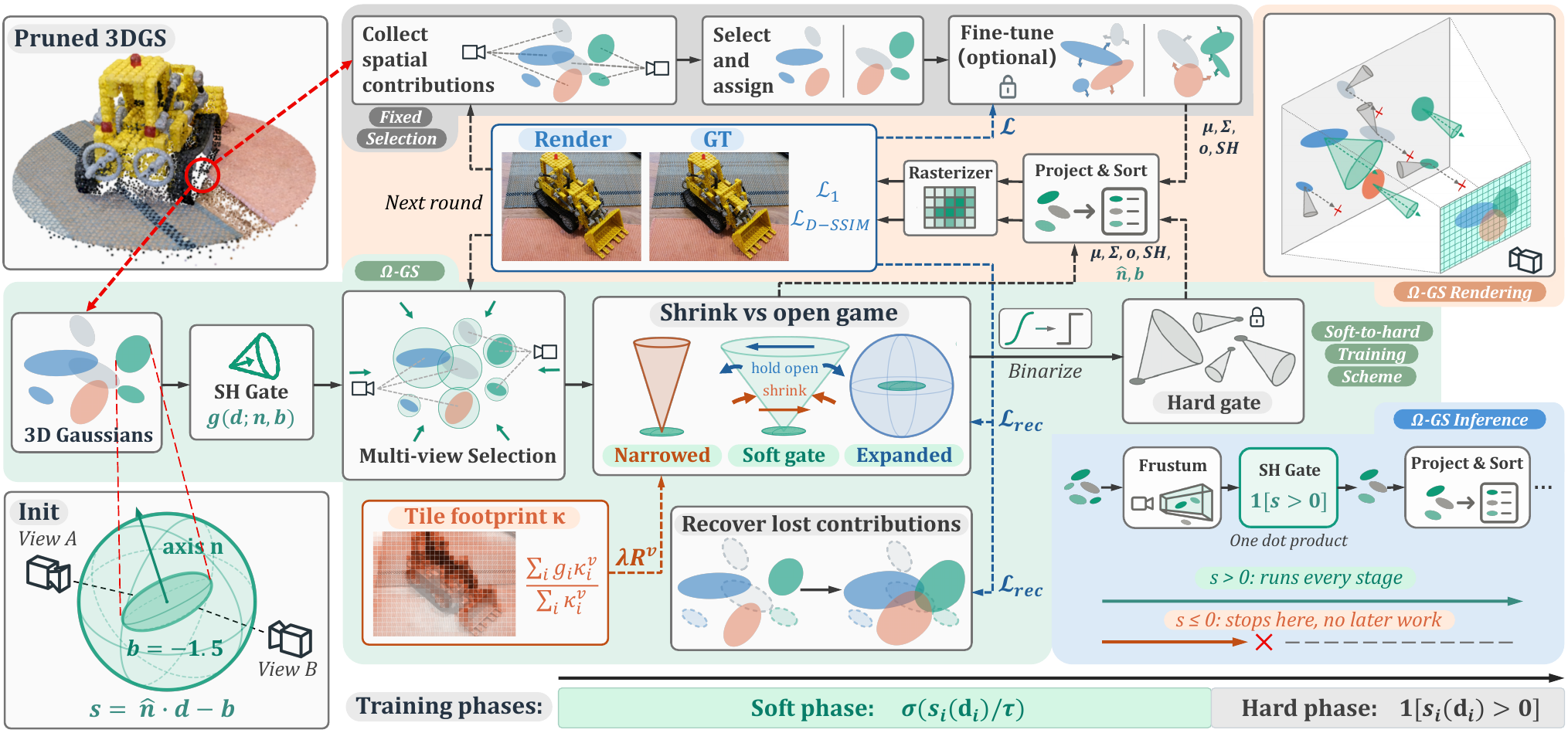}
  \caption{\paper jointly learns activation directions and Gaussian attributes to balance tile work and reconstruction quality, and skips inactive primitives before projection. Gray, green, orange, and blue denote fixed selection, two-phase soft-to-hard training, rendering and reconstruction loss, and hard gating at render time, respectively.}
  \label{fig:pipeline}
\end{figure*}

\section{Related Work}
\label{sec:related}

\paragraph{Rendering Optimization and Representation Compaction.}
Existing methods improve 3DGS efficiency through rasterizer optimization~\cite{ye2024gsplatopensourcelibrarygaussian} and representation compaction.
Rasterizer optimizations improve depth sorting~\cite{stopthepop2024}, tile overlap tests~\cite{flashgs2025,speedysplat2025}, fragment processing~\cite{fragmentpruning2024}, and GPU execution~\cite{balanced3dgs2024,higs2026,localgs2026}, or reuse preprocessing across frames~\cite{catgs2026}.
Compaction reduces primitive counts or storage through importance-based pruning~\cite{lightgaussian2024,minisplatting2024,pup2025,rap2026}, learnable masks~\cite{compact3dgs2024,maskgaussian2025}, sparsity constraints~\cite{gaussianspa2025}, densification control~\cite{mcmc3dgs2024,revisingdensification2024,cdcgs2025,countingcontributions2026}, mixture reduction~\cite{gaussianherding2025}, and attribute compression~\cite{compressed3dgs2024,hac2024}.
Notably, MaskGaussian~\cite{maskgaussian2025} employs probabilistic masks jointly optimized with Gaussian attributes, allowing masked primitives to receive gradient updates.
These methods primarily optimize a representation shared across views, whereas \paper learns the activation directions of each retained Gaussian to further reduce per-view rendering computation.

\paragraph{Per-view Culling.}
Per-view selection adjusts the primitives participating in rendering according to viewing conditions.
Level-of-detail (LOD) methods such as Octree-GS~\cite{ren_octree-gs_2025} and FLoD~\cite{seo_flod_2025} choose a Gaussian representation at a scale suited to the view and resource budget.
Visibility-based approaches use online occlusion estimation~\cite{opacityculling2026,proxygs2026} or precomputed visibility organized by spatial regions and camera groups~\cite{occlugaussian2025,radsplat2025}.
NVGS~\cite{nvgs2026} learns the visibility of a trained Gaussian representation across views through a lightweight MLP, enabling primitive culling before rasterization.
Seele~\cite{seele2026} combines precomputed view-specific subsets, online filtering, and contribution-aware rasterization, followed by fine-tuning to recover reconstruction quality.
Unlike methods that predict visibility from a fixed representation or refine Gaussian attributes under predefined culling decisions, \paper jointly learns a directional activation boundary for each Gaussian and optimizes its attributes under reconstruction and rendering-cost objectives.

\paragraph{Appearance Modeling with Viewing Direction.}
Viewing direction is also used to model Gaussian appearance attributes.
VoD-3DGS~\cite{vod3dgs2025} introduces direction-dependent opacity to capture specular effects, while Scaffold-GS~\cite{scaffoldgs2024} predicts local Gaussian attributes from anchor features, viewing direction, and distance.
Unlike these appearance-oriented approaches, \paper learns the activation directions of each Gaussian to determine whether it participates in rendering.

\section{Methodology}
\label{sec:method}
\subsection{Preliminaries}
\label{sec:prelim}
In 3DGS~\cite{kerbl2023gaussiansplatting}, a Gaussian primitive with
opacity $o_i$ projects to a 2D Gaussian $G_i$. At pixel $\mathbf{p}$,
3DGS blends the projected primitives front to back using pixel opacity
$\alpha_i$ and transmittance $T_i$:
\begin{equation}
  \alpha_i(\mathbf{p})=o_iG_i(\mathbf{p}), \qquad
  T_i(\mathbf{p})=\prod_{j<i}\big(1-\alpha_j(\mathbf{p})\big).
  \label{eq:compositing_weights}
\end{equation}
The product $\alpha_i(\mathbf{p})T_i(\mathbf{p})$ weights the primitive's color. Computing this weight requires the primitives in front. The unit viewing direction $\mathbf{d}_i=(\mathbf{o}-\boldsymbol{\mu}_i)/\lVert\mathbf{o}-\boldsymbol{\mu}_i\rVert$, from the primitive center $\boldsymbol{\mu}_i$ to the camera center $\mathbf{o}$, is available before projection.

For each color channel, 3DGS uses a spherical harmonic (SH) expansion
to represent how a Gaussian primitive's color varies with viewing
direction~\cite{kerbl2023gaussiansplatting}. For a unit direction
$\mathbf{d}=(d_x,d_y,d_z)$, the expansion through degree $L\ge 1$ is
\begin{equation}
  \begin{aligned}
    f(\mathbf{d}) &= \sum_{l=0}^{L}\sum_{m=-l}^{l} a_{lm}Y_{lm}(\mathbf{d}),\\
    Y_{lm}(\mathbf{d}) &=
    \begin{cases}
      \sqrt{2}\,K_{lm}\,P_l^{m}(\cos\theta)\cos(m\phi), & m>0,\\
      K_{l0}\,P_l^{0}(\cos\theta), & m=0,\\
      \sqrt{2}\,K_{lm}\,P_l^{|m|}(\cos\theta)\sin(|m|\phi), & m<0,
    \end{cases}
  \end{aligned}
  \label{eq:sh_expansion}
\end{equation}
where $a_{lm}$ weights $Y_{lm}$, $(\theta,\phi)$ are the spherical angles of
$\mathbf{d}$, $P_l^{m}$ is the associated Legendre polynomial, and $K_{lm}$
normalizes $Y_{lm}$. For $L=1$, the four terms are $Y_{00}=\tfrac{1}{2\sqrt{\pi}}$
and $(Y_{11},Y_{1\,{-1}},Y_{10})=\sqrt{\tfrac{3}{4\pi}}\mathbf{d}$~\cite[Eq.~(3)]{ramamoorthi2001irradiance}.
The SH expansion takes the same form at higher degrees.

\subsection{Adaptive Visibility Culling via a First-Order SH Gate}
\label{sec:gate}

Learned pruning masks select one set of Gaussian primitives for all
views~\cite{maskgaussian2025}. To keep a primitive in some directions and
skip it in others, we need a score that varies with viewing direction.
Degree zero gives the same value in every direction, so we use degree one,
which is enough to distinguish directions. In our tests, second- and
third-order gates flipped more often without a consistent PSNR gain
(supplementary material). Setting $L=1$ in
\cref{eq:sh_expansion}, we group the three linear coefficients into
$\mathbf{n}_i=(a_{i,11},a_{i,1\,{-1}},a_{i,10})$. The first-order SH
function is then
\begin{equation}
  f_i(\mathbf{d}_i)
  = \sum_{l=0}^{1}\sum_{m=-l}^{l} a_{i,lm}Y_{lm}(\mathbf{d}_i)
  = \sqrt{\tfrac{3}{4\pi}}\,\mathbf{n}_i\cdot\mathbf{d}_i
    + \tfrac{a_{i,00}}{2\sqrt{\pi}} .
\end{equation}
For $\mathbf{n}_i\ne\mathbf{0}$, dividing by the positive factor
$\sqrt{3/(4\pi)}\,\lVert\mathbf{n}_i\rVert$ preserves the sign of $f_i$
and gives the score we use,
$s_i(\mathbf{d}_i)=\hat{\mathbf{n}}_i\cdot\mathbf{d}_i-b_i$, with
$\hat{\mathbf{n}}_i=\mathbf{n}_i/\lVert\mathbf{n}_i\rVert$ and
$b_i=-a_{i,00}/(\sqrt{3}\,\lVert\mathbf{n}_i\rVert)$.

\begin{figure}[t]
  \centering
  \includegraphics[width=\linewidth]{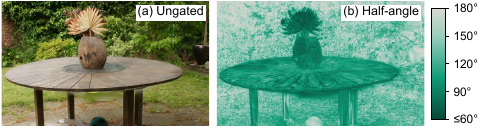}
  \caption{Learned gate half-angles in Garden, averaged per pixel with
  ungated $\alpha_i T_i$ weights. Intricate details and thin structures
  give rise to complex visibility ranges (often narrow). Our gates
  adaptively identify these regions.}
  \label{fig:gate_halfangle}
\end{figure}

The dot product is the cosine of the angle to the unit axis
$\hat{\mathbf{n}}_i$. Rotating the axis toward a viewing direction
raises the score there, while increasing $b_i$ lowers the score by
the same amount in every direction. The positive scores define a
\emph{retention cone} with half-angle $\arccos b_i$ for $-1\le b_i<1$,
so rotating the axis moves the cone and increasing $b_i$ narrows it (see \cref{fig:gate_halfangle}).
Setting $b_i<-1$ keeps all directions open; setting $b_i\ge 1$ closes
them all. If $\mathbf{n}_i=\mathbf{0}$, we use $s_i=-b_i$ in every direction.

At rendering, we use the hard gate
\begin{equation}
  g_i^{\mathrm{hard}}(\mathbf{d}_i) = \mathbf{1}[s_i(\mathbf{d}_i)>0].
  \label{eq:gate_hard}
\end{equation}
Each gate stores four scalars $(\mathbf{n}_i,b_i)$.
Given the unit directions, one dot product and a comparison let us skip inactive primitives before covariance projection and SH shading.

The hard gate has zero gradient away from the boundary, so we train with
a temperature-scaled sigmoid~\cite[Sec.~4.1]{NEURIPS2020_83004190}:
\begin{equation}
  g_i^{\mathrm{soft}}(\mathbf{d}_i;\tau)
  = \sigma\!\left(s_i(\mathbf{d}_i)/\tau\right),
  \label{eq:gate_soft}
\end{equation}
where $\sigma$ is the logistic sigmoid and $\tau>0$.
For any $\tau>0$, the two gates share the same boundary:
$g_i^{\mathrm{hard}}(\mathbf{d}_i)
=\mathbf{1}[g_i^{\mathrm{soft}}(\mathbf{d}_i;\tau)>1/2]$.
Lowering $\tau$ sharpens the transition around zero score, where the soft weight is $1/2$.

In view $v$, write $\mathbf{d}_i^v$ for the viewing direction of primitive $i$,
$s_i$ for $s_i(\mathbf{d}_i^v)$, and $g_i$ for $g_i^{\mathrm{soft}}(\mathbf{d}_i^v;\tau)$.
The soft gate scales pixel opacity as $\tilde{\alpha}_i(\mathbf{p})=g_i\alpha_i(\mathbf{p})$,
which also changes the transmittance for primitives behind it.
Since $\partial s_i/\partial b_i=-1$, the opening offset affects the pixel opacity through
\begin{equation}
  \frac{\partial g_i}{\partial b_i} = -\frac{g_i(1-g_i)}{\tau}, \qquad
  \frac{\partial\tilde{\alpha}_i(\mathbf{p})}{\partial b_i} = \alpha_i(\mathbf{p})\frac{\partial g_i}{\partial b_i}.
  \label{eq:gate_gradient}
\end{equation}
The soft gate lets reconstruction gradients flow from pixel opacity
back to the score. We use these gradients to learn $\mathbf{n}_i$
and $b_i$ directly: $\mathbf{n}_i$ sets the axis through normalization,
and $b_i$ shifts the score. The gate responds most strongly to $b_i$
at the cone boundary.
\Cref{sec:training} uses the soft gate to learn the cone jointly with the Gaussian attributes, then switches to the hard gate for final refinement.

\subsection{Two-phase soft-to-hard training scheme}
\label{sec:training}

\paragraph{Initialization.}
In any view $v$, $w_i^v=\sum_{\mathbf{p}}\alpha_i(\mathbf{p})T_i(\mathbf{p})$
is the contribution of primitive $i$ in the ungated render.
We initialize $\mathbf{n}_i$ to the normalized sum $\sum_v w_i^v\,\mathbf{d}_i^v$
over training views, leaving it zero if the sum is zero.

Starting the soft gates near one keeps the initial renders close to
those of the pruned model and avoids weakening reconstruction gradients
through opacity before other primitives can compensate.
A zero opacity mask can cut off these gradients~\cite{maskgaussian2025}.
We choose the initial offset $b_i$ and the initial temperature
$\tau_0$ together so that the soft gate starts near one while still
responding to changes in the score.

\paragraph{Soft phase.}
We scale opacity with $g_i$ as in \cref{sec:gate}
and update the gates and Gaussian attributes together so that other
primitives can compensate as a gate closes.
To reduce the change in opacity when we switch to the hard gate,
we end the soft phase at a lower temperature $\tau_1$, which confines
intermediate weights to a narrow range of scores around the cone boundary.
For the sigmoid, the width of this range is proportional to $\tau$,
so we shrink it by the same fraction at each step with
an exponential schedule~\cite{NEURIPS2020_83004190}:
\begin{equation}
  \tau(t)=\tau_0\left(\frac{\tau_1}{\tau_0}\right)^{t/(N_{\mathrm{soft}}-1)},
  \label{eq:annealing}
\end{equation}
where $t=0,\ldots,N_{\mathrm{soft}}-1$ indexes the soft-phase steps
and $N_{\mathrm{soft}}$ is their total number.

In both phases, we use the per-view 3DGS reconstruction
loss~\cite{kerbl2023gaussiansplatting}:
\begin{equation}
  \mathcal{L}_{\mathrm{rec}}
  = (1-\lambda_{\mathrm{s}})\mathcal{L}_1
    + \lambda_{\mathrm{s}}\mathcal{L}_{\mathrm{D\text{-}SSIM}},
  \label{eq:rec_loss}
\end{equation}
where $\lambda_{\mathrm{s}}$ sets the relative weight of the two terms.
$\mathcal{L}_1$ is the mean absolute pixel error between the rendered
image and the training image. $\mathcal{L}_{\mathrm{D\text{-}SSIM}}
=1-\mathrm{SSIM}$, where SSIM is the structural similarity index for
the same image pair~\cite{wang2004ssim}. The soft phase also uses the
tile penalty in \cref{sec:tile_culling}.

\paragraph{Hard phase.}
We switch to the binary rule in \cref{eq:gate_hard}, freeze the gate
parameters, and refine only the Gaussian attributes with
$\mathcal{L}_{\mathrm{rec}}$. This lets the attributes adapt to the
same activation rule used at rendering.

In the soft phase, the reconstruction loss guides each primitive's
activation directions. If other primitives
cannot compensate as a gate closes, the reconstruction gradient
favors keeping it open in that direction. Following block coordinate optimization~\cite{Tseng2001}, we fix the hard gates and refine the Gaussian attributes with the same reconstruction loss.
In each view, active primitives learn to recover lost color and detail.

\subsection{Guiding Culling Decisions with Tile Savings}
\label{sec:tile_culling}

During soft training (\cref{sec:training}), we guide per-view culling by weighing tile savings against changes in reconstruction loss.

The rasterizer sorts one entry per tile that a projected Gaussian
primitive overlaps~\cite{kerbl2023gaussiansplatting}. We estimate
the tile count $\kappa_i^v$ for primitive $i$ in view $v$ without
applying the gate, so it reflects the work the primitive would
add if kept. We scale each count by its soft gate weight $g_i$
and divide by the ungated total to estimate the fraction of tile
entries the gates keep:
\begin{equation}
  R^v = \frac{\sum_i g_i\,\kappa_i^v}{\sum_i \kappa_i^v},\quad
  \kappa_i^v = \prod_{u\in\{x,y\}}
    \left(\left\lceil\tfrac{2r_{i,u}^v}{B}\right\rceil+1\right),
  \label{eq:cost}
\end{equation}
where $r_{i,u}^v$ is the ungated projected radius along $u$ and $B$ is
the tile width ($16$ pixels). For invalid projections, $\kappa_i^v=0$.
In the soft phase, we minimize the loss for view $v$,
$\mathcal{L}=\mathcal{L}_{\mathrm{rec}}+\lambda R^v$, with a fixed
weight $\lambda$ on the tile penalty.

We hold the tile counts fixed when computing gradients. Lowering
$g_i$ then reduces the tile penalty more for a primitive that
covers more tiles in the same view. Lowering $g_i$ also reduces the
primitive's pixel opacity and raises transmittance behind it
(\cref{sec:gate}). The total loss falls to first order
if decreasing $g_i$ reduces the tile penalty faster than it
increases reconstruction loss. Since $g_i$ increases with $s_i$
(\cref{sec:gate}), the gradient from view $v$ favors lowering
the score under the same condition:
\begin{equation}
  \frac{\partial \mathcal{L}}{\partial s_i}>0
  \;\Longleftrightarrow\;
  -\frac{\partial \mathcal{L}_{\mathrm{rec}}}{\partial g_i}
  < \lambda \frac{\kappa_i^v}{\sum_j \kappa_j^v}.
  \label{eq:balance}
\end{equation}
When the inequality holds, the gradient favors raising $b_i$ and
turning the axis away from $\mathbf{d}_i^v$. If reconstruction loss
rises faster, the gradient favors opening the gate (\cref{sec:supp_gate_updates}).

As other primitives recover lost color and detail, lowering $g_i$
further can incur less reconstruction error. Tile savings can then favor
culling in directions where the primitive once contributed.
\Cref{fig:contribution_culling} compares this approach with culling by
contribution without fine-tuning. To test compensation, we compare
joint training against training with frozen Gaussian attributes at
matched tile work per scene (\cref{sec:exp_ablation}).

\section{Experiments}
\label{sec:experiments}

\begin{figure*}[!t]
  \centering
  \includegraphics[width=0.98\linewidth]{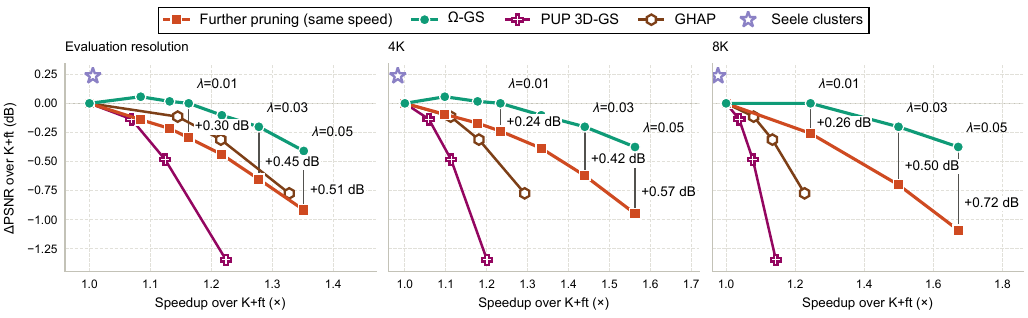}
  \caption{Quality--speed trade-off from Global mask (knee) on gsplat. We overlay PUP, GHAP, and Seele clusters. The dB labels compare \paper with further pruning at equal speed. PSNR is measured at the evaluation resolution.}
  \label{fig:tradeoff}
\end{figure*}

\begin{table*}[!tp]
  \centering
  \omegatablestyle
  \caption{Quality and FPS on gsplat at evaluation resolution. \#G counts model primitives in millions; parentheses give speedup over K+ft.}
  \label{tab:main}
  \begin{tabular*}{\linewidth}{@{\extracolsep{\fill}}>{\raggedright\arraybackslash}p{64pt} ccccc ccccc ccccc@{}}
    \toprule
    & \multicolumn{5}{c}{Mip-NeRF 360} & \multicolumn{5}{c}{Tanks\&Temples} & \multicolumn{5}{c}{Deep Blending} \\
    \cmidrule(lr){2-6}\cmidrule(lr){7-11}\cmidrule(lr){12-16}
    Method & PSNR$\uparrow$ & SSIM$\uparrow$ & LPIPS$\downarrow$ & \#G & FPS$\uparrow$
           & PSNR$\uparrow$ & SSIM$\uparrow$ & LPIPS$\downarrow$ & \#G & FPS$\uparrow$
           & PSNR$\uparrow$ & SSIM$\uparrow$ & LPIPS$\downarrow$ & \#G & FPS$\uparrow$ \\
    \midrule

    3DGS~\cite{kerbl2023gaussiansplatting} & 27.32 & 0.812 & 0.261 & 3.36 & 503 & 23.38 & 0.838 & 0.221 & 1.78 & 518 & 29.53 & 0.903 & 0.319 & 2.98 & 663 \\

    \midrule
    Speedy-Splat, K+ft & 26.97 & 0.786 & 0.338 & 0.32 & 1160 & 23.45 & 0.818 & 0.281 & 0.18 & 1282 & 29.61 & 0.904 & 0.345 & 0.25 & 1259 \\
    \quad + \paper, $\lambda$=0.01 & 26.94 & 0.785 & 0.340 & 0.32 & 1294 (\textcolor{omegaTableGreen}{1.12$\times$}) & 23.47 & 0.818 & 0.282 & 0.18 & 1448 (\textcolor{omegaTableGreen}{1.13$\times$}) & 29.51 & 0.903 & 0.347 & 0.25 & 1361 (\textcolor{omegaTableGreen}{1.08$\times$}) \\
    \quad + \paper, $\lambda$=0.03 & 26.76 & 0.781 & 0.346 & 0.32 & 1364 (\best{1.18$\times$}) & 23.35 & 0.816 & 0.286 & 0.18 & 1559 (\best{1.18$\times$}) & 29.16 & 0.901 & 0.353 & 0.25 & 1446 (\best{1.13$\times$}) \\

    \midrule
    MaskGaussian, K+ft & 27.42 & 0.813 & 0.261 & 1.58 & 657 & 23.59 & 0.843 & 0.218 & 0.74 & 724 & 29.77 & 0.906 & 0.320 & 0.91 & 1004 \\
    \quad + \paper, $\lambda$=0.01 & 27.44 & 0.812 & 0.263 & 1.58 & 895 (\textcolor{omegaTableGreen}{1.39$\times$}) & 23.66 & 0.844 & 0.219 & 0.74 & 1178 (\textcolor{omegaTableGreen}{1.62$\times$}) & 29.70 & 0.906 & 0.323 & 0.91 & 1184 (\textcolor{omegaTableGreen}{1.17$\times$}) \\
    \quad + \paper, $\lambda$=0.03 & 27.30 & 0.809 & 0.270 & 1.58 & 1054 (\best{1.67$\times$}) & 23.55 & 0.842 & 0.224 & 0.74 & 1328 (\best{1.82$\times$}) & 29.54 & 0.904 & 0.330 & 0.91 & 1352 (\best{1.31$\times$}) \\

    \midrule
    PUP 3D-GS (50\%), K+ft & 26.88 & 0.798 & 0.297 & 0.46 & 1067 & 22.68 & 0.806 & 0.275 & 0.18 & 1252 & 29.28 & 0.903 & 0.340 & 0.22 & 1450 \\
    \quad + \paper, $\lambda$=0.01 & 26.87 & 0.798 & 0.299 & 0.46 & 1209 (\textcolor{omegaTableGreen}{1.14$\times$}) & 22.70 & 0.807 & 0.276 & 0.18 & 1436 (\textcolor{omegaTableGreen}{1.15$\times$}) & 29.19 & 0.902 & 0.344 & 0.22 & 1497 (\textcolor{omegaTableGreen}{1.03$\times$}) \\
    \quad + \paper, $\lambda$=0.03 & 26.73 & 0.794 & 0.306 & 0.46 & 1306 (\best{1.23$\times$}) & 22.61 & 0.804 & 0.280 & 0.18 & 1488 (\best{1.19$\times$}) & 28.97 & 0.899 & 0.350 & 0.22 & 1554 (\best{1.07$\times$}) \\

    \midrule
    GHAP (50\%), K+ft & 27.02 & 0.793 & 0.313 & 0.46 & 1158 & 23.25 & 0.818 & 0.274 & 0.18 & 1378 & 29.31 & 0.903 & 0.344 & 0.22 & 1478 \\
    \quad + \paper, $\lambda$=0.01 & 27.00 & 0.792 & 0.315 & 0.46 & 1274 (\textcolor{omegaTableGreen}{1.10$\times$}) & 23.33 & 0.818 & 0.275 & 0.18 & 1489 (\textcolor{omegaTableGreen}{1.08$\times$}) & 29.20 & 0.902 & 0.347 & 0.22 & 1523 (\textcolor{omegaTableGreen}{1.03$\times$}) \\
    \quad + \paper, $\lambda$=0.03 & 26.81 & 0.789 & 0.322 & 0.46 & 1357 (\best{1.18$\times$}) & 23.20 & 0.816 & 0.279 & 0.18 & 1540 (\best{1.12$\times$}) & 28.71 & 0.899 & 0.353 & 0.22 & 1541 (\best{1.06$\times$}) \\

    \midrule
    Seele clusters, K+ft & 27.63 & 0.815 & 0.269 & 13.25 & 948 & 23.80 & 0.842 & 0.228 & 5.28 & 1155 & 29.23 & 0.905 & 0.327 & 9.39 & 1321 \\
    \quad + \paper, $\lambda$=0.01 & 27.62 & 0.814 & 0.272 & 13.25 & 1114 (\textcolor{omegaTableGreen}{1.18$\times$}) & 23.87 & 0.842 & 0.230 & 5.28 & 1336 (\textcolor{omegaTableGreen}{1.15$\times$}) & 28.83 & 0.904 & 0.331 & 9.39 & 1402 (\textcolor{omegaTableGreen}{1.06$\times$}) \\
    \quad + \paper, $\lambda$=0.03 & 27.43 & 0.810 & 0.281 & 13.25 & 1237 (\best{1.32$\times$}) & 23.77 & 0.840 & 0.236 & 5.28 & 1403 (\best{1.21$\times$}) & 28.56 & 0.901 & 0.339 & 9.39 & 1469 (\best{1.11$\times$}) \\

    \bottomrule
  \end{tabular*}
\end{table*}

\subsection{Experimental setup}
\label{sec:exp_setup}
\paragraph{Dataset and metrics.}
We evaluate on 13 scenes from Mip-NeRF 360~\cite{barron2022mipnerf360}, Tanks\&Temples~\cite{knapitsch2017tanks}, and Deep Blending~\cite{hedman2018deepblending}, using the splits and evaluation resolution of 3DGS~\cite{kerbl2023gaussiansplatting}.
We report PSNR, SSIM~\cite{wang2004ssim}, LPIPS~\cite{zhang2018lpips}, primitive counts, and FPS.
In the main experiment, quality is measured at the evaluation resolution; rendering speed is also measured at 4K and 8K (long sides of 3840 and 7680 pixels).
For high-resolution quality, we refit models on the nine Mip-NeRF 360 scenes at 2.5K--3K and evaluate against the original photographs.

\paragraph{Comparison settings.}
We use the official 3DGS~\cite{kerbl2023gaussiansplatting} models trained for 30,000 steps as the unpruned reference and consider four pruned starting points: \textbf{(1) Global mask (knee).} We jointly train a global mask and the Gaussian attributes, then select the lowest target retention ratio that reduces test PSNR by at most $0.15$\,dB relative to 3DGS. \textbf{(2) Global mask (aggressive).} We use the same procedure with a $0.5$\,dB limit. \textbf{(3) Speedy-Splat}~\cite{speedysplat2025} and \textbf{(4) MaskGaussian}~\cite{maskgaussian2025}. We train both with their official code at the evaluation resolution. We omit NVGS~\cite{nvgs2026}, which targets scenes assembled from assets.

For each pruned starting model $K$, we fine-tune it without gates for 5,000 steps to obtain $K+\mathrm{ft}$, the reference for measuring the gain from gating. We compute speedup as the ratio of reference to test frame time for each view, average over views within each scene, and give each scene equal weight. The comparisons are as follows:

\textbf{(1) Gates on compact models.} Our baselines include further global pruning, PUP 3D-GS~\cite{pup2025}, and GHAP~\cite{gaussianherding2025}. For the equal-speed comparison, we train the global mask from the knee model $K$ for 5,000 more steps at each lower target retention ratio. PUP 3D-GS and GHAP reduce the knee $K+\mathrm{ft}$ to the specified fraction of primitives and fine-tune for 5,000 steps. At $50\%$ retention, the gated runs use the same pruned checkpoints and fine-tuning budget (\cref{tab:main}).

\textbf{(2) Gates on group models.} Starting from $K$, \paper initializes the gate offset at $b_i=-1.5$ and jointly trains the gates and Gaussian attributes for 4,000 steps, annealing the temperature exponentially from $0.2$ to $0.02$. We then fix the hard gates and refine only the Gaussian attributes for 1,000 steps to obtain $K+\Omega$ (\cref{sec:training}). We use the 3DGS SSIM weight $\lambda_{\mathrm{s}}=0.2$ throughout (\cref{eq:rec_loss}). Seele~\cite{seele2026} starts from the corresponding $K+\mathrm{ft}$ and fine-tunes one model for each of 24 camera groups for 1,000 steps. For Seele, we follow~\cite{seele2026} and use the same 24 camera groups and primitive assignments for $K+\mathrm{ft}$ and $K+\Omega$. We fine-tune each subset for 1,000 steps, keeping the learned hard gates fixed in $K+\Omega$ (labeled Seele clusters).

\textbf{(3) Gates on rasterizers.} We render the same $K+\mathrm{ft}$ with gsplat~\cite{ye2024gsplatopensourcelibrarygaussian}, the Speedy-Splat rasterizer, FlashGS~\cite{flashgs2025}, HiGS~\cite{higs2026}, and Seele's rasterizer. On gsplat and HiGS, we measure the gain from gating against the ungated timing on the same rasterizer. On Seele's rasterizer, Seele (plain) renders $K+\mathrm{ft}$ and serves as the reference. Seele (CR) adds contribution-aware rasterization (CR), and Seele (full) uses the group models with CR.

\paragraph{Implementation details.}
We integrate the gate into the projection kernels of gsplat~\cite{ye2024gsplatopensourcelibrarygaussian}, HiGS~\cite{higs2026}, FlashGS~\cite{flashgs2025}, Speedy-Splat~\cite{speedysplat2025}, and Seele~\cite{seele2026}.
Each kernel evaluates the gate after the near- and far-plane test and before covariance computation, covariance projection, and SH shading.
The main models are trained on an A100. We time rendering with CUDA events on dedicated RTX 5090 GPUs. On one RTX 5090, 5,000-step training averages 66.5\,s for \paper ($\lambda=0.03$) and 62.4\,s for $K+\mathrm{ft}$.
Training follows \cref{sec:training}, and we vary $\lambda$ to obtain the quality--speed curves.

\subsection{Main results}
\label{sec:exp_main}

\begin{table}[tbp]
  \centering
  \omegatablestyle
  \caption{High-resolution refitting on nine Mip-NeRF 360 scenes (gsplat). Quality is measured on the original photographs; changes and speedups are relative to the refit K+ft.}
  \label{tab:native}
  \begin{tabular*}{\linewidth}{@{\extracolsep{\fill}}lc cc cc c@{}}
    \toprule
    & & \multicolumn{2}{c}{Native quality} & \multicolumn{2}{c}{Speedup} & \\
    \cmidrule(lr){3-4}\cmidrule(lr){5-6}
    Starting point & $\lambda$ & $\Delta$PSNR & $\Delta$LPIPS & 4K & 8K & 4K FPS \\
    \midrule

    Global mask (knee) & 0.01 & $-0.02$ & $+0.002$ & \textcolor{omegaTableGreen}{1.28$\times$} & \textcolor{omegaTableGreen}{1.29$\times$} & 479 \\
     & 0.03 & $-0.20$ & $+0.008$ & \textcolor{omegaTableGreen}{1.51$\times$} & \textcolor{omegaTableGreen}{1.57$\times$} & 562 \\
     & 0.05 & $-0.36$ & $+0.013$ & \best{1.65$\times$} & \best{1.76$\times$} & 608 \\

    \midrule
    Global mask (aggressive) & 0.01 & $-0.04$ & $+0.002$ & \textcolor{omegaTableGreen}{1.19$\times$} & \textcolor{omegaTableGreen}{1.22$\times$} & 582 \\
     & 0.03 & $-0.25$ & $+0.008$ & \textcolor{omegaTableGreen}{1.32$\times$} & \textcolor{omegaTableGreen}{1.42$\times$} & 642 \\
     & 0.05 & $-0.42$ & $+0.013$ & \best{1.40$\times$} & \best{1.53$\times$} & 675 \\

    \midrule
    Speedy-Splat & 0.01 & $-0.04$ & $+0.001$ & \textcolor{omegaTableGreen}{1.28$\times$} & \textcolor{omegaTableGreen}{1.35$\times$} & 564 \\
     & 0.03 & $-0.22$ & $+0.004$ & \textcolor{omegaTableGreen}{1.43$\times$} & \textcolor{omegaTableGreen}{1.59$\times$} & 633 \\
     & 0.05 & $-0.40$ & $+0.007$ & \best{1.50$\times$} & \best{1.69$\times$} & 670 \\

    \midrule
    MaskGaussian & 0.01 & $+0.01$ & $+0.002$ & \textcolor{omegaTableGreen}{1.47$\times$} & \textcolor{omegaTableGreen}{1.46$\times$} & 377 \\
     & 0.03 & $-0.15$ & $+0.007$ & \textcolor{omegaTableGreen}{1.87$\times$} & \textcolor{omegaTableGreen}{1.88$\times$} & 473 \\
     & 0.05 & $-0.26$ & $+0.011$ & \best{2.13$\times$} & \best{2.14$\times$} & 543 \\

    \bottomrule
  \end{tabular*}
\end{table}

\begin{figure}[t]
  \centering
  \includegraphics[width=\linewidth]{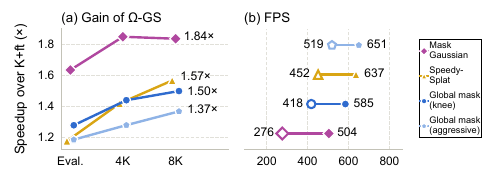}
  \caption{Rendering speed with \paper at $\lambda=0.03$ (13 scenes). (a) Speedup over each K+ft by resolution. (b) 4K FPS before and after gating. Both on gsplat.}
  \label{fig:resolution}
\end{figure}

\begin{figure*}[t]
  \centering
  \includegraphics[width=0.98\linewidth]{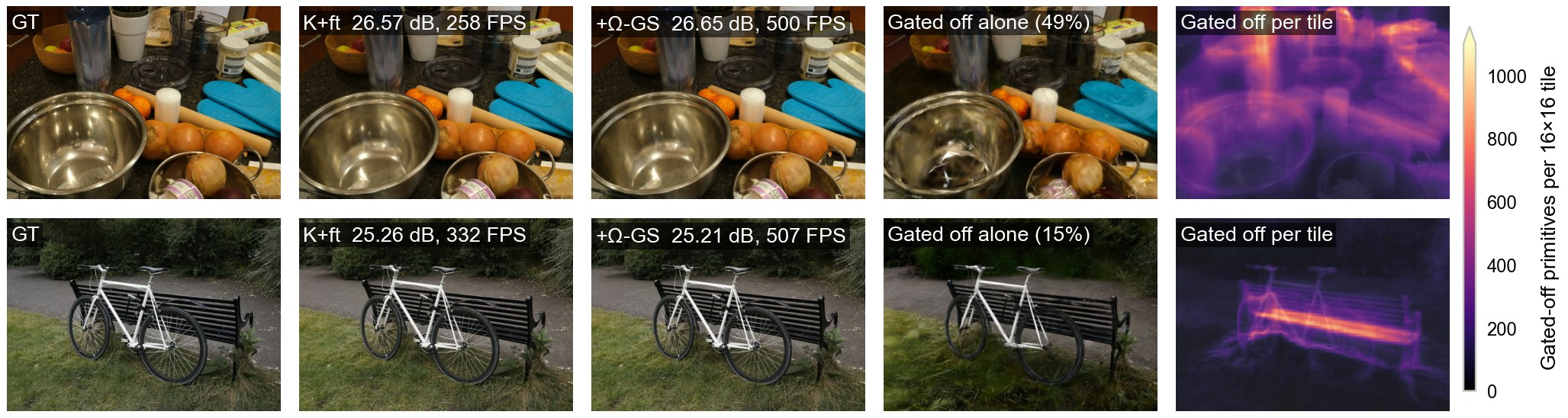}
  \caption{Native-resolution views of Global mask (knee) + \paper ($\lambda=0.03$). FPS is measured for each view at 4K on gsplat. The fourth column shows only the primitives skipped in that view and their share of the full model; the last column counts them per 16$\times$16-pixel tile.}
  \label{fig:qualitative}
\end{figure*}

\paragraph{Quality evaluation.}
At the same rendering speed, \paper preserves more image detail than further pruning from the same model with the same training budget (\cref{fig:tradeoff}).
The mean PSNR advantage grows as both methods render faster. At a $1.50\times$ speedup over K+ft at 8K, \paper retains $0.50$\,dB more PSNR than further pruning, with higher PSNR in 11 of 13 scenes.
Note that Seele has no speed--quality knob: it splits K+ft into 24 camera groups, which costs 24 models (\cref{tab:main}). Its PSNR gain ($+0.24$\,dB) comes from per-group fine-tuning.
For high-resolution MaskGaussian models, gating gives a $1.87\times$ speedup at 4K with a $0.15$\,dB PSNR loss relative to ungated refits (\cref{tab:native}). \Cref{fig:qualitative} shows qualitative results for Global mask (knee) with \paper.

\paragraph{Performance evaluation.}
At the evaluation resolution, adding \paper with $\lambda=0.01$ speeds up both global masks, Speedy-Splat, and MaskGaussian on each dataset.
For each model, the change in mean PSNR across scenes is less than $0.04$\,dB in magnitude.

The gating speedup also depends on resolution and rasterizer.
On gsplat ($\lambda=0.03$), gains rise from the evaluation resolution to 4K for all four starting points (\cref{fig:resolution}); the knee model's 4K speedup ranges from $1.14\times$ (Treehill) to $1.81\times$ (Counter). At the low end, Treehill retains 69\% of its baseline tile work, versus 57\% on average across 13 scenes.
On HiGS, the gain for the knee model is smaller at 4K than at the evaluation resolution (\cref{sec:exp_kernel}).

\subsection{End-to-end rendering}
\label{sec:exp_kernel}

\begin{table}[tbp]
  \centering
  \omegatablestyle
  \setlength{\tabcolsep}{0.8pt}
  \caption{Rasterizer FPS of the Global mask (knee) model across 13 scenes. Parentheses give speedup over the ungated row of the same rasterizer and path. Max.\ speedup vs.\ unpruned 3DGS on gsplat (530 FPS): $6314/530\approx11.9\times$. Timing starts after input preparation; for Seele (full) it excludes group loading. $^*$HiGS exceeds the shared-memory limit at 8K in our setup.}
  \label{tab:kernel}
  \begin{tabular*}{\linewidth}{@{\extracolsep{\fill}}lccc@{}}
    \toprule
    Rasterizer & Eval. & 4K & 8K \\
    \midrule
    gsplat & 998 & 419 & 134 \\
    \quad + \paper, $\lambda=0.01$ & 1151 (\textcolor{omegaTableGreen}{1.16$\times$}) & 508 (\textcolor{omegaTableGreen}{1.23$\times$}) & 164 (\textcolor{omegaTableGreen}{1.24$\times$}) \\
    \quad + \paper, $\lambda=0.03$ & 1253 (\textcolor{omegaTableGreen}{1.27$\times$}) & 586 (\textcolor{omegaTableGreen}{1.44$\times$}) & 195 (\textcolor{omegaTableGreen}{1.50$\times$}) \\
    \quad + \paper, $\lambda=0.05$ & 1313 (\best{1.34$\times$}) & 631 (\best{1.56$\times$}) & 215 (\best{1.66$\times$}) \\
    \midrule
    HiGS & 4921 & 1709 & $^*$ \\
    \quad + \paper, $\lambda=0.01$ & 5548 (\textcolor{omegaTableGreen}{1.13$\times$}) & 1848 (\textcolor{omegaTableGreen}{1.08$\times$}) & $^*$ \\
    \quad + \paper, $\lambda=0.03$ & 6034 (\textcolor{omegaTableGreen}{1.24$\times$}) & 1985 (\textcolor{omegaTableGreen}{1.17$\times$}) & $^*$ \\
    \quad + \paper, $\lambda=0.05$ & 6314 (\best{1.31$\times$}) & 2053 (\best{1.21$\times$}) & $^*$ \\
    \midrule
    FlashGS & 2457 & 1239 & 359 \\
    \quad + \paper, $\lambda=0.01$ & 3475 (\textcolor{omegaTableGreen}{1.44$\times$}) & 1553 (\textcolor{omegaTableGreen}{1.27$\times$}) & 449 (\textcolor{omegaTableGreen}{1.27$\times$}) \\
    \quad + \paper, $\lambda=0.03$ & 4083 (\textcolor{omegaTableGreen}{1.72$\times$}) & 1798 (\textcolor{omegaTableGreen}{1.49$\times$}) & 535 (\textcolor{omegaTableGreen}{1.54$\times$}) \\
    \quad + \paper, $\lambda=0.05$ & 4442 (\best{1.89$\times$}) & 1944 (\best{1.62$\times$}) & 589 (\best{1.71$\times$}) \\
    \midrule
    Speedy-Splat & 1724 & 674 & 204 \\
    \quad + \paper, $\lambda=0.01$ & 2144 (\textcolor{omegaTableGreen}{1.24$\times$}) & 783 (\textcolor{omegaTableGreen}{1.17$\times$}) & 241 (\textcolor{omegaTableGreen}{1.20$\times$}) \\
    \quad + \paper, $\lambda=0.03$ & 2429 (\textcolor{omegaTableGreen}{1.41$\times$}) & 887 (\textcolor{omegaTableGreen}{1.34$\times$}) & 279 (\textcolor{omegaTableGreen}{1.40$\times$}) \\
    \quad + \paper, $\lambda=0.05$ & 2612 (\best{1.53$\times$}) & 958 (\best{1.45$\times$}) & 305 (\best{1.54$\times$}) \\
    \midrule
    Seele (plain) & 1151 & 224 & 59 \\
    \midrule
    Seele (CR) & 2028 & 557 & 148 \\
    \quad + \paper, $\lambda=0.01$ & 2471 (\textcolor{omegaTableGreen}{1.22$\times$}) & 687 (\textcolor{omegaTableGreen}{1.26$\times$}) & 180 (\textcolor{omegaTableGreen}{1.24$\times$}) \\
    \quad + \paper, $\lambda=0.03$ & 2768 (\textcolor{omegaTableGreen}{1.37$\times$}) & 778 (\textcolor{omegaTableGreen}{1.44$\times$}) & 206 (\textcolor{omegaTableGreen}{1.43$\times$}) \\
    \quad + \paper, $\lambda=0.05$ & 2918 (\best{1.46$\times$}) & 830 (\best{1.55$\times$}) & 222 (\best{1.56$\times$}) \\
    \midrule
    Seele (full) & 2168 & 556 & 143 \\
    \quad + \paper, $\lambda=0.01$ & 2625 (\textcolor{omegaTableGreen}{1.22$\times$}) & 684 (\textcolor{omegaTableGreen}{1.26$\times$}) & 175 (\textcolor{omegaTableGreen}{1.24$\times$}) \\
    \quad + \paper, $\lambda=0.03$ & 2909 (\textcolor{omegaTableGreen}{1.36$\times$}) & 770 (\textcolor{omegaTableGreen}{1.44$\times$}) & 198 (\textcolor{omegaTableGreen}{1.42$\times$}) \\
    \quad + \paper, $\lambda=0.05$ & 3105 (\best{1.46$\times$}) & 831 (\best{1.56$\times$}) & 216 (\best{1.57$\times$}) \\
    \bottomrule
  \end{tabular*}
\end{table}

\Cref{tab:kernel} compares each gated run with its ungated counterpart on the same rasterizer. At $\lambda=0.03$, adding \paper speeds up the knee model for every tested configuration reported at 4K or 8K, from $1.17\times$ on HiGS at 4K to $1.54\times$ on FlashGS at 8K.
Unlike in \cref{tab:native}, speedups in \cref{tab:kernel} do not always grow with resolution. On fast rasterizers like HiGS, scheduling more tiles at higher resolutions may account for a larger share of frame time, leaving a smaller fraction for gating to save. MaskGaussian is similar, with larger relative gains over its slower baselines (supplementary material).

To measure the overhead of evaluating the gate, we compare it with rendering the same preselected subset, with selection and gathering outside the timed region.
The gate adds $2.5\%$ to frame time on average at the evaluation resolution, $1.1\%$ at 4K, and $0.4\%$ at 8K.
Across 195 models, the two outputs differ in PSNR by at most $2\times10^{-6}$\,dB.
Along smooth camera paths, the mean absolute RGB difference between consecutive renders stays within $1\%$ of the corresponding value for $K+\mathrm{ft}$, on average across scenes (supplementary material).
Each scene's slowest test view gains about as much as its average view (supplementary material).

\subsection{Ablation studies}
\label{sec:exp_ablation}

\begin{table}[tbp]
  \centering
  \omegatablestyle
  \caption{Ablations from Global mask (knee) at $\lambda=0.03$ (evaluation resolution), relative to K+ft. Further pruning is matched to the joint model's speed.}
  \label{tab:ablation}
  \begin{tabular*}{\linewidth}{@{\extracolsep{\fill}}lccc@{}}
    \toprule
    Variant & $\Delta$PSNR & $\Delta$LPIPS & Speedup \\
    \midrule
    \paper (joint) & $-0.20$ & $+0.011$ & $1.28\times$ \\
    \paper (frozen) & $-0.53$ & $+0.018$ & $1.25\times$ \\
    Further pruning & $-0.65$ & $+0.042$ & $1.28\times$ \\
    \bottomrule
  \end{tabular*}
\end{table}

\paragraph{Frozen Gaussian primitives.}
We test compensation by freezing all Gaussian attributes and learning only the gates, denoted \paper (frozen); the full method is \paper (joint).
Only the soft phase runs, since no parameters could change in the hard phase.
The frozen primitives cannot compensate for lost contributions.
At $\lambda=0.03$, the frozen and joint models use $0.587$ and $0.567$ of K+ft's tile work, respectively.
At equal tile work, interpolated per scene along the joint curve, \paper (frozen) loses $0.13$\,dB against \paper (joint) at $\lambda=0.01$ and $0.34$\,dB at $\lambda=0.03$.
Playroom is an exception: its knee model retains only 13\% of the original 3DGS Gaussians, leaving less room for compensation.

\paragraph{Direction dependence.}
Removing the directional term gives the global mask used in further pruning.
\Cref{tab:ablation} compares it with \paper (joint) by interpolating the further-pruning curve at the joint model's speed in each scene.

\paragraph{Culling without compensation.}
\begin{figure}[t]
  \centering
  \includegraphics[width=\linewidth]{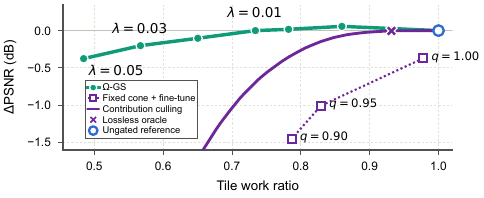}
  \caption{Tile work (primitives traversed by each tile's slowest pixel) and $\Delta$PSNR relative to the ungated reference, averaged over 13 scenes. Contribution culling removes primitives per view by ascending test-view contribution, without fine-tuning; the oracle removes only zero contributions. Fixed cone + fine-tune sets each cone once from training views to keep a contribution share $q$, then fine-tunes the Gaussians ($q=0.80$: $-2.51$\,dB, off-range).}
  \label{fig:contribution_culling}
\end{figure}

\Cref{fig:contribution_culling} tests per-view culling without compensation.
Culling only primitives with zero contribution ($w_i^v=0$) removes an average of $16.6\%$ of the primitives inside the view frustum across 13 scenes.
This leaves $93\%$ of the tile work and gives a speedup of about $1.08\times$.
We then remove more primitives in order of increasing contribution without fine-tuning.
At $57\%$ of the original tile work, PSNR drops by $3.23$\,dB on average.
At $\lambda=0.03$, \paper reaches similar tile work with a PSNR drop of only $0.20$\,dB and uses no test views during training.
The single-cone analysis also shows that, on average across scenes, about $40\%$ of primitives need at most $75\%$ of their visible training views to retain at least $90\%$ of their total contribution.
See \cref{sec:supp_oracle,sec:supp_cone}.

\paragraph{Storage.}

\begin{table}[tbp]
  \centering
  \omegatablestyle
  \caption{Mean uncompressed model size over 13 scenes.}
  \label{tab:storage}
  \setlength{\tabcolsep}{0.8pt}
  \begin{tabular*}{\linewidth}{@{\extracolsep{\fill}}lcccccc@{}}
    \toprule
    & 3DGS & $K+\mathrm{ft}$ & \multicolumn{2}{c}{PUP \& GHAP} & Seele clusters & \paper \\
    \midrule
    \#G (M) & 3.06 & 0.76 & 0.38\,{\scriptsize(50\%)} & 0.23\,{\scriptsize(30\%)} & 11.43 & 0.76 \\
    Storage (MB) & 759 & 188 & 94\,{\scriptsize(50\%)} & 56\,{\scriptsize(30\%)} & $\approx$2,697 & 200 \\
    \bottomrule
  \end{tabular*}
\end{table}

Each gate adds four scalars ($16$ bytes), or $6.8\%$ of an uncompressed 3DGS primitive's $59$ scalars ($236$ bytes), and one dot product per view.
For the knee models, mean total storage is 200~MB for \paper (\cref{tab:storage}; compared with 2,697~MB for all 24 Seele groups, $13.5\times$ as much).

\section{Conclusion}
\label{sec:conclusion}
\paper learns a retention cone for each Gaussian primitive and skips it before projection when the viewing direction falls outside the cone. Joint training lets the remaining primitives compensate for lost contributions. At $\lambda=0.01$, \paper speeds up rendering from all four pruned starting points on gsplat with little change in mean PSNR at the evaluation resolution. From the knee model, it achieves higher mean PSNR than further pruning at matched speeds.

\paragraph{Limitations.}
A single cone cannot isolate two disjoint ranges of useful viewing directions. The PSNR advantage over further pruning varies across scenes. Future work could investigate why speedups are smaller on Deep Blending and how to improve them. Speedups also depend on the rasterizer and device.
Gates that switch repeatedly near the cutoff may cause flicker; separate opening and closing thresholds could reduce it.
Scene edits that change occlusion may require re-optimizing the affected gates. We use the same cost weight across scenes for each setting; future work could choose it per scene to meet a target quality loss.

\section*{LLM Usage Statement}
During the preparation of this manuscript, the authors used ChatGPT and Claude to assist with drafting and polishing the paper, searching the literature and collecting citations, testing prototypes, implementing code, and adjusting \LaTeX{} formatting.

{
    \small
    \bibliographystyle{ieeenat_fullname}
    \bibliography{main}
}

\clearpage
\setcounter{page}{1}
\renewcommand{\thepage}{S\arabic{page}}
\maketitlesupplementary
\setcounter{section}{0}
\setcounter{table}{0}
\renewcommand{\thesection}{S\arabic{section}}
\renewcommand{\thetable}{S\arabic{table}}
\renewcommand{\theHsection}{S\arabic{section}}
\renewcommand{\theHtable}{S\arabic{table}}
\renewcommand{\topfraction}{0.85}\renewcommand{\bottomfraction}{0.5}\renewcommand{\textfraction}{0.1}
\renewcommand{\floatpagefraction}{0.7}\renewcommand{\dbltopfraction}{0.85}\renewcommand{\dblfloatpagefraction}{0.7}
\setcounter{topnumber}{3}\setcounter{bottomnumber}{2}\setcounter{totalnumber}{5}\setcounter{dbltopnumber}{3}

\section{Parameter measurement and selection}
\label{sec:supp_setup}
\paragraph{Frozen settings.}
\begin{table}[tbp]
  \centering
  \omegatablestyle
  \caption{Frozen training settings of \paper and the reason for each value.}
  \label{tab:supp_settings}
  \begin{tabular*}{\linewidth}{@{\extracolsep{\fill}}>{\raggedright\arraybackslash}p{0.30\linewidth}>{\raggedright\arraybackslash}p{0.62\linewidth}@{}}
    \toprule
    Setting & Value and reason \\
    \midrule
    Gate axis at initialization & Contribution-weighted mean viewing direction over the training views. \\
    \midrule
    Gate offset at initialization & $b_i=-1.5$: since $|\hat{\mathbf{n}}_i\cdot\mathbf{d}_i|\le 1$, soft gates start near one at $\tau_0=0.2$, keeping initial renders close to $K$. \\
    \midrule
    Training steps & 5,000, the budget of K+ft, so that gains do not come from longer training; 10,000 steps in \cref{sec:supp_longer}. \\
    \midrule
    Soft phase & First $80\%$ of the steps, then 1,000 hard-gate steps; other fractions in \cref{sec:supp_robust}. \\
    \midrule
    Temperature & Annealed exponentially from $0.2$ to $0.02$; other final values in \cref{sec:supp_robust}. \\
    \midrule
    Gate learning rate & $5\times10^{-3}$; other values in \cref{sec:supp_robust}. \\
    \midrule
    Gaussian learning rates and loss & As in 3DGS fine-tuning; $0.8\,\mathcal{L}_1 + 0.2\,(1-\mathrm{SSIM})$. \\
    \midrule
    Cost & Tile coverage; the tile-work cost only shifts the operating point along the same curve (\cref{sec:supp_cost}). \\
    \midrule
    Supervision & Ground-truth images; self-distillation in \cref{sec:supp_sd}. \\
    \midrule
    $\lambda$ & $\{0.0025, 0.006632, 0.01, 0.018, 0.03, 0.05\}$; calibration and range below. \\
    \bottomrule
  \end{tabular*}
\end{table}

We chose the settings of \paper on four parameter-evaluation scenes, described below, and froze them before the main experiment; every result on the 13 scenes uses them unchanged.
\Cref{tab:supp_settings} lists each setting and the reason for its value.

\paragraph{Range of $\lambda$.}
\begin{figure}[tbp]
  \centering
  \includegraphics[width=\linewidth]{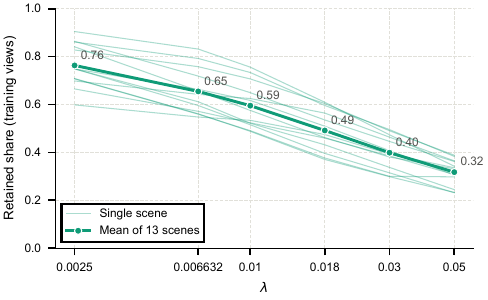}
  \caption{Retained share of tile coverage on the training views after 5,000 steps against $\lambda$, Global mask (knee) + \paper in the main experiment. Thin lines are single scenes; the thick line is the mean over 13 scenes.}
  \label{fig:supp_lambda_calib}
\end{figure}

We chose $\lambda$ by the share of tile coverage that the gates retain on the training views after the full 5,000 steps.
\Cref{fig:supp_lambda_calib} shows this share for the Global mask (knee) models of the main experiment: the six values, from $0.0025$ to $0.05$, step it down from $0.76$ to $0.32$ on average over the 13 scenes, and the values reported in the main tables, $\lambda=0.01$, $0.03$, and $0.05$, retain $0.59$, $0.40$, and $0.32$.
We stop at $0.05$: there PSNR drops by $0.29$--$0.51$\,dB on the four parameter-evaluation scenes while the speedup at 4K reaches $1.40$--$2.00\times$ (\cref{tab:supp_scene_l0}).
\Cref{tab:supp_lambda} confirms the same range on all 13 scenes.

\paragraph{Selection of parameter-evaluation scenes.}
\begin{table}[tbp]
  \centering
  \omegatablestyle
  \caption{Ranks of the four parameter-evaluation scenes among all 13 scenes, from 1 (lowest value) to 13 (highest), for Global mask (knee) + \paper at $\lambda=0.03$. Tied values share a range of ranks.}
  \label{tab:supp_dev_scenes}
  \begin{tabular*}{\linewidth}{@{\extracolsep{\fill}}lcccc@{}}
    \toprule
    Property & Counter & Kitchen & Room & Stump \\
    \midrule
    Gate flip rate & 3 & 5 & 1 & 13 \\
    Visible pops & 3 & 5 & 1 & 8 \\
    Remaining tile work & 2 & 1 & 4 & 11 \\
    Speedup, eval. & 10 & 13 & 5 & 4 \\
    Speedup, 4K & 13 & 12 & 9 & 4 \\
    Speedup, 8K & 13 & 12 & 10 & 3 \\
    \bottomrule
  \end{tabular*}
\end{table}

To evaluate settings quickly on scenes of different kinds, we use four scenes: Counter, Kitchen, and Room, which are indoor scenes, and Stump, an outdoor vegetation scene whose primitives are often visible from opposite sides.
These scenes cover the properties that most affect \paper: how strongly primitives depend on the viewing direction and how much rendering work the gate can remove.
\Cref{tab:supp_dev_scenes} gives their ranks among all 13 scenes, using Global mask (knee) + \paper from the main experiment.
Among the 13 scenes, Room has the lowest gate flip rate and the fewest visible pops, Kitchen the lowest remaining tile work and the highest speedup at the evaluation resolution, Counter the highest speedup at 4K and 8K, and Stump the highest gate flip rate.

\section{Supplement to the main results}
\label{sec:supp_main_results}

\subsection{Quality changes and speedups across starting points and \texorpdfstring{$\lambda$}{λ}}
\label{sec:supp_main_lambda}
\begin{table*}[tp]
  \centering
  \omegatablestyle
  \caption{Starting points of Table~1 of the main paper at all three values of $\lambda$, mean over 13 scenes on gsplat. $\Delta$PSNR (dB) and speedups are relative to the K+ft of each starting point; for Seele clusters, the reference is its ungated group models.}
  \label{tab:supp_main_lambda}
  \begin{tabular*}{\linewidth}{@{\extracolsep{\fill}}lc cccc@{}}
    \toprule
    & & & \multicolumn{3}{c}{Speedup over K+ft} \\
    \cmidrule(l){4-6}
    Starting point & $\lambda$ & $\Delta$PSNR & Eval. & 4K & 8K \\
    \midrule
    Speedy-Splat & 0.01 & $-0.03$ & 1.11$\times$ & 1.27$\times$ & 1.34$\times$ \\
     & 0.03 & $-0.23$ & 1.18$\times$ & 1.42$\times$ & 1.57$\times$ \\
     & 0.05 & $-0.40$ & 1.19$\times$ & 1.50$\times$ & 1.69$\times$ \\
    \midrule
    MaskGaussian & 0.01 & $+0.01$ & 1.39$\times$ & 1.48$\times$ & 1.46$\times$ \\
     & 0.03 & $-0.13$ & 1.64$\times$ & 1.85$\times$ & 1.84$\times$ \\
     & 0.05 & $-0.28$ & 1.76$\times$ & 2.07$\times$ & 2.07$\times$ \\
    \midrule
    PUP 3D-GS (50\%) & 0.01 & $-0.02$ & 1.12$\times$ & 1.22$\times$ & 1.25$\times$ \\
     & 0.03 & $-0.18$ & 1.20$\times$ & 1.38$\times$ & 1.46$\times$ \\
     & 0.05 & $-0.33$ & 1.24$\times$ & 1.46$\times$ & 1.59$\times$ \\
    \midrule
    GHAP (50\%) & 0.01 & $-0.02$ & 1.09$\times$ & 1.19$\times$ & 1.23$\times$ \\
     & 0.03 & $-0.25$ & 1.15$\times$ & 1.34$\times$ & 1.43$\times$ \\
     & 0.05 & $-0.38$ & 1.23$\times$ & 1.42$\times$ & 1.55$\times$ \\
    \midrule
    PUP 3D-GS (30\%) & 0.01 & $-0.03$ & 1.11$\times$ & 1.18$\times$ & 1.21$\times$ \\
     & 0.03 & $-0.16$ & 1.18$\times$ & 1.31$\times$ & 1.39$\times$ \\
     & 0.05 & $-0.27$ & 1.21$\times$ & 1.39$\times$ & 1.50$\times$ \\
    \midrule
    GHAP (30\%) & 0.01 & $-0.02$ & 1.08$\times$ & 1.17$\times$ & 1.22$\times$ \\
     & 0.03 & $-0.21$ & 1.13$\times$ & 1.28$\times$ & 1.39$\times$ \\
     & 0.05 & $-0.35$ & 1.16$\times$ & 1.34$\times$ & 1.48$\times$ \\
    \midrule
    Seele clusters & 0.01 & $-0.06$ & 1.16$\times$ & 1.24$\times$ & 1.24$\times$ \\
     & 0.03 & $-0.25$ & 1.27$\times$ & 1.44$\times$ & 1.48$\times$ \\
     & 0.05 & $-0.40$ & 1.33$\times$ & 1.56$\times$ & 1.64$\times$ \\
    \bottomrule
  \end{tabular*}
\end{table*}

Table~1 of the main paper reports $\lambda=0.01$ and $0.03$ at the evaluation resolution.
\Cref{tab:supp_main_lambda} adds $\lambda=0.05$ and the speedups at 4K and 8K for each starting point, averaged over the 13 scenes.
On every starting point, a larger $\lambda$ gives a larger speedup at all three resolutions: at $\lambda=0.05$, Speedy-Splat + \paper reaches $1.50\times$ at 4K and $1.69\times$ at 8K, and MaskGaussian + \paper reaches $2.07\times$ at both.
The cost in quality also grows with $\lambda$: at $\lambda=0.05$, PSNR drops by $0.40$\,dB on Speedy-Splat and Seele clusters and by $0.33$\,dB on PUP 3D-GS ($50\%$).
The table also adds PUP 3D-GS and GHAP keeping $30\%$ of the primitives of K+ft. Adding \paper to them changes PSNR by $-0.03$ and $-0.02$\,dB at $\lambda=0.01$ and by $-0.16$ and $-0.21$\,dB at $\lambda=0.03$, about as much as on the $50\%$ models in Table~1 of the main paper. At $\lambda=0.03$ the gates keep $0.36$ and $0.34$ of the tile coverage in the test views. At $\lambda=0.05$ the changes are $-0.27$ and $-0.35$\,dB, close to the $-0.33$ and $-0.38$\,dB of PUP 3D-GS and GHAP keeping $50\%$. On the $30\%$ models, \paper at $\lambda=0.03$ renders $1.18\times$ and $1.13\times$ faster at the evaluation resolution and $1.39\times$ at 8K.

\subsection{Equal training steps}
\label{sec:supp_equal_steps}
\begin{table*}[tp]
  \centering
  \omegatablestyle
  \caption{Comparison from the same Global mask (knee) model $K$ on 13 scenes. PUP 3D-GS, GHAP, and \paper each use 5,000 additional training steps. Seele uses 1,000 steps per camera group; its group models are rendered on gsplat for both quality and timing, each test view with the group that Seele assigns to it.}
  \label{tab:supp_from_k}
  \begin{tabular*}{\linewidth}{@{\extracolsep{\fill}}llccc ccc@{}}
    \toprule
    & & \multicolumn{3}{c}{Quality at evaluation resolution} & \multicolumn{3}{c}{Speedup over $K+\mathrm{ft}$} \\
    \cmidrule(lr){3-5}\cmidrule(lr){6-8}
    Method & Setting & PSNR$\uparrow$ & SSIM$\uparrow$ & LPIPS$\downarrow$ & Eval. & 4K & 8K \\
    \midrule
    $K+\mathrm{ft}$ & & 27.07 & 0.828 & 0.278 & 1.00$\times$ & 1.00$\times$ & 1.00$\times$ \\
    PUP 3D-GS~\cite{suppref:pup2025} & Keep 65\% & 26.93 & 0.823 & 0.289 & 1.07$\times$ & 1.08$\times$ & 1.06$\times$ \\
     & Keep 50\% & 26.60 & 0.814 & 0.303 & 1.12$\times$ & 1.13$\times$ & 1.10$\times$ \\
     & Keep 30\% & 25.77 & 0.790 & 0.340 & 1.22$\times$ & 1.21$\times$ & 1.16$\times$ \\
    GHAP~\cite{suppref:gaussianherding2025} & Keep 65\% & 26.93 & 0.819 & 0.300 & 1.15$\times$ & 1.13$\times$ & 1.11$\times$ \\
     & Keep 50\% & 26.75 & 0.811 & 0.317 & 1.22$\times$ & 1.20$\times$ & 1.16$\times$ \\
     & Keep 30\% & 26.29 & 0.790 & 0.351 & 1.33$\times$ & 1.31$\times$ & 1.25$\times$ \\
    Seele clusters~\cite{suppref:seele2026} & & 27.26 & 0.832 & 0.274 & 1.02$\times$ & 1.01$\times$ & 1.01$\times$ \\
    \midrule
    \paper & $\lambda=0.01$ & 27.07 & 0.828 & 0.280 & 1.16$\times$ & 1.24$\times$ & 1.24$\times$ \\
     & $\lambda=0.03$ & 26.87 & 0.824 & 0.289 & 1.28$\times$ & 1.45$\times$ & 1.50$\times$ \\
     & $\lambda=0.05$ & 26.70 & 0.821 & 0.297 & 1.34$\times$ & 1.57$\times$ & 1.67$\times$ \\
    \bottomrule
  \end{tabular*}
\end{table*}

\begin{table*}[tp]
  \centering
  \omegatablestyle
  \caption{Adding \paper versus continuing ungated fine-tuning from the same knee $K+\mathrm{ft}$ on 13 scenes. Both variants train for 5,000 more steps. Each FPS pair gives the ungated and gated timings from the same run on gsplat.}
  \label{tab:supp_equal_steps}
  \begin{tabular*}{\linewidth}{@{\extracolsep{\fill}}lccc ccc ccc@{}}
    \toprule
    & \multicolumn{3}{c}{Quality at evaluation resolution} & \multicolumn{3}{c}{FPS (speedup over extra ungated fine-tuning)} & \multicolumn{3}{c}{Speedup over $K+\mathrm{ft}$} \\
    \cmidrule(lr){2-4}\cmidrule(lr){5-7}\cmidrule(lr){8-10}
    Variant & PSNR$\uparrow$ & SSIM$\uparrow$ & LPIPS$\downarrow$ & Eval. & 4K & 8K & Eval. & 4K & 8K \\
    \midrule
    Extra ungated fine-tuning & 27.10 & 0.829 & 0.276 & & & & & & \\
    \paper\ ($\lambda=0.01$) & 27.10 & 0.829 & 0.278 & $1051\to1213$ (1.16$\times$) & $419\to511$ (1.24$\times$) & $132\to163$ (1.25$\times$) & 1.15$\times$ & 1.22$\times$ & 1.22$\times$ \\
    \paper\ ($\lambda=0.03$) & 26.91 & 0.825 & 0.286 & $1048\to1313$ (1.27$\times$) & $417\to587$ (1.45$\times$) & $132\to193$ (1.50$\times$) & 1.26$\times$ & 1.42$\times$ & 1.46$\times$ \\
    \paper\ ($\lambda=0.05$) & 26.76 & 0.822 & 0.294 & $1053\to1383$ (1.34$\times$) & $419\to632$ (1.57$\times$) & $132\to211$ (1.66$\times$) & 1.33$\times$ & 1.54$\times$ & 1.62$\times$ \\
    \bottomrule
  \end{tabular*}
\end{table*}

In Table~1 of the main paper, PUP 3D-GS and GHAP start from K+ft and fine-tune for 5,000 steps, so they train 5,000 steps longer than \paper, which starts from $K$.
We remove this difference in two ways.
\Cref{tab:supp_from_k} starts every method from the same knee model $K$ with 5,000 training steps (1,000 per camera group for Seele). PUP 3D-GS and GHAP change by at most $0.05$\,dB PSNR from their results starting from K+ft, and \paper at $\lambda=0.03$ keeps $26.87$\,dB at $1.28\times$, against $26.29$\,dB at $1.33\times$ for GHAP keeping $30\%$.
Seele's group models reach $27.26$\,dB, $0.19$\,dB above K+ft, because each group is fine-tuned only on the training views assigned to it. They store all 24 groups and render $1.02\times$ faster than K+ft on gsplat.
\Cref{tab:supp_equal_steps} instead gives \paper the extra steps: from the same K+ft, adding \paper for 5,000 steps gives $26.91$\,dB at $\lambda=0.03$, against $27.10$\,dB for ungated fine-tuning with the same steps, and renders $1.27\times$ faster than that ungated model at the evaluation resolution and $1.50\times$ faster at 8K.

\subsection{High-resolution refit}
\label{sec:supp_hires}
\begin{figure*}[tp]
  \centering
  \includegraphics[width=\linewidth]{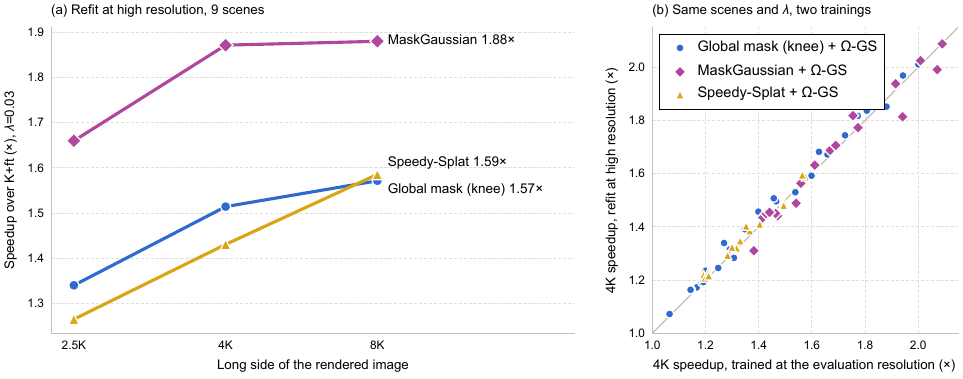}
  \caption{High-resolution refit, nine Mip-NeRF 360 scenes on gsplat. (a) Speedup over K+ft against the long side of the rendered image, at $\lambda = 0.03$. (b) 4K speedup of each scene, starting point, and $\lambda$ after refitting at high resolution, against the same model trained at the evaluation resolution; the diagonal marks equal speedup.}
  \label{fig:supp_hires}
\end{figure*}

\begin{table*}[tp]
  \centering
  \omegatablestyle
  \setlength{\tabcolsep}{0.85pt}
  \caption{High-resolution refitting by scene on gsplat at $\lambda=0.03$. Quality changes on the original photographs and speedups at 4K and 8K are relative to the corresponding refit K+ft. PSNR changes are in dB.}
  \label{tab:supp_native_per_scene}
  \begin{tabular*}{\linewidth}{@{\extracolsep{\fill}}l rrrr rrrr rrrr rrrr@{}}
    \toprule
     & \multicolumn{4}{c}{Knee} & \multicolumn{4}{c}{Aggressive} & \multicolumn{4}{c}{Speedy-Splat} & \multicolumn{4}{c}{MaskGaussian} \\
    \cmidrule(lr){2-5}\cmidrule(lr){6-9}\cmidrule(lr){10-13}\cmidrule(lr){14-17}
    Scene & $\Delta$PSNR & $\Delta$LPIPS & 4K & 8K & $\Delta$PSNR & $\Delta$LPIPS & 4K & 8K & $\Delta$PSNR & $\Delta$LPIPS & 4K & 8K & $\Delta$PSNR & $\Delta$LPIPS & 4K & 8K \\
    \midrule
    Bicycle & $-0.13$ & $+0.007$ & 1.507 & 1.508 & $-0.19$ & $+0.007$ & 1.314 & 1.378 & $-0.14$ & $+0.003$ & 1.493 & 1.584 & $-0.02$ & $+0.004$ & 1.991 & 1.936 \\
    Flowers & $-0.42$ & $+0.004$ & 1.245 & 1.282 & $-0.41$ & $+0.003$ & 1.159 & 1.222 & $-0.11$ & $+0.002$ & 1.326 & 1.471 & $-0.26$ & $+0.003$ & 1.688 & 1.631 \\
    Garden & $-0.03$ & $+0.012$ & 1.596 & 1.615 & $-0.10$ & $+0.010$ & 1.272 & 1.357 & $-0.06$ & $+0.004$ & 1.403 & 1.550 & $+0.09$ & $+0.009$ & 1.814 & 1.847 \\
    Stump & $-0.20$ & $+0.005$ & 1.339 & 1.471 & $-0.29$ & $+0.007$ & 1.196 & 1.328 & $-0.26$ & $+0.004$ & 1.320 & 1.472 & $-0.13$ & $+0.006$ & 1.938 & 1.920 \\
    Treehill & $-0.19$ & $+0.003$ & 1.163 & 1.242 & $-0.15$ & $+0.003$ & 1.084 & 1.140 & $-0.21$ & $+0.001$ & 1.323 & 1.497 & $-0.19$ & $+0.006$ & 1.818 & 1.799 \\
    Bonsai & $-0.21$ & $+0.009$ & 1.592 & 1.698 & $-0.33$ & $+0.010$ & 1.391 & 1.535 & $-0.39$ & $+0.007$ & 1.347 & 1.549 & $-0.22$ & $+0.008$ & 1.706 & 1.835 \\
    Counter & $-0.17$ & $+0.011$ & 1.837 & 1.865 & $-0.29$ & $+0.010$ & 1.557 & 1.628 & $-0.21$ & $+0.007$ & 1.588 & 1.723 & $-0.12$ & $+0.009$ & 2.025 & 2.054 \\
    Kitchen & $-0.13$ & $+0.011$ & 1.817 & 1.833 & $-0.08$ & $+0.011$ & 1.618 & 1.703 & $-0.28$ & $+0.006$ & 1.595 & 1.777 & $-0.14$ & $+0.008$ & 2.088 & 2.036 \\
    Room & $-0.33$ & $+0.007$ & 1.530 & 1.629 & $-0.38$ & $+0.007$ & 1.308 & 1.441 & $-0.28$ & $+0.004$ & 1.481 & 1.645 & $-0.32$ & $+0.007$ & 1.773 & 1.861 \\
    \bottomrule
  \end{tabular*}
\end{table*}

\Cref{fig:supp_hires} extends the high-resolution results of the main paper.
For the nine Mip-NeRF 360 scenes refit at high resolution, the speedup at $\lambda = 0.03$ grows from 2.5K to 4K on all three starting points, and it keeps growing to 8K on Global mask (knee) and Speedy-Splat ($1.57\times$ and $1.59\times$).
The 4K speedup hardly depends on the resolution at which the model was trained: over the 63 pairs of scene, starting point, and $\lambda$, the refit model differs from the model trained at the evaluation resolution by $+0.01\times$ on average and by at most $0.13\times$.
\Cref{tab:supp_native_per_scene} gives the refit results by scene at $\lambda=0.03$.

\subsection{Rasterizers performance}
\label{sec:supp_rasterizers}
\begin{table}[tbp]
  \centering
  \omegatablestyle
  \caption{Seele (full) at 8K. Each cell gives FPS, with the speedup over the ungated Seele (full) row of the same model in parentheses. Both columns cover 13 scenes.}
  \label{tab:supp_seele_full_8k}
  \begin{tabular*}{\linewidth}{@{\extracolsep{\fill}}lcc@{}}
    \toprule
    & Global mask (knee) & MaskGaussian \\
    \midrule
    Seele (full) & 143 & 106 \\
    \quad + \paper, $\lambda=0.01$ & 175 (1.24) & 149 (1.42) \\
    \quad + \paper, $\lambda=0.03$ & 198 (1.42) & 180 (1.73) \\
    \quad + \paper, $\lambda=0.05$ & 216 (1.57) & 197 (1.90) \\
    \bottomrule
  \end{tabular*}
\end{table}

\Cref{tab:supp_seele_full_8k} gives Seele (full) with \paper at 8K for both starting models.
Timings of every rasterizer with and without the gate on a laptop GPU with 8\,GB of memory are in \cref{sec:supp_laptop}.

\paragraph{Rasterizer baselines.}
\begin{table*}[tp]
  \centering
  \omegatablestyle
  \caption{Rasterizer timing on an RTX 5090 with the same ungated models. Averages are over 13 scenes ($^\dagger$ Bicycle with the fixed rasterizer, \cref{sec:supp_patches}). HiGS and gsplat run in separate processes; the speedup averages matched views. For Seele, timing covers the rasterizer call on prepared inputs. $^\ddagger$Seele's speedup is the ratio of its 13-scene mean FPS to that of gsplat. HiGS cannot render 8K (--, \cref{tab:supp_higs_smem}). These ungated timings come from a separate run; the FPS of the same rasterizer differs from the gated tables by up to $6\%$.}
  \label{tab:supp_rasterizers}
  \begin{tabular*}{\linewidth}{@{\extracolsep{\fill}}llccc@{}}
    \toprule
    & & \multicolumn{3}{c}{FPS (speedup over gsplat)} \\
    \cmidrule(lr){3-5}
    Rasterizer & K+ft model & Eval. & 4K & 8K \\
    \midrule
    FlashGS & Global mask (knee) & 2298 (2.24$\times$) & 1188 (2.87$\times$) & 352 (2.67$\times$) \\
    FlashGS & MaskGaussian & 1432 (1.97$\times$) & 790 (2.87$\times$) & 253 (2.81$\times$) \\
    FlashGS & Speedy-Splat & 3150 (2.62$\times$) & 1338 (3.01$\times$) & 357 (2.69$\times$) \\
    \midrule
    Speedy-Splat & Global mask (knee) & 1592 (1.55$\times$) & 647 (1.56$\times$) & 198 (1.51$\times$) \\
    Speedy-Splat & MaskGaussian & 1057 (1.45$\times$) & 458 (1.66$\times$)$^\dagger$ & 149 (1.65$\times$) \\
    Speedy-Splat & Speedy-Splat & 2124 (1.78$\times$) & 739 (1.66$\times$) & 207 (1.56$\times$) \\
    \midrule
    HiGS & Global mask (knee) & 4921 (4.87$\times$) & 1709 (4.20$\times$) & -- \\
    HiGS & MaskGaussian & 3499 (4.83$\times$) & 1396 (5.10$\times$) & -- \\
    \midrule
    Seele (plain) & Global mask (knee) & 1151 (1.15$\times$)$^\ddagger$ & 224 (0.53$\times$)$^\ddagger$ & 59 (0.44$\times$)$^\ddagger$ \\
    Seele (plain) & MaskGaussian & 676 (0.95$\times$)$^\ddagger$ & 138 (0.50$\times$)$^\ddagger$ & 37 (0.41$\times$)$^\ddagger$ \\
    Seele (CR) & Global mask (knee) & 2029 (2.03$\times$)$^\ddagger$ & 557 (1.33$\times$)$^\ddagger$ & 148 (1.10$\times$)$^\ddagger$ \\
    Seele (CR) & MaskGaussian & 1305 (1.84$\times$)$^\ddagger$ & 374 (1.36$\times$)$^\ddagger$ & 106 (1.18$\times$)$^\ddagger$ \\
    Seele (full) & Global mask (knee) & 2168 (2.17$\times$)$^\ddagger$ & 556 (1.33$\times$)$^\ddagger$ & 143 (1.07$\times$)$^\ddagger$ \\
    Seele (full) & MaskGaussian & 1445 (2.04$\times$)$^\ddagger$ & 385 (1.40$\times$)$^\ddagger$ & 106 (1.17$\times$)$^\ddagger$ \\
    \bottomrule
  \end{tabular*}
\end{table*}

To measure the effects of the rasterizer alone, we render the same K+ft model with gsplat and with the alternative rasterizer in each pair (\cref{tab:supp_rasterizers}).
We correct an index offset in the FlashGS tile renderer for these measurements.

\paragraph{Gated rasterizers on MaskGaussian.}
\begin{table}[tbp]
  \centering
  \omegatablestyle
  \setlength{\tabcolsep}{0.8pt}
  \caption{Rasterizer FPS of the MaskGaussian model across 13 scenes, in the layout of Table~3 of the main paper. Parentheses give speedup over the ungated row of the same rasterizer and path. HiGS exceeds the shared-memory limit at 8K (--, \cref{tab:supp_higs_smem}).}
  \label{tab:supp_kernel_maskgs}
  \begin{tabular*}{\linewidth}{@{\extracolsep{\fill}}lccc@{}}
    \toprule
    Rasterizer & Eval. & 4K & 8K \\
    \midrule
    gsplat & 708 & 275 & 91 \\
    \quad + \paper, $\lambda=0.01$ & 964 (1.39) & 403 (1.47) & 132 (1.46) \\
    \quad + \paper, $\lambda=0.03$ & 1108 (1.62) & 500 (1.84) & 165 (1.84) \\
    \quad + \paper, $\lambda=0.05$ & 1246 (1.76) & 571 (2.07) & 187 (2.07) \\
    \midrule
    HiGS & 3499 & 1396 & -- \\
    \quad + \paper, $\lambda=0.01$ & 4380 (1.26) & 1654 (1.19) & -- \\
    \quad + \paper, $\lambda=0.03$ & 5021 (1.46) & 1819 (1.31) & -- \\
    \quad + \paper, $\lambda=0.05$ & 5739 (1.60) & 1955 (1.38) & -- \\
    \midrule
    FlashGS & 1508 & 815 & 257 \\
    \quad + \paper, $\lambda=0.01$ & 2571 (1.83) & 1280 (1.59) & 378 (1.48) \\
    \quad + \paper, $\lambda=0.03$ & 3232 (2.35) & 1566 (1.97) & 469 (1.86) \\
    \quad + \paper, $\lambda=0.05$ & 3627 (2.68) & 1739 (2.19) & 526 (2.09) \\
    \midrule
    Speedy-Splat & 1120 & 474 & 152 \\
    \quad + \paper, $\lambda=0.01$ & 1590 (1.45) & 637 (1.35) & 202 (1.34) \\
    \quad + \paper, $\lambda=0.03$ & 1895 (1.74) & 752 (1.60) & 241 (1.61) \\
    \quad + \paper, $\lambda=0.05$ & 2076 (1.91) & 826 (1.77) & 268 (1.79) \\
    \midrule
    Seele (plain) & 676 & 138 & 37 \\
    \quad + \paper, $\lambda=0.01$ & 1053 (1.58) & 212 (1.55) & 56 (1.55) \\
    \quad + \paper, $\lambda=0.03$ & 1309 (1.97) & 275 (2.04) & 73 (2.02) \\
    \quad + \paper, $\lambda=0.05$ & 1476 (2.23) & 317 (2.35) & 83 (2.30) \\
    \midrule
    Seele (CR) & 1306 & 374 & 106 \\
    \quad + \paper, $\lambda=0.01$ & 1813 (1.40) & 553 (1.49) & 152 (1.45) \\
    \quad + \paper, $\lambda=0.03$ & 2131 (1.65) & 671 (1.82) & 183 (1.75) \\
    \quad + \paper, $\lambda=0.05$ & 2322 (1.80) & 732 (1.99) & 199 (1.92) \\
    \midrule
    Seele (full) & 1445 & 385 & 106 \\
    \quad + \paper, $\lambda=0.01$ & 1956 (1.37) & 552 (1.45) & 149 (1.42) \\
    \quad + \paper, $\lambda=0.03$ & 2302 (1.61) & 679 (1.80) & 180 (1.73) \\
    \quad + \paper, $\lambda=0.05$ & 2504 (1.76) & 742 (1.97) & 197 (1.90) \\
    \bottomrule
  \end{tabular*}
\end{table}

\begin{table*}[tp]
  \centering
  \omegatablestyle
  \setlength{\tabcolsep}{0.75pt}
  \caption{Per-scene 4K timing at $\lambda=0.03$. Each cell gives FPS before and after gating, with the paired speedup in parentheses. Seele (full) uses the same group subsets for both timings.}
  \label{tab:supp_kernel_per_scene}
  \begin{tabular*}{\linewidth}{@{\extracolsep{\fill}}l rrrrrrr@{}}
    \toprule
    Scene & gsplat & HiGS & FlashGS & Speedy-Splat & Seele (plain) & Seele (CR) & Seele (full) \\
    \midrule
    \multicolumn{8}{@{}l}{\emph{Global mask (knee)}} \\
    Bicycle & 351$\to$509 (1.45) & 1482$\to$1706 (1.15) & 1064$\to$1510 (1.43) & 570$\to$742 (1.31) & 172$\to$257 (1.51) & 463$\to$643 (1.40) & 463$\to$664 (1.45) \\
    Flowers & 480$\to$598 (1.25) & 1683$\to$1901 (1.13) & 1245$\to$1767 (1.44) & 736$\to$891 (1.22) & 256$\to$335 (1.32) & 646$\to$756 (1.19) & 643$\to$728 (1.15) \\
    Garden & 303$\to$483 (1.60) & 1386$\to$1639 (1.18) & 872$\to$1341 (1.54) & 488$\to$667 (1.37) & 181$\to$295 (1.63) & 433$\to$650 (1.51) & 453$\to$686 (1.53) \\
    Stump & 485$\to$614 (1.27) & 1678$\to$1855 (1.11) & 1294$\to$1737 (1.35) & 691$\to$853 (1.24) & 315$\to$419 (1.34) & 583$\to$740 (1.28) & 572$\to$768 (1.36) \\
    Treehill & 562$\to$640 (1.14) & 1763$\to$1912 (1.09) & 1571$\to$1863 (1.19) & 815$\to$930 (1.15) & 292$\to$360 (1.24) & 736$\to$823 (1.13) & 696$\to$821 (1.19) \\
    Bonsai & 371$\to$594 (1.61) & 1698$\to$2012 (1.19) & 1181$\to$1780 (1.52) & 634$\to$891 (1.41) & 194$\to$374 (1.94) & 496$\to$769 (1.56) & 491$\to$734 (1.51) \\
    Counter & 306$\to$556 (1.82) & 1603$\to$2023 (1.27) & 940$\to$1789 (1.91) & 545$\to$859 (1.58) & 169$\to$329 (1.96) & 432$\to$785 (1.83) & 416$\to$752 (1.82) \\
    Kitchen & 304$\to$539 (1.78) & 1521$\to$1935 (1.28) & 890$\to$1591 (1.80) & 506$\to$779 (1.55) & 177$\to$334 (1.91) & 425$\to$717 (1.71) & 414$\to$714 (1.74) \\
    Room & 389$\to$600 (1.54) & 1759$\to$2157 (1.23) & 1339$\to$2025 (1.51) & 685$\to$967 (1.41) & 200$\to$347 (1.73) & 541$\to$852 (1.58) & 540$\to$843 (1.56) \\
    Truck & 401$\to$568 (1.42) & 1827$\to$2113 (1.16) & 1171$\to$1754 (1.50) & 685$\to$892 (1.30) & 189$\to$298 (1.58) & 515$\to$759 (1.48) & 520$\to$745 (1.44) \\
    Train & 435$\to$564 (1.30) & 1808$\to$2021 (1.12) & 1250$\to$1740 (1.39) & 722$\to$872 (1.21) & 208$\to$305 (1.47) & 541$\to$727 (1.35) & 554$\to$719 (1.30) \\
    DrJohnson & 552$\to$695 (1.26) & 1986$\to$2256 (1.14) & 1680$\to$2234 (1.34) & 848$\to$1099 (1.30) & 274$\to$386 (1.42) & 733$\to$977 (1.35) & 730$\to$941 (1.30) \\
    Playroom & 509$\to$665 (1.31) & 2023$\to$2276 (1.13) & 1592$\to$2243 (1.42) & 841$\to$1095 (1.31) & 282$\to$422 (1.51) & 694$\to$919 (1.34) & 677$\to$892 (1.34) \\
    \midrule
    \multicolumn{8}{@{}l}{\emph{MaskGaussian}} \\
    Bicycle & 195$\to$396 (2.06) & 1014$\to$1419 (1.40) & 545$\to$1198 (2.22) & 330$\to$569 (1.74) & 81$\to$188 (2.35) & 283$\to$518 (1.85) & 291$\to$539 (1.88) \\
    Flowers & 301$\to$504 (1.68) & 1319$\to$1612 (1.23) & 844$\to$1452 (1.74) & 517$\to$711 (1.38) & 158$\to$256 (1.63) & 401$\to$620 (1.57) & 423$\to$661 (1.59) \\
    Garden & 209$\to$404 (1.94) & 1069$\to$1438 (1.35) & 554$\to$1137 (2.06) & 341$\to$563 (1.65) & 116$\to$244 (2.11) & 301$\to$559 (1.87) & 317$\to$606 (1.92) \\
    Stump & 255$\to$476 (1.90) & 1215$\to$1593 (1.31) & 735$\to$1382 (1.89) & 428$\to$673 (1.58) & 140$\to$272 (1.98) & 356$\to$620 (1.79) & 356$\to$643 (1.84) \\
    Treehill & 263$\to$453 (1.75) & 1244$\to$1545 (1.25) & 760$\to$1316 (1.75) & 445$\to$642 (1.46) & 128$\to$228 (1.81) & 362$\to$578 (1.64) & 371$\to$633 (1.74) \\
    Bonsai & 347$\to$585 (1.69) & 1656$\to$2096 (1.27) & 1089$\to$1872 (1.73) & 596$\to$898 (1.51) & 187$\to$370 (2.00) & 454$\to$785 (1.75) & 444$\to$773 (1.75) \\
    Counter & 264$\to$528 (2.01) & 1492$\to$2009 (1.35) & 817$\to$1744 (2.14) & 473$\to$827 (1.75) & 139$\to$318 (2.31) & 368$\to$769 (2.10) & 358$\to$739 (2.07) \\
    Kitchen & 223$\to$463 (2.09) & 1314$\to$1836 (1.40) & 610$\to$1410 (2.32) & 375$\to$683 (1.83) & 130$\to$274 (2.13) & 305$\to$625 (2.07) & 311$\to$620 (2.01) \\
    Room & 314$\to$553 (1.75) & 1666$\to$2118 (1.27) & 1114$\to$1973 (1.77) & 593$\to$924 (1.56) & 158$\to$316 (1.99) & 425$\to$781 (1.86) & 439$\to$764 (1.76) \\
    Truck & 280$\to$503 (1.79) & 1495$\to$1930 (1.29) & 771$\to$1516 (1.97) & 473$\to$742 (1.57) & 123$\to$249 (2.03) & 363$\to$650 (1.79) & 383$\to$651 (1.71) \\
    Train & 285$\to$497 (1.75) & 1507$\to$1955 (1.30) & 711$\to$1525 (2.15) & 478$\to$763 (1.60) & 122$\to$242 (2.00) & 361$\to$644 (1.79) & 389$\to$634 (1.63) \\
    DrJohnson & 311$\to$566 (1.81) & 1525$\to$2005 (1.31) & 941$\to$1862 (1.96) & 511$\to$845 (1.64) & 134$\to$278 (2.09) & 420$\to$764 (1.82) & 438$\to$756 (1.74) \\
    Playroom & 329$\to$574 (1.75) & 1628$\to$2096 (1.29) & 1071$\to$1973 (1.85) & 593$\to$938 (1.58) & 173$\to$342 (2.02) & 458$\to$810 (1.79) & 463$\to$805 (1.75) \\
    \bottomrule
  \end{tabular*}
\end{table*}

\begin{table*}[tp]
  \centering
  \omegatablestyle
  \caption{FPS on Seele's rasterizer across 13 scenes. Parentheses give speedup over Seele (plain) for the same starting model and resolution. CR is contribution-aware rasterization. Timing includes per-call attribute preparation in Seele's Python rendering function and excludes group loading; \cref{tab:supp_rasterizers} times the rasterizer call on prepared inputs.}
  \label{tab:supp_seele_paths}
  \begin{tabular*}{\linewidth}{@{\extracolsep{\fill}}lccc ccc@{}}
    \toprule
    & \multicolumn{3}{c}{Global mask (knee)} & \multicolumn{3}{c}{MaskGaussian} \\
    \cmidrule(lr){2-4}\cmidrule(lr){5-7}
    Path & Eval. & 4K & 8K & Eval. & 4K & 8K \\
    \midrule
    Seele (plain) & 702 (1.00$\times$) & 190 (1.00$\times$) & 54 (1.00$\times$) & 431 (1.00$\times$) & 119 (1.00$\times$) & 34 (1.00$\times$) \\
    Seele (CR) & 983 (1.38$\times$) & 391 (2.08$\times$) & 124 (2.31$\times$) & 642 (1.45$\times$) & 266 (2.24$\times$) & 89 (2.65$\times$) \\
    Seele (full) & 1178 (1.71$\times$) & 419 (2.23$\times$) & 124 (2.32$\times$) & 782 (1.84$\times$) & 292 (2.50$\times$) & 92 (2.75$\times$) \\
    \bottomrule
  \end{tabular*}
\end{table*}

\begin{table}[tbp]
  \centering
  \omegatablestyle
  \caption{Speedy-Splat at 8K on 13 scenes using the corrected rasterizer. Each cell gives FPS before and after adding \paper, with the paired speedup in parentheses.}
  \label{tab:supp_speedy_gates_8k}
  \begin{tabular*}{\linewidth}{@{\extracolsep{\fill}}lcc@{}}
    \toprule
    $\lambda$ & Global mask (knee) & MaskGaussian \\
    \midrule
    0.01 & $204\to241$ (1.19$\times$) & $152\to202$ (1.34$\times$) \\
    0.03 & $203\to279$ (1.40$\times$) & $152\to241$ (1.61$\times$) \\
    0.05 & $203\to305$ (1.54$\times$) & $152\to268$ (1.79$\times$) \\
    \bottomrule
  \end{tabular*}
\end{table}

The main paper reports gated rasterizer timings for the Global mask (knee) model.
\Cref{tab:supp_kernel_maskgs} repeats the measurement on MaskGaussian, with the same harness and the same 8K setting.
It also lists Seele (plain) with \paper, which the main paper omits.
\Cref{tab:supp_kernel_per_scene} gives the 4K timings at $\lambda=0.03$ by scene for both starting models, and \cref{tab:supp_speedy_gates_8k} gives Speedy-Splat with \paper at 8K for all three values of $\lambda$.

\subsection{Cross-method quality and performance comparisons}
\label{sec:supp_comparisons}
\begin{table*}[tp]
  \centering
  \omegatablestyle
  \caption{Absolute quality, FPS, and uncompressed storage (MB, $10^6$ bytes) across 13 scenes. Percentages in the PUP and GHAP row labels give the shares of K+ft primitives kept. \#G counts primitives in millions (per-view average for Seele, whose storage includes all 24 groups). HiGS cannot render 8K (\cref{tab:supp_higs_smem}).}
  \label{tab:supp_absolute}
  \begin{tabular*}{\linewidth}{@{\extracolsep{\fill}}l ccc ccc cc ccc@{}}
    \toprule
    & & & & & & & & & \multicolumn{3}{c}{FPS$\uparrow$} \\
    \cmidrule(lr){10-12}
    Method & Input & Iter. & Renderer & PSNR$\uparrow$ & SSIM$\uparrow$ & LPIPS$\downarrow$ & \#G & MB & Eval. & 4K & 8K \\
    \midrule
    3DGS~\cite{suppref:kerbl2023gaussiansplatting} & images & 30k & gsplat & 27.06 & 0.830 & 0.264 & 3.06 & 759 & 530 & 228 & 80 \\
    PUP 3D-GS~\cite{suppref:pup2025} (50\%) & K+ft & 5k & gsplat & 26.59 & 0.815 & 0.302 & 0.38 & 94 & 1151 & 462 & 142 \\
    PUP 3D-GS~\cite{suppref:pup2025} (30\%) & K+ft & 5k & gsplat & 25.72 & 0.790 & 0.340 & 0.23 & 56 & 1245 & 496 & 151 \\
    Speedy-Splat~\cite{suppref:speedysplat2025} & images & 30k + 5k & Speedy-Splat & 26.83 & 0.809 & 0.330 & 0.29 & 71 & 2124 & 739 & 207 \\
    MaskGaussian~\cite{suppref:maskgaussian2025} & images & 30k & gsplat & 27.16 & 0.832 & 0.266 & 1.35 & 334 & 730 & 286 & 95 \\
    GHAP~\cite{suppref:gaussianherding2025} (50\%) & K+ft & 5k & gsplat & 26.76 & 0.811 & 0.316 & 0.38 & 94 & 1241 & 490 & 150 \\
    GHAP~\cite{suppref:gaussianherding2025} (30\%) & K+ft & 5k & gsplat & 26.30 & 0.790 & 0.351 & 0.23 & 56 & 1346 & 532 & 162 \\
    Seele clusters~\cite{suppref:seele2026} & K+ft & 24$\times$1k & gsplat & 27.31 & 0.833 & 0.272 & 0.48 & 2697 & 1004 & 411 & 130 \\
    \midrule
    \paper\ ($\lambda=0.01$) & K & 5k & gsplat & 27.07 & 0.828 & 0.280 & 0.76 & 200 & 1171 & 509 & 164 \\
    \paper\ ($\lambda=0.03$) & K & 5k & gsplat & 26.87 & 0.824 & 0.289 & 0.76 & 200 & 1282 & 585 & 195 \\
    \paper\ ($\lambda=0.05$) & K & 5k & gsplat & 26.70 & 0.821 & 0.297 & 0.76 & 200 & 1345 & 633 & 215 \\
    \paper\ ($\lambda=0.01$) & K & 5k & HiGS & 27.07 & 0.828 & 0.280 & 0.76 & 200 & 5539 & 1855 & -- \\
    \paper\ ($\lambda=0.03$) & K & 5k & HiGS & 26.87 & 0.824 & 0.289 & 0.76 & 200 & 6054 & 1992 & -- \\
    \paper\ ($\lambda=0.05$) & K & 5k & HiGS & 26.70 & 0.821 & 0.297 & 0.76 & 200 & 6289 & 2061 & -- \\
    \midrule
    \paper\ ($\lambda=0.01$) & MaskGaussian & 5k & gsplat & 27.21 & 0.831 & 0.266 & 1.35 & 357 & 983 & 405 & 132 \\
    \paper\ ($\lambda=0.03$) & MaskGaussian & 5k & gsplat & 27.07 & 0.829 & 0.272 & 1.35 & 357 & 1142 & 504 & 165 \\
    \paper\ ($\lambda=0.01$) & MaskGaussian & 5k & HiGS & 27.21 & 0.831 & 0.266 & 1.35 & 357 & 4392 & 1654 & -- \\
    \paper\ ($\lambda=0.03$) & MaskGaussian & 5k & HiGS & 27.07 & 0.829 & 0.272 & 1.35 & 357 & 5000 & 1824 & -- \\
    \bottomrule
  \end{tabular*}
\end{table*}

\begin{table*}[tp]
  \centering
  \omegatablestyle
  \caption{Quality and speed after adding \paper on gsplat (13 scenes). Kept is the share of 3DGS primitives. The 3DGS comparison includes pruning. Quality is measured at the evaluation resolution. Results at $\lambda=0.05$ for Speedy-Splat and MaskGaussian are in \cref{tab:supp_main_lambda}.}
  \label{tab:gain}
  \begin{tabular*}{\linewidth}{@{\extracolsep{\fill}}lcc ccc ccc cc@{}}
    \toprule
    & & & \multicolumn{3}{c}{Change over K+ft} & \multicolumn{3}{c}{Speedup over K+ft} & \multicolumn{2}{c}{At 4K} \\
    \cmidrule(lr){4-6}\cmidrule(lr){7-9}\cmidrule(lr){10-11}
    Starting point & Kept & $\lambda$ & PSNR & SSIM & LPIPS & Eval. & 4K & 8K & FPS & Over 3DGS ($\Delta$PSNR) \\
    \midrule
    Global mask (knee) & 25\% & 0.01 & $+0.00$ & $-0.001$ & $+0.002$ & 1.16$\times$ & 1.23$\times$ & 1.24$\times$ & 419$\to$509 & 2.25$\times$ ($+0.02$) \\
     & & 0.03 & $-0.20$ & $-0.004$ & $+0.011$ & 1.28$\times$ & 1.44$\times$ & 1.50$\times$ & 418$\to$585 & 2.61$\times$ ($-0.19$) \\
     & & 0.05 & $-0.38$ & $-0.008$ & $+0.019$ & 1.35$\times$ & 1.56$\times$ & 1.66$\times$ & 420$\to$633 & 2.83$\times$ ($-0.36$) \\
    \midrule
    Global mask (aggressive) & 17\% & 0.01 & $-0.02$ & $-0.001$ & $+0.003$ & 1.10$\times$ & 1.15$\times$ & 1.18$\times$ & 517$\to$588 & 2.62$\times$ ($-0.18$) \\
     & & 0.03 & $-0.26$ & $-0.006$ & $+0.012$ & 1.18$\times$ & 1.28$\times$ & 1.37$\times$ & 519$\to$651 & 2.92$\times$ ($-0.42$) \\
     & & 0.05 & $-0.45$ & $-0.010$ & $+0.022$ & 1.22$\times$ & 1.35$\times$ & 1.49$\times$ & 516$\to$679 & 3.05$\times$ ($-0.60$) \\
    \midrule
    Speedy-Splat & 9\% & 0.01 & $-0.03$ & $-0.001$ & $+0.002$ & 1.11$\times$ & 1.27$\times$ & 1.34$\times$ & 450$\to$569 & 2.55$\times$ ($-0.26$) \\
     & & 0.03 & $-0.23$ & $-0.004$ & $+0.008$ & 1.18$\times$ & 1.42$\times$ & 1.57$\times$ & 452$\to$637 & 2.86$\times$ ($-0.45$) \\
    \midrule
    MaskGaussian & 42\% & 0.01 & $+0.01$ & $0.000$ & $+0.002$ & 1.39$\times$ & 1.48$\times$ & 1.46$\times$ & 276$\to$405 & 1.78$\times$ ($+0.15$) \\
     & & 0.03 & $-0.13$ & $-0.003$ & $+0.009$ & 1.64$\times$ & 1.85$\times$ & 1.84$\times$ & 276$\to$504 & 2.24$\times$ ($+0.01$) \\
    \bottomrule
  \end{tabular*}
\end{table*}

\Cref{tab:supp_absolute} gives absolute quality, frame rates, and storage for the models and rasterizers measured on RTX 5090.
\Cref{tab:gain} gives the gains from gating on gsplat at multiple cost weights, with final performance relative to the unpruned 3DGS model for reference.
In the main timing run, adding \paper at $\lambda=0.01$ to the knee model on HiGS gives a $10.6\times$ speedup at the evaluation resolution over unpruned 3DGS on gsplat, with $+0.02$\,dB PSNR.
The Seele rows rendered with gsplat use its group models. \Cref{tab:supp_seele_paths} separates the effect of contribution-aware rasterization from the effect of using the group models on Seele's own rasterizer.
\Cref{sec:supp_m0} adds \paper to unpruned 3DGS, \cref{sec:supp_lod} compares with level-of-detail methods, and \cref{sec:supp_compare_gallery} shows a qualitative comparison with PUP 3D-GS, GHAP, and Seele.

\paragraph{Cross-method comparison on gsplat.}
\begin{table*}[tp]
  \centering
  \omegatablestyle
  \caption{Knee comparison on gsplat (13 scenes). Changes in PSNR and speedups use K+ft as the reference. \#G is the number of stored primitives in millions; MB is total uncompressed storage.}
  \label{tab:compare}
  \begin{tabular*}{\linewidth}{@{\extracolsep{\fill}}l c cccc cc ccc@{}}
    \toprule
    & & \multicolumn{4}{c}{Quality (evaluation resolution)} & \multicolumn{2}{c}{Model size} & \multicolumn{3}{c}{FPS (speedup)} \\
    \cmidrule(lr){3-6}\cmidrule(lr){7-8}\cmidrule(lr){9-11}
    Method & Training input & PSNR$\uparrow$ & SSIM$\uparrow$ & LPIPS$\downarrow$ & $\Delta$PSNR (dB) & \#G & MB
      & Eval. & 4K & 8K \\
    \midrule
    K+ft & K & 27.07 & 0.828 & 0.278 & $0.00$ & 0.76 & 188 & 998 (1.00$\times$) & 419 (1.00$\times$) & 134 (1.00$\times$) \\
    \midrule
    PUP 3D-GS (50\%) & K+ft & 26.59 & 0.815 & 0.302 & $-0.48$ & 0.38 & 94 & 1151 (1.12$\times$) & 462 (1.11$\times$) & 142 (1.08$\times$) \\
    PUP 3D-GS (30\%) & K+ft & 25.72 & 0.790 & 0.340 & $-1.35$ & 0.23 & 56 & 1245 (1.22$\times$) & 496 (1.20$\times$) & 151 (1.14$\times$) \\
    GHAP (50\%) & K+ft & 26.76 & 0.811 & 0.316 & $-0.31$ & 0.38 & 94 & 1241 (1.22$\times$) & 490 (1.18$\times$) & 150 (1.13$\times$) \\
    GHAP (30\%) & K+ft & 26.30 & 0.790 & 0.351 & $-0.77$ & 0.23 & 56 & 1346 (1.33$\times$) & 532 (1.29$\times$) & 162 (1.23$\times$) \\
    Seele clusters & K+ft & 27.31 & 0.833 & 0.272 & $+0.24$ & 11.43 & $\sim$2697 & 1004 (1.01$\times$) & 411 (0.98$\times$) & 130 (0.98$\times$) \\
    \midrule
    \paper\ ($\lambda=0.01$) & K & 27.07 & 0.828 & 0.280 & $0.00$ & 0.76 & 200 & 1151 (1.16$\times$) & 508 (1.23$\times$) & 164 (1.24$\times$) \\
    \paper\ ($\lambda=0.03$) & K & 26.87 & 0.824 & 0.289 & $-0.20$ & 0.76 & 200 & 1253 (1.27$\times$) & 586 (1.44$\times$) & 195 (1.50$\times$) \\
    \bottomrule
  \end{tabular*}
\end{table*}

\begin{table*}[tp]
  \centering
  \omegatablestyle
  \caption{MaskGaussian comparison on gsplat (13 scenes). Changes in PSNR and speedups use the MaskGaussian K+ft as the reference. Percentages in the PUP and GHAP row labels give the shares of K+ft primitives kept. \#G gives stored primitives in millions; MB is total uncompressed storage.}
  \label{tab:supp_maskgs_compare}
  \begin{tabular*}{\linewidth}{@{\extracolsep{\fill}}l c cccc cc ccc@{}}
    \toprule
    & & \multicolumn{4}{c}{Quality (evaluation resolution)} & \multicolumn{2}{c}{Model size} & \multicolumn{3}{c}{FPS (speedup)} \\
    \cmidrule(lr){3-6}\cmidrule(lr){7-8}\cmidrule(lr){9-11}
    Method & Training input & PSNR$\uparrow$ & SSIM$\uparrow$ & LPIPS$\downarrow$ & $\Delta$PSNR (dB) & \#G & MB
      & Eval. & 4K & 8K \\
    \midrule
    K+ft & K & 27.19 & 0.832 & 0.264 & 0.00 & 1.35 & 334 & 708 (1.00$\times$) & 275 (1.00$\times$) & 90 (1.00$\times$) \\
    \midrule
    PUP 3D-GS (50\%) & K+ft & 26.85 & 0.822 & 0.282 & $-0.34$ & 0.67 & 167 & 919 (1.29$\times$) & 348 (1.27$\times$) & 109 (1.21$\times$) \\
    PUP 3D-GS (30\%) & K+ft & 26.14 & 0.802 & 0.313 & $-1.05$ & 0.40 & 100 & 1057 (1.51$\times$) & 400 (1.46$\times$) & 122 (1.36$\times$) \\
    GHAP (50\%) & K+ft & 27.01 & 0.823 & 0.290 & $-0.18$ & 0.67 & 167 & 985 (1.40$\times$) & 369 (1.35$\times$) & 115 (1.28$\times$) \\
    GHAP (30\%) & K+ft & 26.74 & 0.810 & 0.318 & $-0.46$ & 0.40 & 100 & 1151 (1.66$\times$) & 433 (1.60$\times$) & 132 (1.46$\times$) \\
    Seele clusters & K+ft & 27.38 & 0.835 & 0.259 & $+0.18$ & 20.89 & $\sim$5180 & 739 (1.04$\times$) & 278 (1.01$\times$) & 90 (1.00$\times$) \\
    \midrule
    \paper\ ($\lambda=0.01$) & K & 27.21 & 0.831 & 0.266 & $+0.01$ & 1.35 & 357 & 964 (1.39$\times$) & 403 (1.47$\times$) & 131 (1.46$\times$) \\
    \paper\ ($\lambda=0.03$) & K & 27.07 & 0.829 & 0.272 & $-0.13$ & 1.35 & 357 & 1108 (1.62$\times$) & 500 (1.84$\times$) & 164 (1.83$\times$) \\
    \bottomrule
  \end{tabular*}
\end{table*}

\begin{table*}[tp]
  \centering
  \omegatablestyle
  \caption{Per-scene MaskGaussian comparison on gsplat. Seele uses its group models; \paper uses $\lambda=0.03$. FPS is the inverse of mean frame time over the same test views, and parentheses give the FPS ratio to Seele at each resolution. The teaser shows Kitchen (35 test views).}
  \label{tab:supp_teaser_kitchen}
  \begin{tabular*}{\linewidth}{@{\extracolsep{\fill}}l rr rr rr rr@{}}
    \toprule
    & \multicolumn{2}{c}{Eval.\ PSNR (dB)} & \multicolumn{2}{c}{Eval.\ FPS} & \multicolumn{2}{c}{4K FPS} & \multicolumn{2}{c}{8K FPS} \\
    \cmidrule(lr){2-3}\cmidrule(lr){4-5}\cmidrule(lr){6-7}\cmidrule(lr){8-9}
    Scene & Seele & \paper & Seele & \paper & Seele & \paper & Seele & \paper \\
    \midrule
    Bicycle & 25.33 & 25.15 & 436 & 830 (1.90$\times$) & 193 & 396 (2.05$\times$) & 71 & 140 (1.97$\times$) \\
    Flowers & 21.62 & 21.40 & 638 & 1030 (1.62$\times$) & 303 & 504 (1.66$\times$) & 107 & 171 (1.60$\times$) \\
    Garden & 27.57 & 27.33 & 463 & 756 (1.63$\times$) & 211 & 404 (1.91$\times$) & 82 & 154 (1.88$\times$) \\
    Stump & 26.40 & 26.36 & 562 & 1011 (1.80$\times$) & 246 & 476 (1.94$\times$) & 88 & 167 (1.90$\times$) \\
    Treehill & 22.52 & 22.43 & 596 & 948 (1.59$\times$) & 259 & 453 (1.75$\times$) & 90 & 154 (1.72$\times$) \\
    Bonsai & 33.01 & 32.02 & 906 & 1249 (1.38$\times$) & 343 & 585 (1.71$\times$) & 105 & 191 (1.81$\times$) \\
    Counter & 29.47 & 28.94 & 772 & 1159 (1.50$\times$) & 261 & 528 (2.03$\times$) & 81 & 165 (2.03$\times$) \\
    Kitchen & 31.53 & 30.97 & 584 & 1003 (1.72$\times$) & 224 & 463 (2.07$\times$) & 75 & 148 (1.96$\times$) \\
    Room & 31.85 & 31.12 & 927 & 1207 (1.30$\times$) & 318 & 553 (1.74$\times$) & 97 & 176 (1.82$\times$) \\
    Truck & 25.63 & 25.21 & 792 & 1257 (1.59$\times$) & 292 & 503 (1.72$\times$) & 90 & 153 (1.71$\times$) \\
    Train & 22.19 & 21.89 & 853 & 1347 (1.58$\times$) & 307 & 497 (1.62$\times$) & 91 & 148 (1.62$\times$) \\
    DrJohnson & 29.32 & 29.16 & 970 & 1252 (1.29$\times$) & 323 & 566 (1.75$\times$) & 98 & 181 (1.84$\times$) \\
    Playroom & 29.47 & 29.91 & 1105 & 1359 (1.23$\times$) & 333 & 574 (1.72$\times$) & 99 & 180 (1.83$\times$) \\
    \bottomrule
  \end{tabular*}
\end{table*}

\begin{table*}[tp]
  \centering
  \omegatablestyle
  \caption{Quality and FPS after adding \paper to the knee and aggressive global masks on gsplat at the evaluation resolution. \#G counts primitives in millions; parentheses give speedups over the corresponding K+ft.}
  \label{tab:supp_global_mask}
  \begin{tabular*}{\linewidth}{@{\extracolsep{\fill}}>{\raggedright\arraybackslash}p{64pt} ccccc ccccc ccccc@{}}
    \toprule
    & \multicolumn{5}{c}{Mip-NeRF 360} & \multicolumn{5}{c}{Tanks\&Temples} & \multicolumn{5}{c}{Deep Blending} \\
    \cmidrule(lr){2-6}\cmidrule(lr){7-11}\cmidrule(lr){12-16}
    Method & PSNR$\uparrow$ & SSIM$\uparrow$ & LPIPS$\downarrow$ & \#G & FPS$\uparrow$
           & PSNR$\uparrow$ & SSIM$\uparrow$ & LPIPS$\downarrow$ & \#G & FPS$\uparrow$
           & PSNR$\uparrow$ & SSIM$\uparrow$ & LPIPS$\downarrow$ & \#G & FPS$\uparrow$ \\
    \midrule
    Global mask (knee), K+ft & 27.34 & 0.810 & 0.276 & 0.92 & 924 & 23.43 & 0.835 & 0.236 & 0.35 & 1156 & 29.48 & 0.906 & 0.328 & 0.43 & 1259 \\
    \quad + \paper, $\lambda$=0.01 & 27.36 & 0.809 & 0.278 & 0.92 & 1086 (1.18$\times$) & 23.50 & 0.836 & 0.237 & 0.35 & 1387 (1.20$\times$) & 29.33 & 0.905 & 0.332 & 0.43 & 1335 (1.06$\times$) \\
    \quad + \paper, $\lambda$=0.03 & 27.16 & 0.805 & 0.287 & 0.92 & 1204 (1.32$\times$) & 23.40 & 0.833 & 0.243 & 0.35 & 1481 (1.27$\times$) & 29.02 & 0.902 & 0.340 & 0.43 & 1436 (1.11$\times$) \\
    \midrule
    Global mask (aggressive), K+ft & 27.15 & 0.800 & 0.299 & 0.61 & 1111 & 23.33 & 0.830 & 0.251 & 0.26 & 1255 & 29.35 & 0.904 & 0.335 & 0.31 & 1349 \\
    \quad + \paper, $\lambda$=0.01 & 27.15 & 0.799 & 0.302 & 0.61 & 1230 (1.11$\times$) & 23.40 & 0.830 & 0.252 & 0.26 & 1422 (1.13$\times$) & 29.12 & 0.903 & 0.339 & 0.31 & 1410 (1.04$\times$) \\
    \quad + \paper, $\lambda$=0.03 & 26.87 & 0.794 & 0.313 & 0.61 & 1335 (1.20$\times$) & 23.30 & 0.828 & 0.258 & 0.26 & 1551 (1.20$\times$) & 28.94 & 0.900 & 0.346 & 0.31 & 1557 (1.10$\times$) \\
    \bottomrule
  \end{tabular*}
\end{table*}

\Cref{tab:compare,tab:supp_maskgs_compare} compare the quality, speed, and storage of the final models from two starting points: Global mask (knee) and MaskGaussian. From each starting point, PUP and GHAP reduce $K+\mathrm{ft}$ to the indicated share of primitives and fine-tune for 5,000 steps. We render Seele's group models on the same gsplat rasterizer.
At $\lambda=0.03$, \paper has higher mean PSNR and higher 4K and 8K FPS than the reported PUP and GHAP settings from both starting points. PUP and GHAP use less storage.
From the knee model, Seele clusters improve mean PSNR over $K+\mathrm{ft}$ and run at about the same FPS at all three resolutions, with higher storage.
\Cref{tab:supp_teaser_kitchen} compares MaskGaussian + \paper with Seele's group models scene by scene, and \cref{tab:supp_global_mask} splits the two global-mask starting points by dataset.

\subsection{All values of \texorpdfstring{$\lambda$}{λ} and further pruning}
\label{sec:supp_lambda}
\begin{figure*}[tp]
  \centering
  \includegraphics[width=\linewidth]{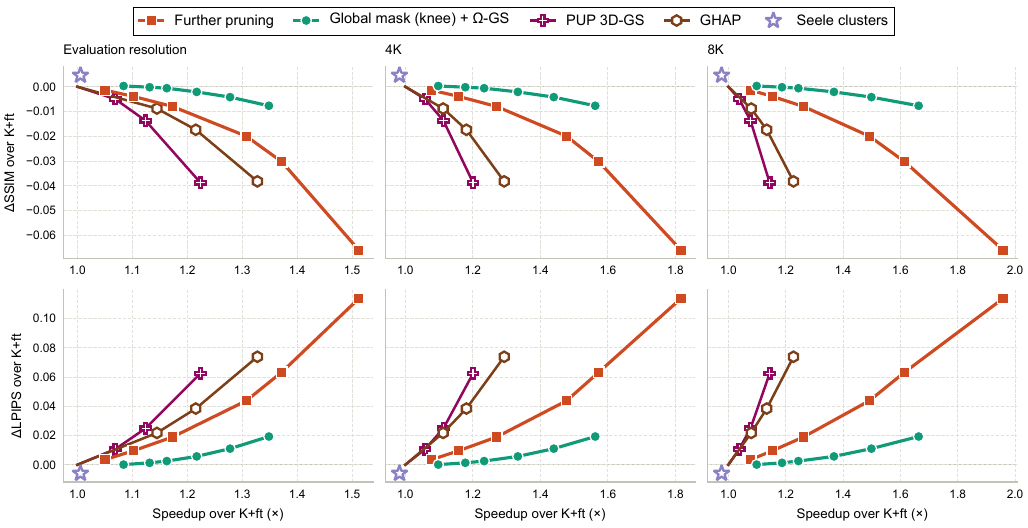}
  \caption{SSIM and LPIPS against speed for Global mask (knee) + \paper, further pruning, PUP 3D-GS, GHAP, and Seele, 13 scenes on gsplat. Speed is measured at the labeled resolution and quality at the evaluation resolution. PUP 3D-GS, GHAP, and Seele start from K+ft.}
  \label{fig:supp_quality_speed}
\end{figure*}

\begin{figure}[tbp]
  \centering
  \includegraphics[width=\linewidth]{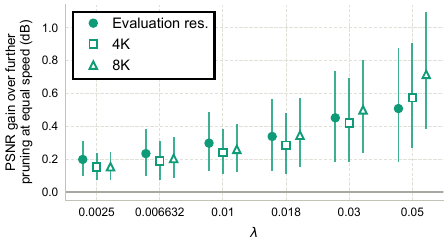}
  \caption{PSNR gain of Global mask (knee) + \paper over further pruning at the same speed, mean over the comparable scenes with a paired bootstrap $95\%$ confidence interval.}
  \label{fig:supp_equal_speed_ci}
\end{figure}

\begin{table*}[tp]
  \centering
  \omegatablestyle
  \caption{Global mask (knee) + \paper and further pruning, 13 scenes on gsplat with an RTX 5090, with quality at the evaluation resolution. $\rho$ is the global mask's target tile coverage fraction. The last three columns interpolate each scene's further-pruning curve at the speed of \paper and give the mean PSNR difference, with the number of scenes where \paper is higher out of the comparable scenes. Blank comparison cells do not apply to further pruning.}
  \label{tab:supp_lambda}
  \begin{tabular*}{\linewidth}{@{\extracolsep{\fill}}ll ccc ccc ccc@{}}
    \toprule
    & & \multicolumn{3}{c}{Change over K+ft} & \multicolumn{3}{c}{Speedup over K+ft} & \multicolumn{3}{c}{$\Delta$PSNR over further pruning at equal speed} \\
    \cmidrule(lr){3-5}\cmidrule(lr){6-8}\cmidrule(lr){9-11}
    Method & Setting & PSNR & SSIM & LPIPS & Eval. & 4K & 8K & Eval. & 4K & 8K \\
    \midrule
    Global mask (knee) + \paper & $\lambda=0.0025$ & $+0.06$ & $0.000$ & $0.000$ & 1.08$\times$ & 1.10$\times$ & 1.10$\times$ & $+0.20$ (13/13) & $+0.15$ (12/13) & $+0.15$ (12/13) \\
     & $\lambda=0.006632$ & $+0.02$ & $0.000$ & $+0.001$ & 1.13$\times$ & 1.18$\times$ & 1.19$\times$ & $+0.23$ (12/13) & $+0.19$ (12/13) & $+0.20$ (12/13) \\
     & $\lambda=0.01$ & $+0.00$ & $-0.001$ & $+0.002$ & 1.16$\times$ & 1.23$\times$ & 1.24$\times$ & $+0.30$ (12/13) & $+0.24$ (12/13) & $+0.26$ (12/13) \\
     & $\lambda=0.018$ & $-0.10$ & $-0.002$ & $+0.006$ & 1.22$\times$ & 1.33$\times$ & 1.37$\times$ & $+0.34$ (12/13) & $+0.28$ (11/13) & $+0.35$ (12/13) \\
     & $\lambda=0.03$ & $-0.20$ & $-0.004$ & $+0.011$ & 1.28$\times$ & 1.44$\times$ & 1.50$\times$ & $+0.45$ (11/13) & $+0.42$ (11/13) & $+0.50$ (11/13) \\
     & $\lambda=0.05$ & $-0.38$ & $-0.008$ & $+0.019$ & 1.35$\times$ & 1.56$\times$ & 1.66$\times$ & $+0.51$ (10/12) & $+0.57$ (11/13) & $+0.72$ (11/12) \\
    \midrule
    Further pruning & $\rho=0.8$ & $-0.06$ & $-0.001$ & $+0.004$ & 1.05$\times$ & 1.08$\times$ & 1.08$\times$ & & & \\
     & $\rho=0.65$ & $-0.14$ & $-0.004$ & $+0.010$ & 1.10$\times$ & 1.16$\times$ & 1.15$\times$ & & & \\
     & $\rho=0.5$ & $-0.25$ & $-0.008$ & $+0.019$ & 1.17$\times$ & 1.27$\times$ & 1.26$\times$ & & & \\
     & $\rho=0.3$ & $-0.58$ & $-0.020$ & $+0.044$ & 1.31$\times$ & 1.48$\times$ & 1.49$\times$ & & & \\
     & $\rho=0.2$ & $-0.92$ & $-0.030$ & $+0.063$ & 1.37$\times$ & 1.57$\times$ & 1.62$\times$ & & & \\
     & $\rho=0.1$ & $-2.02$ & $-0.066$ & $+0.114$ & 1.51$\times$ & 1.82$\times$ & 1.96$\times$ & & & \\
    \bottomrule
  \end{tabular*}
\end{table*}

\Cref{tab:supp_lambda} lists Global mask (knee) + \paper at all six values of $\lambda$ together with every point of further pruning, which supplies the numbers behind the trade-off figure of the main paper.
At equal speed, \paper is ahead at every $\lambda$ and resolution, on 10 to 13 of the comparable scenes.
We use $\rho$ for the global mask's target retained fraction of tile coverage during training.
The gap also holds in LPIPS: at a similar speed at the evaluation resolution, \paper at $\lambda = 0.03$ changes LPIPS by $+0.011$ at $1.28\times$, whereas further pruning at $\rho = 0.3$ changes it by $+0.044$ at $1.31\times$. Both changes are relative to K+ft.
\Cref{fig:supp_quality_speed} shows the full curves: at its strongest setting, further pruning loses $0.066$ in SSIM and $0.114$ in LPIPS, whereas \paper stays within $0.008$ and $0.019$ at every $\lambda$.
PUP 3D-GS and GHAP lose more SSIM and LPIPS than \paper at every speed they reach: at their strongest settings, SSIM drops by $0.039$ and $0.038$ and LPIPS rises by $0.062$ and $0.074$, at $1.22\times$ and $1.33\times$ at the evaluation resolution.
Seele clusters lower LPIPS by $0.006$ but render at $0.98$--$1.01\times$ the speed of K+ft.

The same curves can also be compared at equal quality, by interpolating each scene's further-pruning curve at the PSNR change of \paper.
At $\lambda = 0.03$, \paper is $1.26\times$ faster than K+ft at the evaluation resolution, $1.42\times$ at 4K, and $1.49\times$ at 8K, whereas further pruning at the same PSNR reaches $1.15\times$, $1.22\times$, and $1.23\times$ (11 comparable scenes).
At $\lambda = 0.05$, the speedups are $1.35\times$, $1.58\times$, and $1.68\times$ against $1.23\times$, $1.34\times$, and $1.35\times$ (12 scenes).
At smaller $\lambda$, only 3 to 7 scenes are comparable, because the PSNR of \paper lies above the range of the further-pruning curve on the others.
To test whether the equal-speed gain over further pruning holds across scenes rather than on average only, we take the per-scene gaps of \cref{tab:supp_lambda} and compute a paired bootstrap $95\%$ confidence interval of the mean, a sign test, and a Wilcoxon signed-rank test (\cref{fig:supp_equal_speed_ci}).
The interval lies above zero at every $\lambda$ and resolution, and both tests give $p\le0.039$; at $\lambda=0.03$ the mean gain is $+0.45$\,dB ($[+0.19, +0.73]$) at the evaluation resolution, $+0.42$\,dB at 4K, and $+0.50$\,dB at 8K.

\subsection{Per-scene results}
\label{sec:supp_scenes}
\begin{figure*}[tp]
  \centering
  \includegraphics[width=\linewidth]{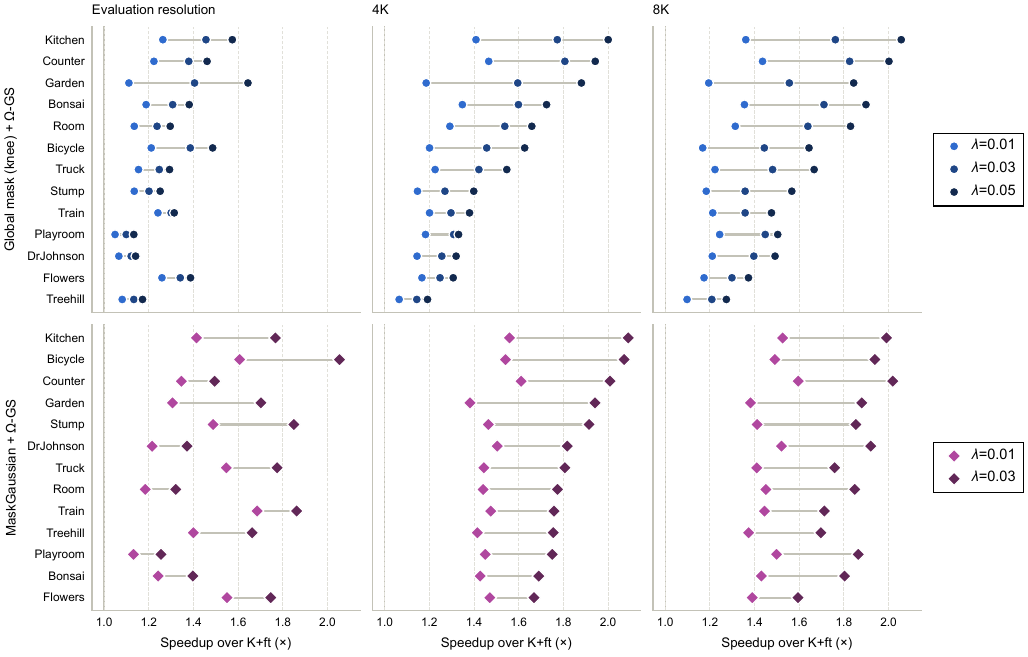}
  \caption{Per-scene speedup over K+ft on gsplat for Global mask (knee) + \paper (top) and MaskGaussian + \paper (bottom). Darker markers are larger $\lambda$; scenes are sorted by the 4K speedup at the largest $\lambda$.}
  \label{fig:supp_scene_speedup}
\end{figure*}

\begin{figure*}[tp]
  \centering
  \includegraphics[width=\linewidth]{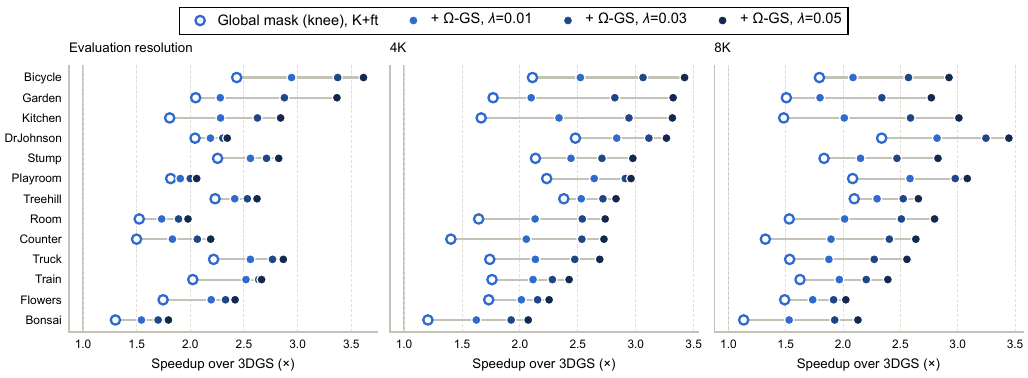}
  \caption{Per-scene speedup over 3DGS on gsplat, including the effect of pruning. The hollow marker is Global mask (knee) after fine-tuning (K+ft), and the filled markers add \paper; darker markers are larger $\lambda$.}
  \label{fig:supp_total_speedup}
\end{figure*}

\begin{table*}[tp]
  \centering
  \omegatablestyle
  \caption{Per-scene results for Global mask (knee) + \paper. The numeric column headings are values of $\lambda$. \#G counts stored primitives in millions; Kept is their share of the unpruned 3DGS count. PSNR$_{\mathrm{ft}}$ is the PSNR of K+ft in dB. Both $\Delta$PSNR and speedups are relative to K+ft. The last column is the full-path gate flip rate at $\lambda=0.01$.}
  \label{tab:supp_scene_l0}
  \begin{tabular*}{\linewidth}{@{\extracolsep{\fill}}lccc ccc ccc ccc ccc c@{}}
    \toprule
    & & & & \multicolumn{3}{c}{$\Delta$PSNR} & \multicolumn{3}{c}{Speedup, eval.} & \multicolumn{3}{c}{Speedup, 4K} & \multicolumn{3}{c}{Speedup, 8K} & \\
    \cmidrule(lr){5-7}\cmidrule(lr){8-10}\cmidrule(lr){11-13}\cmidrule(lr){14-16}
    Scene & \#G & Kept (\%) & PSNR$_{\mathrm{ft}}$ & 0.01 & 0.03 & 0.05 & 0.01 & 0.03 & 0.05 & 0.01 & 0.03 & 0.05 & 0.01 & 0.03 & 0.05 & Full-path flip (\%) \\
    \midrule
    Bicycle & 1.67 & 27 & 25.19 & $-0.03$ & $-0.18$ & $-0.28$ & 1.21 & 1.39 & 1.49 & 1.20 & 1.46 & 1.63 & 1.17 & 1.44 & 1.64 & 2.6 \\
    Flowers & 1.08 & 30 & 21.48 & $-0.10$ & $-0.28$ & $-0.48$ & 1.26 & 1.34 & 1.39 & 1.17 & 1.25 & 1.31 & 1.17 & 1.30 & 1.37 & 3.1 \\
    Garden & 1.91 & 33 & 27.30 & $+0.04$ & $-0.07$ & $-0.25$ & 1.11 & 1.40 & 1.64 & 1.19 & 1.60 & 1.88 & 1.20 & 1.56 & 1.84 & 1.6 \\
    Stump & 1.04 & 21 & 26.52 & $-0.08$ & $-0.22$ & $-0.38$ & 1.14 & 1.20 & 1.25 & 1.15 & 1.27 & 1.40 & 1.18 & 1.36 & 1.57 & 4.2 \\
    Treehill & 0.88 & 23 & 22.39 & $-0.03$ & $-0.18$ & $-0.28$ & 1.08 & 1.13 & 1.17 & 1.06 & 1.14 & 1.19 & 1.10 & 1.21 & 1.27 & 4.6 \\
    Bonsai & 0.43 & 35 & 32.03 & $+0.16$ & $-0.24$ & $-0.53$ & 1.19 & 1.31 & 1.38 & 1.35 & 1.60 & 1.73 & 1.36 & 1.71 & 1.90 & 0.8 \\
    Counter & 0.38 & 31 & 28.93 & $+0.09$ & $-0.11$ & $-0.29$ & 1.22 & 1.38 & 1.46 & 1.47 & 1.81 & 1.94 & 1.44 & 1.83 & 2.00 & 0.8 \\
    Kitchen & 0.53 & 29 & 30.85 & $+0.14$ & $-0.04$ & $-0.34$ & 1.26 & 1.46 & 1.57 & 1.41 & 1.77 & 2.00 & 1.36 & 1.76 & 2.06 & 1.3 \\
    Room & 0.35 & 22 & 31.39 & $-0.03$ & $-0.30$ & $-0.51$ & 1.13 & 1.24 & 1.30 & 1.29 & 1.54 & 1.66 & 1.31 & 1.64 & 1.83 & 0.7 \\
    Truck & 0.45 & 18 & 24.96 & $+0.01$ & $-0.12$ & $-0.26$ & 1.15 & 1.25 & 1.29 & 1.23 & 1.42 & 1.55 & 1.22 & 1.48 & 1.67 & 1.4 \\
    Train & 0.25 & 25 & 21.91 & $+0.13$ & $+0.05$ & $+0.03$ & 1.24 & 1.30 & 1.31 & 1.20 & 1.30 & 1.38 & 1.21 & 1.36 & 1.48 & 0.9 \\
    DrJohnson & 0.52 & 15 & 29.01 & $-0.03$ & $-0.21$ & $-0.36$ & 1.07 & 1.12 & 1.14 & 1.14 & 1.26 & 1.32 & 1.21 & 1.40 & 1.49 & 2.8 \\
    Playroom & 0.34 & 13 & 29.96 & $-0.27$ & $-0.72$ & $-0.94$ & 1.05 & 1.10 & 1.13 & 1.18 & 1.31 & 1.33 & 1.24 & 1.45 & 1.50 & 1.3 \\
    \bottomrule
  \end{tabular*}
\end{table*}

\begin{table*}[tp]
  \centering
  \omegatablestyle
  \caption{Per-scene results for MaskGaussian + \paper at each $\lambda$, with the same columns as \cref{tab:supp_scene_l0}.}
  \label{tab:supp_scene_mg}
  \begin{tabular*}{\linewidth}{@{\extracolsep{\fill}}lccc cc cc cc cc c@{}}
    \toprule
    & & & & \multicolumn{2}{c}{$\Delta$PSNR} & \multicolumn{2}{c}{Speedup, eval.} & \multicolumn{2}{c}{Speedup, 4K} & \multicolumn{2}{c}{Speedup, 8K} & \\
    \cmidrule(lr){5-6}\cmidrule(lr){7-8}\cmidrule(lr){9-10}\cmidrule(lr){11-12}
    Scene & \#G & Kept (\%) & PSNR$_{\mathrm{ft}}$ & 0.01 & 0.03 & 0.01 & 0.03 & 0.01 & 0.03 & 0.01 & 0.03 & Full-path flip (\%) \\
    \midrule
    Bicycle & 3.06 & 50 & 25.25 & $-0.01$ & $-0.09$ & 1.61 & 2.05 & 1.54 & 2.07 & 1.49 & 1.94 & 2.2 \\
    Flowers & 1.84 & 50 & 21.54 & $-0.09$ & $-0.14$ & 1.55 & 1.75 & 1.47 & 1.67 & 1.39 & 1.60 & 3.0 \\
    Garden & 2.80 & 48 & 27.36 & $+0.06$ & $-0.03$ & 1.31 & 1.70 & 1.38 & 1.94 & 1.38 & 1.88 & 1.2 \\
    Stump & 2.30 & 46 & 26.51 & $-0.03$ & $-0.15$ & 1.49 & 1.85 & 1.46 & 1.91 & 1.41 & 1.85 & 3.9 \\
    Treehill & 2.10 & 55 & 22.50 & $-0.05$ & $-0.06$ & 1.40 & 1.66 & 1.41 & 1.76 & 1.37 & 1.70 & 4.4 \\
    Bonsai & 0.47 & 38 & 32.19 & $+0.15$ & $-0.17$ & 1.24 & 1.40 & 1.43 & 1.69 & 1.43 & 1.80 & 0.8 \\
    Counter & 0.43 & 35 & 28.99 & $+0.09$ & $-0.05$ & 1.35 & 1.50 & 1.61 & 2.01 & 1.60 & 2.02 & 0.8 \\
    Kitchen & 0.83 & 45 & 31.08 & $+0.08$ & $-0.11$ & 1.41 & 1.77 & 1.56 & 2.09 & 1.53 & 1.99 & 1.2 \\
    Room & 0.39 & 24 & 31.40 & $-0.03$ & $-0.28$ & 1.18 & 1.32 & 1.44 & 1.77 & 1.45 & 1.85 & 0.6 \\
    Truck & 0.89 & 35 & 25.26 & $+0.02$ & $-0.05$ & 1.55 & 1.77 & 1.44 & 1.81 & 1.41 & 1.76 & 1.2 \\
    Train & 0.59 & 58 & 21.93 & $+0.11$ & $-0.04$ & 1.68 & 1.86 & 1.48 & 1.76 & 1.44 & 1.71 & 0.8 \\
    DrJohnson & 1.26 & 37 & 29.42 & $-0.08$ & $-0.26$ & 1.21 & 1.37 & 1.50 & 1.82 & 1.52 & 1.92 & 2.3 \\
    Playroom & 0.56 & 22 & 30.12 & $-0.05$ & $-0.20$ & 1.13 & 1.25 & 1.45 & 1.75 & 1.50 & 1.87 & 0.9 \\
    \bottomrule
  \end{tabular*}
\end{table*}

\Cref{fig:supp_scene_speedup} shows that \paper speeds up every scene at every $\lambda$ and resolution, by at least $1.05\times$; at 4K, Global mask (knee) + \paper at $\lambda = 0.05$ ranges from $1.19\times$ to $2.00\times$, and MaskGaussian + \paper at $\lambda = 0.03$ from $1.67\times$ to $2.09\times$.
\Cref{fig:supp_total_speedup} separates the speedup over 3DGS into the part from pruning and the part from the gate: \paper adds to the speedup of pruning on every scene, and at $\lambda = 0.05$ every scene is at least $2.07\times$ faster than 3DGS at 4K and $2.02\times$ at 8K.
\Cref{tab:supp_scene_l0,tab:supp_scene_mg} list the per-scene values.
For these tables, the full-path flip rate averages the same per-step fraction as in \cref{sec:supp_temporal}, but uses eight steps over the entire path between each pair of adjacent test cameras.

\subsection{Additional qualitative results}
\label{sec:supp_qual}
\begin{figure*}[tp]
  \centering
  \includegraphics[width=\linewidth]{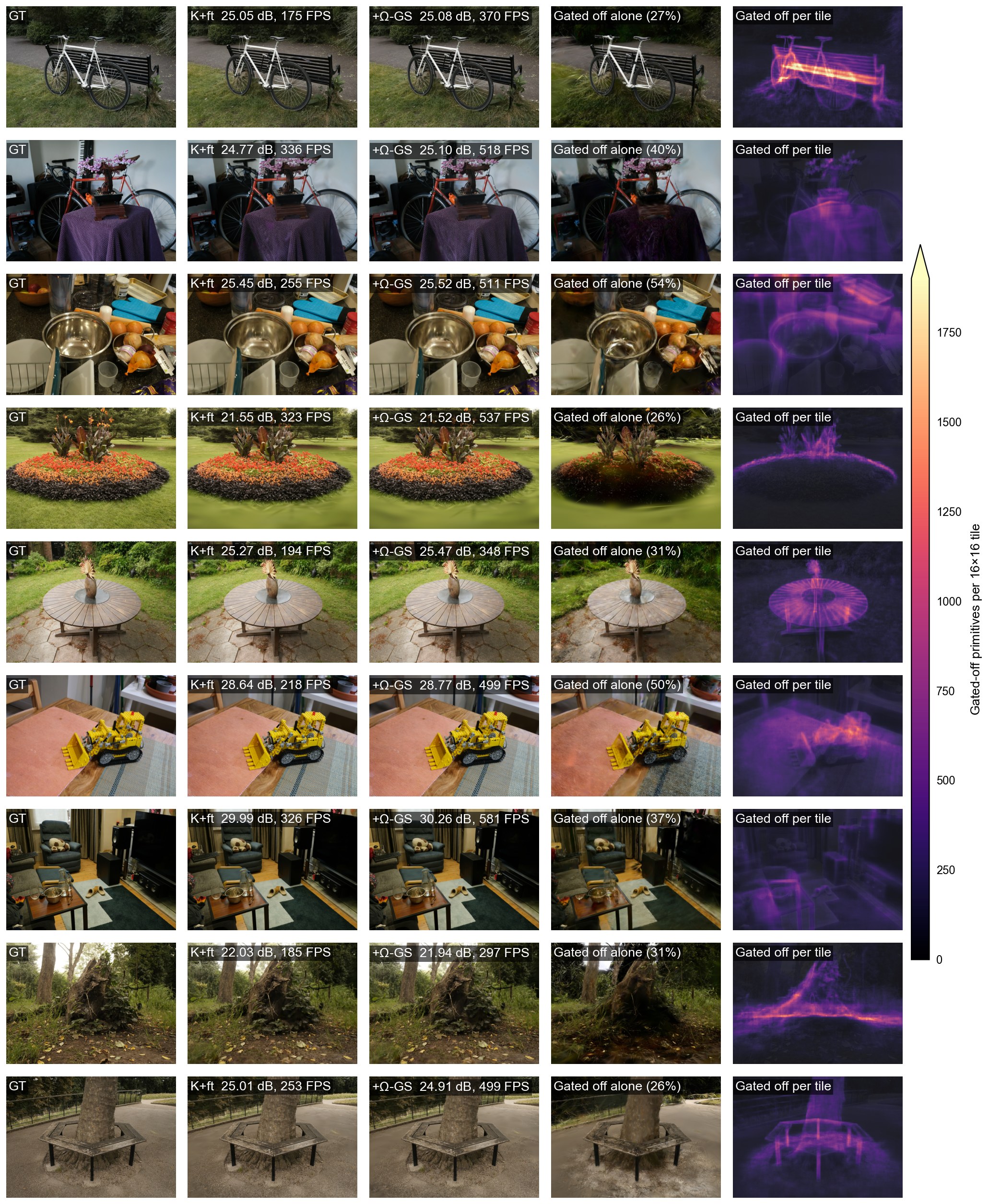}
  \caption{Native-resolution views for MaskGaussian + \paper at $\lambda=0.03$, refit at high resolution. GT is the original photograph; PSNR is per view, and FPS is measured for each view at 4K on gsplat. The fourth column renders only the Gaussian primitives that the gate turned off in that view, with their share of all Gaussian primitives of the model; the last column counts them per 16$\times$16-pixel tile.}
  \label{fig:supp_gallery}
\end{figure*}

\begin{figure*}[tp]
  \centering
  \includegraphics[width=\linewidth]{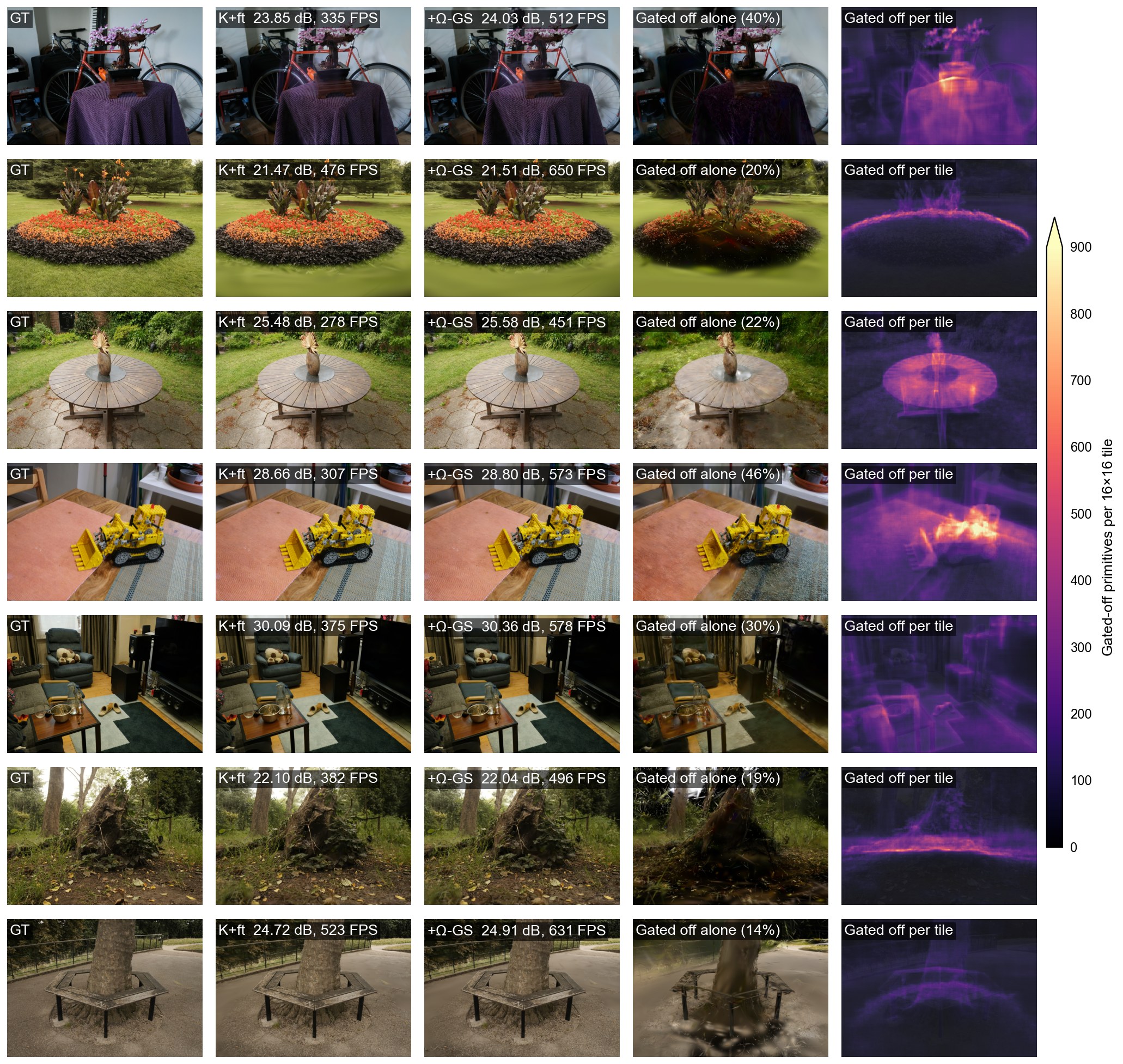}
  \caption{Native-resolution views for Global mask (knee) + \paper at $\lambda=0.03$, refit at high resolution, on the seven scenes not shown in the main paper. Columns and measurements are as in \cref{fig:supp_gallery}.}
  \label{fig:supp_gallery_knee}
\end{figure*}

\Cref{fig:supp_gallery} shows MaskGaussian + \paper on all nine Mip-NeRF 360 scenes, and \cref{fig:supp_gallery_knee} shows the Global mask (knee) model on the seven scenes that the main paper does not show. Both use the layout of the qualitative figure of the main paper.

\section{Supplement to the ablations}
\label{sec:supp_ablations}

This section adds detail to the ablations of the main paper (Sec.~4.4): further pruning at the same speed, frozen and joint training, culling without compensation, and the viewing direction that the gate receives. Each comparison changes one part of \paper and keeps the rest.

\subsection{Further pruning at high resolution}
\label{sec:supp_hires_pruning}
\begin{table}[tbp]
  \centering
  \omegatablestyle
  \caption{Further pruning after high-resolution refitting from Global mask (knee), on nine Mip-NeRF 360 scenes. Quality changes use the refit $K+\mathrm{ft}$ as the reference. Speedups on gsplat use a reproduction of that reference with the same Gaussian count and PSNR within $0.01$\,dB.}
  \label{tab:supp_hires_pruning}
  \begin{tabular*}{\linewidth}{@{\extracolsep{\fill}}ccccc@{}}
    \toprule
    & \multicolumn{2}{c}{Native quality} & \multicolumn{2}{c}{Speedup} \\
    \cmidrule(lr){2-3}\cmidrule(lr){4-5}
    $\rho$ & $\Delta$PSNR & $\Delta$LPIPS & 4K & 8K \\
    \midrule
    0.65 & $-0.11$ & $+0.006$ & 1.14$\times$ & 1.13$\times$ \\
    0.50 & $-0.17$ & $+0.011$ & 1.24$\times$ & 1.23$\times$ \\
    0.30 & $-0.39$ & $+0.021$ & 1.44$\times$ & 1.43$\times$ \\
    0.20 & $-0.76$ & $+0.034$ & 1.60$\times$ & 1.61$\times$ \\
    0.10 & $-1.48$ & $+0.056$ & 1.90$\times$ & 2.02$\times$ \\
    \bottomrule
  \end{tabular*}
\end{table}

\Cref{tab:supp_hires_pruning} gives the further-pruning baseline of the ablation after high-resolution refitting (\cref{sec:supp_hires}), on the nine Mip-NeRF 360 scenes.
Each row is pruned further from the refit Global mask (knee) to the target retained fraction $\rho$; quality is measured at the native resolution and speed at 4K and 8K on gsplat.
Speedups are nearly the same at 4K and 8K at every $\rho$, from $1.14\times$ at $\rho=0.65$ to about $2\times$ at $\rho=0.10$, while PSNR drops from $0.11$ to $1.48$\,dB.

\subsection{Frozen and joint training}
\label{sec:supp_frozen}
\begin{table*}[tp]
  \centering
  \omegatablestyle
  \caption{Frozen and joint training by scene at the evaluation resolution. Quality changes, tile work, and speedups are relative to K+ft. Each speedup uses its own paired timing. The last two columns give frozen minus joint PSNR (dB) at the same tile work, interpolated along the joint curve for each scene.}
  \label{tab:supp_frozen_per_scene}
  \begin{tabular*}{\linewidth}{@{\extracolsep{\fill}}l rrrr rrrr rr@{}}
    \toprule
     & \multicolumn{4}{c}{\paper (joint), $\lambda=0.03$} & \multicolumn{4}{c}{\paper (frozen), $\lambda=0.03$} & \multicolumn{2}{c}{Equal-work PSNR gap} \\
    \cmidrule(lr){2-5}\cmidrule(lr){6-9}\cmidrule(lr){10-11}
    Scene & $\Delta$PSNR & $\Delta$LPIPS & Tile work & Speedup & $\Delta$PSNR & $\Delta$LPIPS & Tile work & Speedup & 0.01 & 0.03 \\
    \midrule
    Bicycle & $-0.18$ & $+0.014$ & 0.572 & 1.39 & $-0.42$ & $+0.017$ & 0.614 & 1.34 & $-0.12$ & $-0.27$ \\
    Flowers & $-0.28$ & $+0.007$ & 0.595 & 1.34 & $-0.50$ & $+0.013$ & 0.589 & 1.33 & $-0.10$ & $-0.20$ \\
    Garden & $-0.07$ & $+0.012$ & 0.583 & 1.40 & $-0.38$ & $+0.014$ & 0.682 & 1.28 & $-0.14$ & $-0.36$ \\
    Stump & $-0.22$ & $+0.012$ & 0.614 & 1.20 & $-0.47$ & $+0.021$ & 0.625 & 1.19 & $-0.17$ & $-0.26$ \\
    Treehill & $-0.18$ & $+0.011$ & 0.689 & 1.13 & $-0.35$ & $+0.020$ & 0.659 & 1.14 & $-0.10$ & $-0.13$ \\
    Bonsai & $-0.24$ & $+0.014$ & 0.480 & 1.31 & $-1.02$ & $+0.022$ & 0.516 & 1.30 & $-0.38$ & $-0.88$ \\
    Counter & $-0.11$ & $+0.013$ & 0.462 & 1.38 & $-0.51$ & $+0.018$ & 0.505 & 1.35 & $-0.20$ & $-0.48$ \\
    Kitchen & $-0.04$ & $+0.011$ & 0.454 & 1.46 & $-0.53$ & $+0.016$ & 0.530 & 1.38 & $-0.24$ & $-0.56$ \\
    Room & $-0.30$ & $+0.011$ & 0.555 & 1.24 & $-1.05$ & $+0.023$ & 0.550 & 1.24 & $-0.20$ & $-0.74$ \\
    Truck & $-0.12$ & $+0.010$ & 0.558 & 1.25 & $-0.30$ & $+0.014$ & 0.595 & 1.19 & $-0.12$ & $-0.21$ \\
    Train & $+0.05$ & $+0.003$ & 0.590 & 1.30 & $-0.20$ & $+0.012$ & 0.580 & 1.27 & $-0.21$ & $-0.24$ \\
    DrJohnson & $-0.21$ & $+0.010$ & 0.634 & 1.12 & $-0.47$ & $+0.019$ & 0.626 & 1.11 & $-0.04$ & $-0.24$ \\
    Playroom & $-0.72$ & $+0.014$ & 0.583 & 1.10 & $-0.64$ & $+0.021$ & 0.564 & 1.10 & $+0.32$ & $+0.15$ \\
    \bottomrule
  \end{tabular*}
\end{table*}

\Cref{tab:supp_frozen_per_scene} gives the frozen and joint models of the ablation in the main paper scene by scene.
The frozen model learns only the gates and keeps all Gaussian attributes of K+ft fixed; the joint model is \paper.
At equal tile work, frozen training is lower in PSNR on 12 of the 13 scenes at both $\lambda$, with the largest gaps on Bonsai and Room ($0.88$ and $0.74$\,dB at $\lambda=0.03$).
Playroom is the exception: its knee model retains only $13\%$ of the original 3DGS Gaussians, leaving less room for compensation.
The same holds from MaskGaussian: at $\lambda=0.03$, frozen training changes PSNR by $-0.43$\,dB at $0.49$ of the tile work and lies $0.31$\,dB below the joint curve at equal tile work, on all 11 scenes where the curves overlap.

\subsection{Lossless per-view culling}
\label{sec:supp_oracle}
For a test view $v$, we compute $w_i^v$ by summing the ungated compositing weights of primitive $i$ over pixels, using the same contribution measure as for training views in Sec.~3.3 of the main paper. The lossless oracle removes only primitives with $w_i^v=0$ in each test view of the 13 Global mask (knee) models.
It removes $16.6\%$ of the in-frustum Gaussian primitives and leaves $0.93$ of the tile work.
To time it, we render the remaining Gaussian primitives as an explicitly compacted set and compare with the compacted in-frustum set of K+ft, so that the ratio contains only the removal of zero contributions and not the gain of compaction itself.
The resulting speedup is $1.08\times$ on average, between $1.01\times$ and $1.25\times$ per scene.
These timings use an RTX 3070 Ti Laptop GPU with CUDA events, a palindromic order, $10$ warm-up runs, and the median of $30$ samples per view; the A/A ratio of two independently prepared copies of K+ft is $1.0004$ on average and within $0.993$--$1.007$ per scene.

\subsection{Contribution coverage by a single cone}
\label{sec:supp_cone}
\begin{figure}[tbp]
  \centering
  \includegraphics[width=\linewidth]{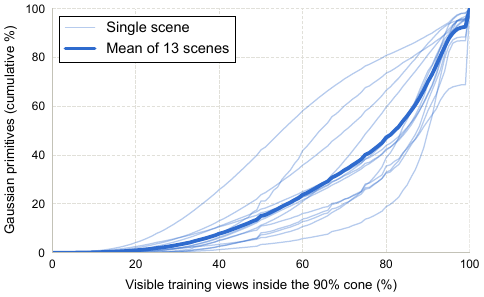}
  \caption{Cumulative distribution of single-cone coverage. The horizontal axis shows the fraction of visible training views needed to retain at least $90\%$ of a primitive's total contribution. The vertical axis shows the fraction of primitives that need at most that share of views. Thin lines show individual scenes, and the thick line shows the equally weighted mean across all 13 scenes.}
  \label{fig:cone_coverage}
\end{figure}

We use the Global mask (knee) starting points.
For each primitive, we fix the cone axis to the direction used for initialization in Sec.~3.3 of the main paper.
We sum the contributions $w_i^v$ over training views in order of increasing angle from the axis.
The angle at which the sum first reaches $90\%$ of the primitive's total contribution gives the smallest half-angle for that axis.

We measure the fraction of each primitive's visible training views ($w_i^v>0$) inside the cone (\cref{fig:cone_coverage}).
We exclude primitives with no visible training views.
With equal weight per scene, $40.2\%$ of primitives need at most $75\%$ of their visible views to retain at least $90\%$ of their total contribution.
This fraction is $40.5\%$ and $41.1\%$ when we restrict the analysis to primitives visible in at least 5 and at least 10 training views, respectively.

\subsection{Substituting gate viewing directions at equal tile work}
\label{sec:supp_mismatch}
\begin{figure}[tbp]
  \centering
  \includegraphics[width=\linewidth]{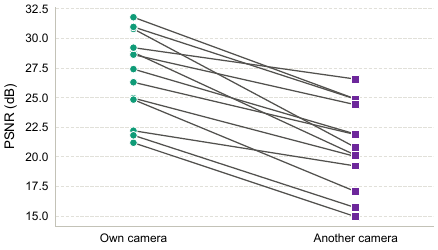}
  \caption{PSNR with gate viewing directions computed from the rendered camera center or from another training camera whose optical axis differs from that of the rendered camera by at least $30^\circ$, at the same tile work, Global mask (knee) + \paper at $\lambda=0.03$. Each line is one scene; both points average the same test views.}
  \label{fig:supp_direction_mismatch}
\end{figure}

Single-cone coverage shows that primitives contribute over different ranges of directions. We now test whether quality depends on giving each gate the viewing direction of the camera being rendered.
We keep the test cameras and the trained Global mask (knee) + \paper models at $\lambda=0.03$, and replace only the camera center used to compute each primitive's viewing direction $\mathbf{d}_i$.
For each test view, the replacement is a training camera drawn at random among those whose optical axis differs by at least $30^\circ$ (median $90^\circ$). These angles are measured between camera optical axes.
A wrong direction also changes how much is culled, so we shift all gate offsets by a common amount for both the correct and the replaced direction and compare PSNR at the tile work of the correct gate, interpolated per view. In 14 of the 378 test views, the replaced direction never reaches that tile work; we exclude them.
At equal tile work, the replaced direction loses $5.89$\,dB on average and $2.65$--$10.02$\,dB per scene (\cref{fig:supp_direction_mismatch}).
Using the training camera with the nearest center instead (median $8^\circ$ between optical axes), the loss is $0.03$\,dB, at most $0.11$\,dB per scene.
MaskGaussian + \paper gives the same result: $5.75$\,dB lower with the replaced direction and $0.02$\,dB lower with the nearest training camera.
The gates therefore depend on the viewing directions they receive, while substituting the nearest training camera has little effect on quality in this test.

\section{Supplement to methodology}
\label{sec:supp_methodology}

\subsection{First-order versus higher-order gates}
\label{sec:supp_sh2}
\begin{table}[tbp]
  \centering
  \omegatablestyle
  \caption{Higher-order gates against the first-order gate, mean over all 13 scenes and over the five view-dependent scenes. $\Delta$PSNR is taken at the same tile work by interpolating the first-order curve; $\Delta$flip is the change in the gate flip rate in percentage points (pp) at the same $\lambda$.}
  \label{tab:supp_sh_order}
  \begin{tabular*}{\linewidth}{@{\extracolsep{\fill}}lccccc@{}}
    \toprule
    & & \multicolumn{2}{c}{$\lambda=0.006632$} & \multicolumn{2}{c}{$\lambda=0.01$} \\
    \cmidrule(lr){3-4}\cmidrule(l){5-6}
    Degree & Scalars & $\Delta$PSNR (dB) & $\Delta$flip (pp) & $\Delta$PSNR (dB) & $\Delta$flip (pp) \\
    \midrule
    1 & 4  & 0      & 0       & 0      & 0 \\
    \multicolumn{6}{@{}l}{\emph{All 13 scenes}} \\
    2 & 9  & $+0.023$ & $+0.46$ & $+0.027$ & $+0.50$ \\
    3 & 16 & $+0.009$ & $+0.81$ & $-0.005$ & $+0.86$ \\
    \multicolumn{6}{@{}l}{\emph{View-dependent scenes (5)}} \\
    2 & 9  & $+0.007$ & $+0.73$ & $+0.017$ & $+0.76$ \\
    3 & 16 & $-0.013$ & $+1.23$ & $-0.038$ & $+1.26$ \\
    \bottomrule
  \end{tabular*}
\end{table}

Degree-2 and degree-3 SH gates can represent visibility from separated ranges of directions, at the price of $5$ and $12$ more scalars per Gaussian primitive.
We start from the Global mask (knee) models of all 13 scenes, initialize the added coefficients to zero so that training starts from the first-order gate, and keep all other settings of the main experiment.
We compare PSNR with the first-order curve over its six values of $\lambda$ at equal tile work, which explains the frame time of each model with a median $R^2$ of $0.995$ (\cref{sec:supp_cost}).
We also report separately the five scenes whose first-order gates flip most often at $\lambda=0.01$ (at least $2\%$): Treehill, Stump, Flowers, DrJohnson, and Bicycle.
At the two cost weights in \cref{tab:supp_sh_order}, higher-order gates change mean PSNR at equal work by $-0.04$ to $+0.03$\,dB and per-scene PSNR by $-0.16$ to $+0.12$\,dB, with no consistent sign.
On the five scenes with the highest first-order flip rates, degree 3 is $0.04$\,dB lower at $\lambda=0.01$.
Their gates flip more often at every order (\cref{tab:supp_sh_order}; Stump at $\lambda=0.01$: $4.2\%$, $5.6\%$, and $6.5\%$ for degrees 1, 2, and 3).
At $\lambda=0.03$ on all 13 scenes, the degree-2 gate is $0.04$\,dB above the first-order curve at equal work, higher on 9 of the 13 scenes.
We retain the first-order gate for its smaller parameter count and lower flip rates in these comparisons.

\subsection{Initialization and training phases}
\label{sec:supp_initialization_training}

\subsubsection{Gate initialization}
\label{sec:supp_init}
\begin{table}[tbp]
  \centering
  \omegatablestyle
  \caption{Gate initialization on the four parameter-evaluation scenes, Global mask (knee) + \paper at $\lambda=0.03$. $\Delta$PSNR and tile work are relative to K+ft; the last column is the PSNR difference from the main curve at the same tile work.}
  \label{tab:supp_init}
  \begin{tabular*}{\linewidth}{@{\extracolsep{\fill}}lccc@{}}
    \toprule
    Initialization & $\Delta$PSNR & Tile work & Equal-work gap \\
    \midrule
    Main: weighted axis, $b_i=-1.5$ & $-0.17$ & 0.521 & 0 \\
    Unweighted mean axis & $-0.16$ & 0.691 & $-0.17$ \\
    Random axis & $-0.25$ & 0.565 & $-0.14$ \\
    $b_i=-1.0$ & $-0.15$ & 0.514 & $+0.04$ \\
    $b_i=-1.25$ & $-0.18$ & 0.519 & $0.00$ \\
    $b_i=-2.0$ & $-0.22$ & 0.533 & $-0.07$ \\
    \bottomrule
  \end{tabular*}
\end{table}

The gate starts from the contribution-weighted mean viewing direction with offset $b_i=-1.5$ (\cref{tab:supp_settings}). We replace one choice at a time on the four parameter-evaluation scenes at $\lambda=0.03$ and compare PSNR with the main curve at equal tile work (\cref{tab:supp_init}).
Replacing the axis costs the most: the unweighted mean direction loses $0.17$\,dB and a random direction $0.14$\,dB, because the gate then has to rotate its cone before it can close the views where the primitive contributes little.
The offset matters less. Starting closer to the gate boundary ($b_i=-1.0$) is $0.04$\,dB higher and $-1.25$ is unchanged, while $-2.0$ is $0.07$\,dB lower; these changes are smaller than those from replacing the axis. We keep $-1.5$, which keeps the initial soft gates near one so that initial renders stay close to $K$.

\subsubsection{Gated versus ungated refinement after the soft phase}
\label{sec:supp_phases}
\begin{table}[tbp]
  \centering
  \omegatablestyle
  \caption{Endings of training from the soft-to-hard switch state, Global mask (knee) + \paper at $\lambda=0.03$, mean over 13 scenes. Tile work is relative to K+ft. All rows use hard gates at evaluation; the last row applies the gate decisions of the switch state.}
  \label{tab:supp_phases}
  \begin{tabular*}{\linewidth}{@{\extracolsep{\fill}}lcccc@{}}
    \toprule
    Ending & PSNR$\uparrow$ & SSIM$\uparrow$ & LPIPS$\downarrow$ & Tile work \\
    \midrule
    Stop at the switch & 26.81 & 0.823 & 0.289 & 0.559 \\
    1,000 hard steps (\paper) & 26.88 & 0.824 & 0.288 & 0.566 \\
    1,000 ungated steps & 25.28 & 0.803 & 0.306 & 0.515 \\
    \bottomrule
  \end{tabular*}
\end{table}

\begin{figure}[tbp]
  \centering
  \includegraphics[width=\linewidth]{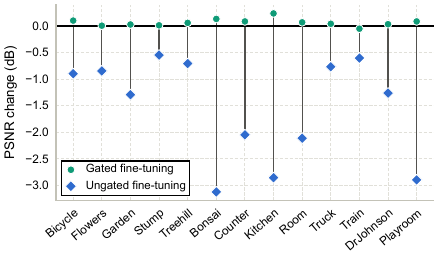}
  \caption{PSNR change from the soft-to-hard switch state after 1,000 more steps, Global mask (knee) + \paper at $\lambda=0.03$. Gated fine-tuning trains the Gaussian attributes with the gates fixed, as in the hard phase of \paper. Ungated fine-tuning trains without gates and is then evaluated with the gate decisions of the switch state.}
  \label{fig:supp_phase_recovery}
\end{figure}

Training switches from soft to hard gates after 4,000 of the 5,000 steps (\cref{tab:supp_settings}). In the last 1,000 steps the gates stay fixed and only the Gaussian attributes are trained.
We ask what these steps add and whether the gate must be present while the attributes are trained.
For this ablation, we use a separate training run of Global mask (knee) + \paper at $\lambda=0.03$ on all 13 scenes with the main settings and save the state at the soft-to-hard switch.
From the switch state, we compare three endings, each evaluated with hard gates: stopping at the switch, the 1,000 hard steps of \paper, and 1,000 ungated steps on the same sequence of training views.
The ungated ending is evaluated with exactly the per-view gate decisions of the switch state.

\Cref{tab:supp_phases} gives the means.
Stopping at the switch costs $0.06$\,dB, between $-0.05$ and $+0.24$\,dB per scene, so most of the quality is already reached in the soft phase.
The hard steps raise tile work by $1.2\%$ of the switch state, between $0.4\%$ and $2.4\%$ per scene, which takes back $1.5\%$ of the tile work that the gate removed.
Ungated fine-tuning loses $1.54$\,dB against the switch state, between $0.55$ and $3.12$\,dB per scene (\cref{fig:supp_phase_recovery}).
Without the gate, the remaining primitives are trained while the skipped ones still render, so nothing trains them to compensate for the skipped ones. The gate therefore has to be present while the attributes are trained.
From MaskGaussian, the hard steps add $0.04$\,dB and $1.1\%$ of tile work, and the ungated ending loses $1.33$\,dB, so the same holds for a starting point trained with a learned mask.

\subsection{Gate updates under the tile cost}
\label{sec:supp_gate_updates}

\subsubsection{Reconstruction--cost balance in gate updates}
\begin{figure}[tbp]
  \centering
  \includegraphics[width=\linewidth]{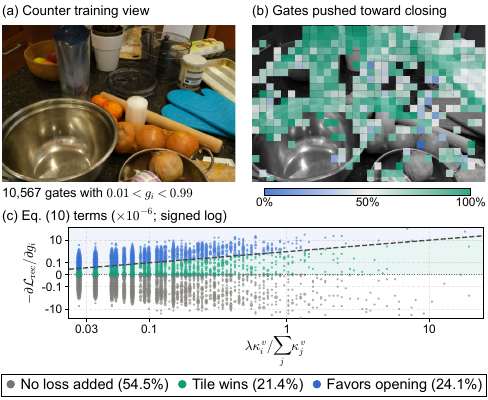}
  \caption{Gate updates across one Counter training view. (a) Soft-gated render. (b) Fraction of gates whose joint gradient favors closing, grouped by projected center in $48\times48$-pixel cells with at least five centers. (c) The two terms in Eq.~(10) of the main paper. The diagonal marks equality; the green points are gates for which tile savings outweigh an increase in reconstruction loss.}
  \label{fig:supp_gate_balance_counter}
\end{figure}

\begin{figure}[tbp]
  \centering
  \includegraphics[width=\linewidth]{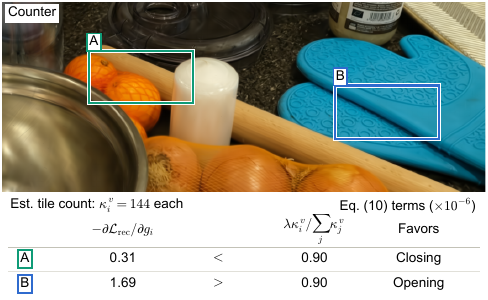}
  \caption{Two gate updates at the same estimated tile count in Counter. Boxes show the projected footprints of individual Gaussian primitives. The reconstruction term in Eq.~(10) of the main paper is smaller than the tile term for A and larger for B, giving opposite update directions.}
  \label{fig:supp_gate_balance_pair}
\end{figure}

To see when the tile penalty changes a gate update, we evaluate both sides of Eq.~(10) of the main paper on a Counter training view (DSCF5858).
We take the trained Global mask (knee) + \paper model at $\lambda=0.03$ and evaluate its soft gates at $\tau_1=0.02$.
Among the $10{,}567$ projected primitives with $0.01<g_i<0.99$, $21.4\%$ have a reconstruction gradient that favors opening, but save more in tile penalty than they add in reconstruction loss when the gate is lowered. The joint gradient therefore favors closing for these primitives (\cref{fig:supp_gate_balance_counter}).

\Cref{fig:supp_gate_balance_pair} shows two primitives from the same view with equal estimated tile counts.
Primitive B lies on the flatter glove surface and contributes across a broader set of views than A.
Taking the 210 training views in order of decreasing ungated contribution, B needs 94 views to account for at least $90\%$ of its contribution, while A needs 71.
In the view shown, B's reconstruction term outweighs the tile savings and favors opening, while the tile savings outweigh A's reconstruction term and favor closing.

\subsubsection{Effect of tile weighting on gate decisions}
\begin{figure}[tbp]
  \centering
  \includegraphics[width=\linewidth]{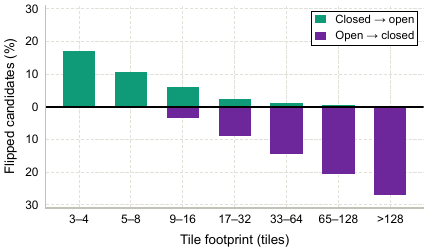}
  \caption{Gate decisions that change when the equal charge per primitive is replaced by the tile cost, grouped by tile footprint. Candidates are undecided gates whose reconstruction gradient favors opening, at step 2,000 on 8 training views of each of the 13 scenes. Bars give the share of candidates in each group that flip in each direction.}
  \label{fig:supp_gate_flip_bins}
\end{figure}

The examples above come from one view. To count across scenes which decisions depend on charging by tile coverage, we compare the tile cost with a cost that charges every in-frustum primitive the same.
We rerun Global mask (knee) + \paper at $\lambda=0.03$ on all 13 scenes with the main settings and stop at step 2,000, halfway through the soft phase, on 8 evenly spaced training views per scene.
For each gate, we compute the gradient of the reconstruction loss and of each cost. Both costs normalize their weights to sum to one over the in-frustum primitives, so they share $\lambda$, and only the cost changes between the two.
We keep the gates that are still undecided ($0.05<g_i<0.95$) and whose reconstruction gradient favors opening: $1.98$M of the $24.8$M in-frustum gates.
Replacing the equal charge with the tile cost turns $13.4\%$ of them from closed to open and $1.3\%$ from open to closed (\cref{fig:supp_gate_flip_bins}).
The two kinds of flip separate by footprint. Closing flips grow from $0.4\%$ at 5--8 tiles to $26.9\%$ above 128 tiles, while opening flips fall from $17.1\%$ at 3--4 tiles to $0.15\%$ above 128 tiles.
At the same reconstruction gain, the tile cost therefore keeps small primitives and closes large ones. This explains the local mechanism; the resulting trade-off between work and quality is measured in the main paper.

\section{Extended and robustness experiments}
\label{sec:supp_extended}

This section reports additional comparisons, gate behavior and rendering work, training variants, and tests of robustness and image quality.

\subsection{Additional starting points and method comparisons}
\label{sec:supp_additional_comparisons}

\subsubsection{Unpruned 3DGS as the starting point}
\label{sec:supp_m0}
\begin{table}[tbp]
  \centering
  \omegatablestyle
  \caption{\paper added to the unpruned 3DGS model (M0), mean over 13 scenes. Changes and tile work are relative to M0 fine-tuned for the same 5,000 steps without the gate (M0+ft). Speedups are over M0+ft on gsplat.}
  \label{tab:supp_m0}
  \begin{tabular*}{\linewidth}{@{\extracolsep{\fill}}lccccccc@{}}
    \toprule
    $\lambda$ & $\Delta$PSNR & $\Delta$SSIM & $\Delta$LPIPS & Tile work & Eval. & 4K & 8K \\
    \midrule
    0.01 & $+0.05$ & $0.000$ & $+0.002$ & 0.548 & 1.63$\times$ & 1.59$\times$ & 1.52$\times$ \\
    0.03 & $-0.07$ & $-0.002$ & $+0.007$ & 0.396 & 1.96$\times$ & 2.05$\times$ & 1.94$\times$ \\
    \bottomrule
  \end{tabular*}
\end{table}

\paper does not need a pruned input. We add it directly to the official 3DGS models (M0) of all 13 scenes with the main settings and compare with ungated fine-tuning of M0 for the same 5,000 steps (M0+ft).
At $\lambda=0.01$, \paper keeps $0.55$ of the tile work of M0+ft and changes PSNR by $+0.05$\,dB; at $\lambda=0.03$, it keeps $0.40$ and changes PSNR by $-0.07$\,dB (\cref{tab:supp_m0}). On gsplat, these models render $1.63\times$ and $1.96\times$ faster than M0+ft at the evaluation resolution, and $1.52\times$ and $1.94\times$ at 8K.
Unpruned models leave more primitives that contribute only in some views, so the same $\lambda$ removes a larger share of the work than from the knee model ($0.73$ and $0.57$).

\subsubsection{Comparison with level-of-detail methods}
\label{sec:supp_lod}
\begin{table*}[tp]
  \centering
  \omegatablestyle
  \caption{Level-of-detail methods against \paper, mean over 13 scenes. Each method uses its own training, renderer, and quality evaluation on the same test views; FPS includes the level-of-detail selection. Storage counts all levels. $^*$12 scenes; one scene exceeds the 8\,GB memory at 4K.}
  \label{tab:supp_lod}
  \begin{tabular*}{\linewidth}{@{\extracolsep{\fill}}l ccc ccc cc c@{}}
    \toprule
    & & & & \multicolumn{3}{c}{FPS, RTX 5090} & \multicolumn{2}{c}{FPS, RTX 3070 Ti Laptop} & \\
    \cmidrule(lr){5-7}\cmidrule(lr){8-9}
    Method & PSNR$\uparrow$ & SSIM$\uparrow$ & LPIPS$\downarrow$ & Eval. & 4K & 8K & Eval. & 4K & MB \\
    \midrule
    Octree-GS & 27.73 & 0.840 & 0.208 & 243 & 95 & 32 & 54 & 16 & 163 \\
    FLoD, selective 5--4--3 & 26.78 & 0.802 & 0.267 & 308 & 70 & 21 & 69 & 12$^*$ & 883 \\
    FLoD, level 5 & 27.36 & 0.828 & 0.230 & 273 & 75 & 22 & 57 & 12$^*$ & 883 \\
    \midrule
    K+ft (gsplat) & 27.07 & 0.828 & 0.278 & 1036 & 427 & 136 & 249 & 63 & 188 \\
    \quad + \paper, $\lambda=0.03$ & 26.87 & 0.824 & 0.289 & 1321 & 618 & 204 & 384 & 94 & 200 \\
    \bottomrule
  \end{tabular*}
\end{table*}

Octree-GS~\cite{suppref:octreegs} and FLoD~\cite{suppref:flod} also select Gaussian primitives per view, by level of detail.
They train their own representations and render with their own code, so they do not share an input model with \paper, and we report absolute numbers only (\cref{tab:supp_lod}).
Octree-GS uses the released models; FLoD is trained on our data with its official settings and renders with its selective mode over levels 5, 4, and 3.
On the RTX 5090, Octree-GS reaches $27.73$\,dB at 243\,FPS and FLoD $26.78$\,dB at 308\,FPS at the evaluation resolution, while Global mask (knee) + \paper at $\lambda=0.03$ renders at about 1320\,FPS on gsplat with $26.87$\,dB.

\subsubsection{Qualitative comparison from the same starting model}
\label{sec:supp_compare_gallery}
\begin{figure*}[tp]
  \centering
  \includegraphics[width=\linewidth]{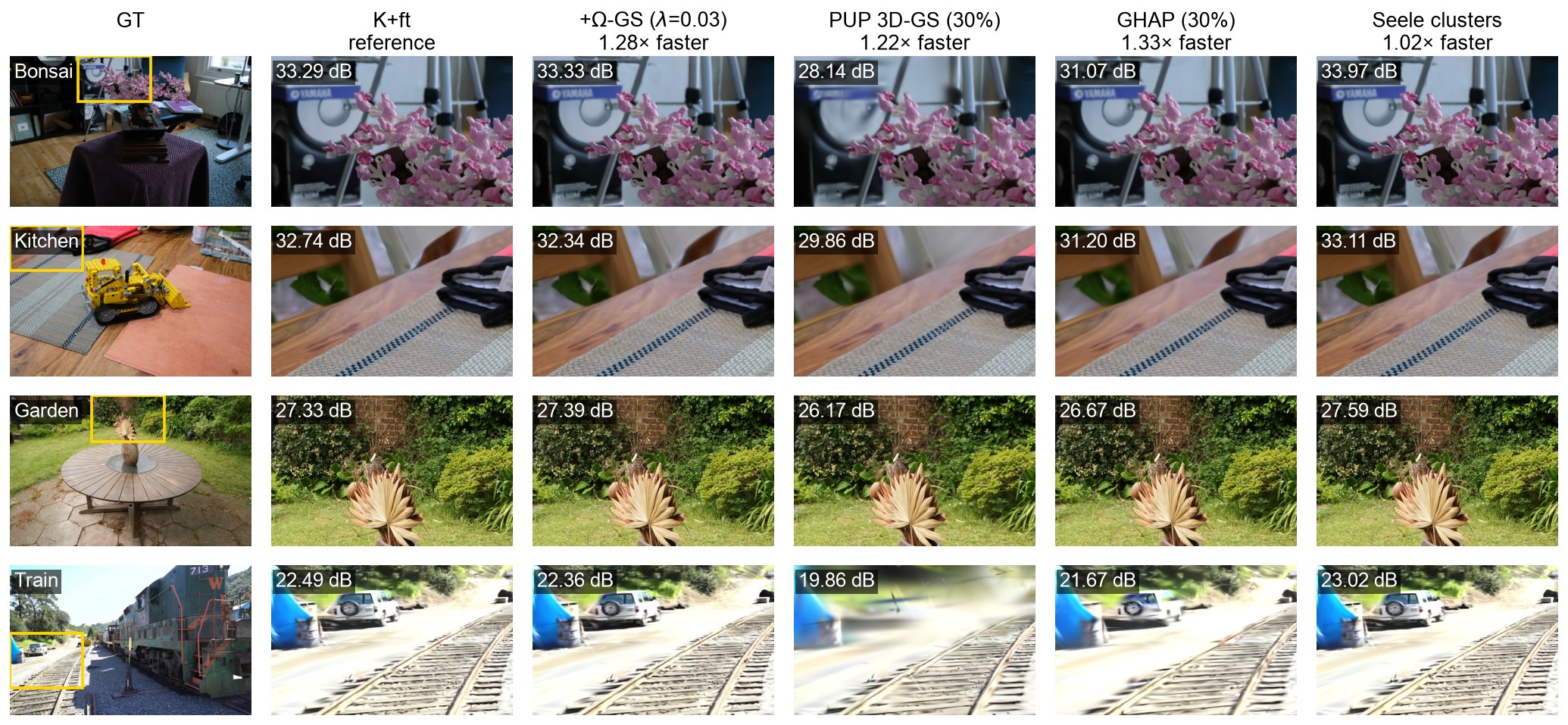}
  \caption{One test view per scene from the same Global mask (knee) model. The GT column shows the full view and the crop box; the other columns show the crop. PSNR is for the full view; the speedup over K+ft in each heading is the 13-scene mean at the evaluation resolution on the RTX 5090. The crop is chosen automatically where PUP 3D-GS and GHAP differ most from GT relative to \paper.}
  \label{fig:supp_compare_gallery}
\end{figure*}

\Cref{fig:supp_compare_gallery} compares \paper with PUP 3D-GS and GHAP keeping $30\%$ of the primitives, which reach a similar speed, and with Seele's group models, all from the same knee model.
The crops show the regions where PUP 3D-GS and GHAP lose most against \paper: removing primitives from the model blurs thin structures in the shown views, while \paper preserves these structures.

\subsection{Gate behavior and rendering work}
\label{sec:supp_behavior_work}

\subsubsection{Gate activation statistics over training views}
\label{sec:supp_cone_stats}
\begin{figure}[tbp]
  \centering
  \includegraphics[width=\linewidth]{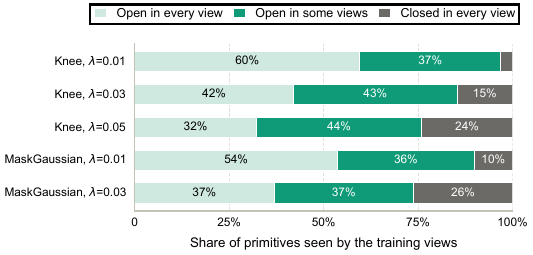}
  \caption{Hard gates of the trained models over the training views in which each primitive lies in the frustum, mean over 13 scenes.}
  \label{fig:supp_cone_stats}
\end{figure}

Single-cone coverage measures what a cone could keep before training. We now measure what the trained gates keep.
For each primitive of the 13 trained models, we record its hard gate in every training view in which it lies in the frustum and sort the primitives into three groups: open in every such view, closed in every such view, and open in some views only.
\Cref{fig:supp_cone_stats} shows that this third group holds $36$--$44\%$ of the primitives at every $\lambda$ and starting point, $43\%$ for Global mask (knee) at $\lambda=0.03$.
In the training views that see them, these direction-dependent primitives are closed in $60\%$ of the views on average, and they account for $54\%$ of the tile work that \paper skips for Global mask (knee) at $\lambda=0.03$; the rest comes from primitives closed in every view.
A per-view gate therefore does work that a view-independent mask cannot: about half of the savings come from primitives that are kept in some views.

\subsubsection{Individual gate activation along a camera path}
\label{sec:supp_strip}
\begin{figure}[tbp]
  \centering
  \includegraphics[width=\linewidth]{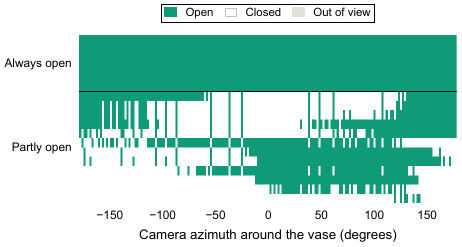}
  \caption{Hard gates of primitives on the Garden vase, Global mask (knee) + \paper at $\lambda=0.03$. Each row is one primitive and each column one of the 185 cameras, sorted by azimuth around the vase. The rows show the six primitives that are always open and 12 randomly drawn primitives that are open only along part of the path, sorted by the first camera in which they open.}
  \label{fig:supp_gate_strip}
\end{figure}

To show how gates change along a camera path, we follow a fixed set of primitives on one object.
In Garden, we take the 1,049 primitives of Global mask (knee) + \paper at $\lambda=0.03$ that lie within $0.05$ of the camera extent from the point the cameras look at, which lies on the vase in the middle of the table. We record their hard gates in all 185 training and test cameras, sorted by azimuth around the vase.
Each of these primitives is in view in at least half of the cameras.
Of them, $0.6\%$ stay open in every camera that sees them and $9.9\%$ never open. The other $89.5\%$ open only along part of the path, for a median of $39\%$ of the cameras that see them (\cref{fig:supp_gate_strip}).

\subsubsection{Remaining tile work and rendered primitive counts}
\label{sec:supp_work}
\begin{table}[tbp]
  \centering
  \omegatablestyle
  \caption{Rendering work of each starting point + \paper relative to its K+ft, 13 scenes. Tile work and Rendered are ratios of tile work and rendered primitive counts, respectively.}
  \label{tab:supp_work}
  \begin{tabular*}{\linewidth}{@{\extracolsep{\fill}}lccc@{}}
    \toprule
    Starting point & $\lambda$ & Tile work & Rendered \\
    \midrule
    Global mask (knee) & 0.0025 & 0.860 & 0.872 \\
     & 0.006632 & 0.782 & 0.811 \\
     & 0.01 & 0.734 & 0.772 \\
     & 0.018 & 0.650 & 0.695 \\
     & 0.03 & 0.567 & 0.607 \\
     & 0.05 & 0.484 & 0.505 \\
    \midrule
    Global mask (aggressive) & 0.01 & 0.766 & 0.793 \\
     & 0.03 & 0.614 & 0.634 \\
     & 0.05 & 0.536 & 0.533 \\
    \midrule
    Speedy-Splat & 0.006632 & 0.767 & 0.823 \\
     & 0.01 & 0.722 & 0.793 \\
     & 0.03 & 0.586 & 0.674 \\
    \midrule
    MaskGaussian & 0.006632 & 0.684 & 0.748 \\
     & 0.01 & 0.627 & 0.699 \\
     & 0.03 & 0.457 & 0.523 \\
    \bottomrule
  \end{tabular*}
\end{table}

\Cref{tab:supp_work} reports the hardware-independent work of each model with \paper relative to its K+ft, as per-view ratios averaged over views and scenes.
Tile work sums the number of entries traversed up to the last entry reached by any pixel in each tile, as in \cref{sec:supp_cost}. The rendered primitive count is the number passed to the rasterizer in a view, before its own frustum tests.
For comparison from the same knee model, PUP 3D-GS and GHAP keeping $30\%$ of the primitives leave $0.676$ and $0.566$ of the tile work, against $0.567$ for \paper at $\lambda=0.03$; Seele's group models keep $69\%$ of the primitives per view but $1.005$ of the tile work.
Continuing the global mask from the knee to $\rho=0.8$, $0.5$, $0.3$, and $0.1$ leaves $0.916$, $0.728$, $0.562$, and $0.333$.
Both fall monotonically with $\lambda$ on every starting point; on MaskGaussian at $\lambda = 0.03$, the gate leaves $0.457$ of the tile work and $0.523$ of the rendered Gaussian primitives.

\subsubsection{Rendering time prediction and alternative cost terms}
\label{sec:supp_cost}
\begin{figure*}[tp]
  \centering
  \includegraphics[width=\linewidth]{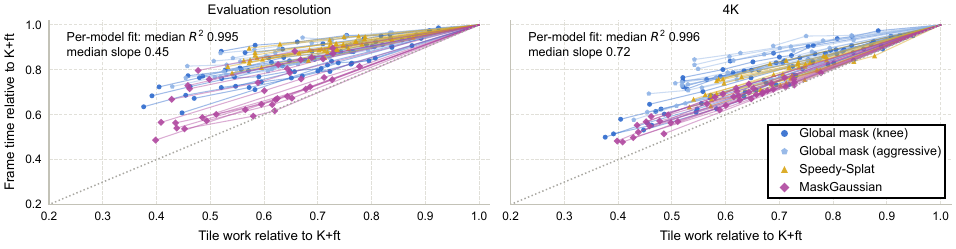}
  \caption{Frame time against tile work, both relative to K+ft, on the RTX 5090. Each line is one model (scene and starting point) over its values of $\lambda$, ending at K+ft at $(1,1)$; the dotted line marks proportionality.}
  \label{fig:supp_work_time}
\end{figure*}

A tile-based rasterizer copies each projected Gaussian primitive once for every $16\times16$ tile that its 2D footprint overlaps, and sorts these primitive--tile pairs by tile and depth before compositing~\cite{suppref:kerbl2023gaussiansplatting}.
The rendering cost that a method reduces is often reported as the number of Gaussian primitives or of primitive--tile pairs, but these counts predict the measured rasterization time only roughly.
We therefore measure tile work: the total number of entries traversed across tiles, counting up to the last entry reached by any pixel in each tile. Gaussian primitives behind saturated pixels are cheap to composite but still pay for projection, duplication, and sorting, and tile work counts only the entries that compositing actually reaches.

On the 13 scenes of the main experiment, timed on the RTX 5090, we fit the frame time of each model against its tile work, both relative to K+ft, over its values of $\lambda$ (\cref{fig:supp_work_time}).
Within each model, tile work explains the frame time with a median $R^2$ of $0.995$ at the evaluation resolution and $0.996$ at 4K.
The slope gives the share of the frame time that scales with tile work: its median rises from $0.45$ at the evaluation resolution to $0.72$ at 4K, and the rest is a fixed per-frame cost that \paper cannot remove.
This is why the speedup of \paper grows with resolution on the RTX 5090, and why it is larger on the slower laptop GPU (\cref{sec:supp_laptop}).
The other counts explain less. In an earlier measurement over 101 runs on the four parameter-evaluation scenes (\cref{sec:supp_setup}), which start from a pruned model that keeps about $25\%$ of the Gaussian primitives of 3DGS and are timed on an RTX 3070 Ti Laptop GPU, the total tile footprint of the rendered Gaussian primitives explains $76$--$89\%$ of the per-view variance in rendering time, against $98$--$99\%$ for tile work.

To use tile work as a training cost, we replace each primitive's footprint $\kappa_i^v$ in Eq.~\eqref{eq:cost} of the main paper with the number of tiles whose traversed entries include that primitive under the current soft gates. This tests whether a more accurate cost yields a better trade-off.
It does not: from the Global mask (knee) models on the four parameter-evaluation scenes, the tile-work cost moves the speedup at the same PSNR change by at most $0.03\times$ (\cref{sec:supp_robust}), so the better proxy only moves the operating point along the same curve, like a larger $\lambda$.

\paragraph{Tile size of the cost.}
HiGS uses $8\times8$-pixel tiles instead of $16\times16$. We train with the cost counted on $8\times8$ tiles on the four parameter-evaluation scenes and measure tile work on $16\times16$ tiles as elsewhere: the result lies $0.01$--$0.06$\,dB below the main curve, so the tile size of the cost does not change the trade-off. Timed on the RTX 5090 at $\lambda=0.01$--$0.05$, these models render $1.20$--$1.43\times$ faster than K+ft on gsplat and $1.15$--$1.33\times$ on HiGS at the evaluation resolution.

\subsection{Training variants}
\label{sec:supp_training_variants}

\subsubsection{Alternative optimization and densification strategies}
\label{sec:supp_variants}
\begin{table}[tbp]
  \centering
  \omegatablestyle
  \caption{Training variants on the four parameter-evaluation scenes, Global mask (knee) + \paper. Columns as in \cref{tab:supp_init}. A dash means the variant removes more work than any point of the main curve.}
  \label{tab:supp_variants}
  \begin{tabular*}{\linewidth}{@{\extracolsep{\fill}}lcccc@{}}
    \toprule
    Variant & $\lambda$ & $\Delta$PSNR & Tile work & Equal-work gap \\
    \midrule
    Straight-through gate & 0.01 & $-1.30$ & 0.531 & $-1.15$ \\
     & 0.03 & $-2.78$ & 0.380 & -- \\
    Binarization pull & 0.01 & $+0.05$ & 0.699 & $+0.02$ \\
     & 0.05 & $-0.37$ & 0.445 & $+0.02$ \\
    Front RGBA distillation & 0.01 & $+0.02$ & 0.799 & $-0.07$ \\
     & 0.05 & $-0.23$ & 0.577 & $-0.14$ \\
    Densification $+30\%$ & 0.01 & $-0.01$ & 0.742 & $-0.08$ \\
     & 0.05 & $-0.43$ & 0.482 & $-0.15$ \\
    Densification $+60\%$ & 0.01 & $-0.02$ & 0.788 & $-0.11$ \\
     & 0.05 & $-0.41$ & 0.507 & $-0.20$ \\
    \bottomrule
  \end{tabular*}
\end{table}

We also tested four changes to training that \paper does not use, each replacing one part of the main settings on the four parameter-evaluation scenes (\cref{tab:supp_variants}).
A straight-through binary gate, which uses hard gates in the forward pass from the first step, is $1.15$\,dB below the main curve at equal work at $\lambda=0.01$ and loses $2.8$--$3.7$\,dB at larger $\lambda$ on these scenes.
A pull of the soft gates toward 0 or 1 improves PSNR at equal work by $0.02$\,dB on these scenes.
Distilling the RGBA of the front entries of each pixel loses $0.07$--$0.14$\,dB, and adding $30\%$ or $60\%$ more primitives by densification loses $0.08$--$0.20$\,dB at equal work in these tests.

\subsubsection{Deleting primitives closed in all training views}
\label{sec:supp_delete}
\begin{table}[tbp]
  \centering
  \omegatablestyle
  \caption{Training with and without deleting primitives whose gates stay closed in every training view, Global mask (knee) + \paper at $\lambda=0.03$, mean over 13 scenes. $\Delta$PSNR and tile work are relative to K+ft; the equal-work gap is the PSNR difference from the main curve at the same tile work. Speedups over K+ft use paired timings on gsplat at the evaluation resolution on an RTX 5090.}
  \label{tab:supp_delete}
  \begin{tabular*}{\linewidth}{@{\extracolsep{\fill}}lccccc@{}}
    \toprule
    Training & Deleted & $\Delta$PSNR & Tile work & Equal-work gap & Speedup \\
    \midrule
    No deletion (\paper) & 0 & $-0.20$ & 0.567 & 0 & 1.33$\times$ \\
    With deletion & $14.8\%$ & $-0.21$ & 0.565 & $-0.005$ & 1.33$\times$ \\
    \bottomrule
  \end{tabular*}
\end{table}

With hard gates, a Gaussian primitive that is closed in every training view contributes nothing to those renders, so it could be deleted to save storage.
We test a deletion rule on all 13 scenes, Global mask (knee) + \paper at $\lambda=0.03$: every 500 steps of the soft phase, we mark the primitives whose hard gate is closed in every training view where they overlap the image, and delete a primitive after two consecutive marks.
We compare it with the main training, which deletes nothing, at equal tile work (\cref{tab:supp_delete}).
Deletion removes $14.8\%$ of the primitives on average and up to $33\%$ on one scene, and lies $0.005$\,dB below the main curve at equal tile work.
In hard-gated views where a primitive is already closed, deleting it saves storage without further reducing tile work. Timed in the same run, \paper renders $1.33\times$ faster than K+ft with and without deletion. \paper keeps all primitives and stores the gate of each; the main experiment uses no deletion.

\paragraph{Deleting closed primitives after training.}
\begin{table}[tbp]
  \centering
  \omegatablestyle
  \caption{Deleting the primitives whose gates are closed in every training view after training, mean over 13 scenes. \#G counts primitives in millions; storage includes the gates. K+ft stores $0.756$\,M primitives in $188$\,MB for Global mask (knee) and $1.347$\,M in $334$\,MB for MaskGaussian.}
  \label{tab:supp_delete_post}
  \begin{tabular*}{\linewidth}{@{\extracolsep{\fill}}lc cc cc@{}}
    \toprule
    & & \multicolumn{2}{c}{\#G (M)} & \multicolumn{2}{c}{Storage (MB)} \\
    \cmidrule(lr){3-4}\cmidrule(l){5-6}
    Starting point & $\lambda$ & Kept all & Deleted & Kept all & Deleted \\
    \midrule
    Global mask (knee) & 0.01 & 0.756 & 0.741 & 200 & 196 \\
     & 0.03 & 0.756 & 0.663 & 200 & 175 \\
     & 0.05 & 0.756 & 0.589 & 200 & 156 \\
    MaskGaussian & 0.01 & 1.347 & 1.218 & 357 & 322 \\
     & 0.03 & 1.347 & 1.014 & 357 & 268 \\
    \bottomrule
  \end{tabular*}
\end{table}

The rule above deletes during training. A trained model can also be thinned afterwards: we delete from each trained model of the main experiment the primitives whose hard gate is closed in every training view, and keep the gates of the rest.
\Cref{tab:supp_delete_post} gives the primitives and storage that remain.
At $\lambda=0.03$, deletion removes $12\%$ of the primitives of Global mask (knee) + \paper and $25\%$ of MaskGaussian + \paper, so both models become smaller than their K+ft: $175$ against $188$\,MB, and $268$ against $334$\,MB.
A deleted primitive is closed in every training view and almost never opens in a test view: deletion changes PSNR by $-0.002$\,dB or less on average over 13 scenes, at most $0.016$\,dB on one scene, and tile work by less than $0.2\%$.
It saves only the gate test of the deleted primitives during rendering. Rendering all primitives with the in-kernel gate is $2.4$--$3.6\%$ slower than rendering only the kept primitives of each view, precompacted, at the evaluation resolution on the RTX 5090; scaling this by the share of the skipped primitives that deletion removes gives an estimated speedup of at most $1.1\%$.
Deletion therefore reduces storage at almost no cost in quality or speed, which suits GPUs with little memory, as in \cref{sec:supp_laptop}.

\subsubsection{Self-distillation}
\label{sec:supp_sd}
\begin{table}[tbp]
  \centering
  \omegatablestyle
  \caption{Training the gates with ground-truth images or with the renders of the input model (self-distillation), Global mask (knee) + \paper at $\lambda=0.03$, mean over 13 scenes. Columns as in \cref{tab:supp_delete}.}
  \label{tab:supp_sd}
  \begin{tabular*}{\linewidth}{@{\extracolsep{\fill}}lcccc@{}}
    \toprule
    Supervision & $\Delta$PSNR & Tile work & Equal-work gap & Speedup \\
    \midrule
    Ground truth (\paper) & $-0.20$ & 0.567 & 0 & 1.33$\times$ \\
    SD-train & $-0.38$ & 0.584 & $-0.20$ & 1.32$\times$ \\
    SD-novel & $-0.31$ & 0.605 & $-0.14$ & 1.29$\times$ \\
    SD-mask & $-0.30$ & 0.688 & $-0.23$ & 1.22$\times$ \\
    \bottomrule
  \end{tabular*}
\end{table}

\paper trains with ground-truth images. A gate could also be trained without them, by using the renders of the input model $K$ as the targets.
We test three such variants on all 13 scenes, Global mask (knee) at $\lambda=0.03$: SD-train uses $K$'s renders at the training cameras; SD-novel uses half training cameras and half cameras interpolated between them; SD-mask is SD-novel with the Gaussian attributes frozen, training only the gates for the 4,000 soft steps.
Every variant is lower in PSNR than training with ground truth, both at the same $\lambda$ and at equal tile work (\cref{tab:supp_sd}).
SD-train and SD-novel lose $0.38$ and $0.31$\,dB against K+ft, against $0.20$\,dB with ground truth, and lie $0.20$ and $0.14$\,dB below the main curve at equal tile work.
SD-mask keeps more work, $0.69$ of K+ft against $0.57$ with ground truth, and still lies $0.23$\,dB below the main curve. In the same timing run, the three variants render $1.32\times$, $1.29\times$, and $1.22\times$ faster than K+ft, against $1.33\times$ with ground truth.
\paper therefore trains with ground-truth images.

\subsubsection{Longer training for gated and ungated models}
\label{sec:supp_longer}
\begin{table}[tbp]
  \centering
  \omegatablestyle
  \caption{\paper and ungated fine-tuning trained for 5,000 and 10,000 steps, Global mask (knee) at $\lambda=0.03$, mean over 13 scenes. Columns as in \cref{tab:supp_delete}, all relative to K+ft (5,000 steps); the equal-work gap compares with the 5,000-step curve of \paper. $^\dagger$Over K+ft10k, which renders at the speed of K+ft.}
  \label{tab:supp_longer}
  \begin{tabular*}{\linewidth}{@{\extracolsep{\fill}}lcccc@{}}
    \toprule
    Training & $\Delta$PSNR & Tile work & Equal-work gap & Speedup \\
    \midrule
    K+ft10k & $+0.06$ & 1.015 & -- & 0.99$\times$ \\
    \paper, 5,000 steps & $-0.20$ & 0.567 & 0 & 1.33$\times$ \\
    \paper, 10,000 steps & $-0.19$ & 0.526 & $+0.10$ & 1.38$\times$$^\dagger$ \\
    \bottomrule
  \end{tabular*}
\end{table}

\paper trains for 5,000 steps, the budget of K+ft, so that its gains over K+ft do not come from longer training.
To see what a larger budget gives, we train \paper for 10,000 steps, with the temperature schedule stretched to the longer soft phase, and ungated fine-tuning for the same 10,000 steps (K+ft10k), on all 13 scenes from Global mask (knee) at $\lambda=0.03$ (\cref{tab:supp_longer}).
The longer training removes more work, $0.526$ of the tile work of K+ft against $0.567$, and lies $0.10$\,dB above the 5,000-step curve at equal tile work, on 10 of the 13 scenes.
K+ft10k gains $0.06$\,dB over K+ft, so the longer schedule helps \paper by more than it helps ungated fine-tuning. The 10,000-step model renders $1.38\times$ faster than K+ft10k, against $1.33\times$ for \paper over K+ft.
\paper therefore has headroom beyond the equal-budget setting used throughout the paper.

\subsection{Robustness and quality}
\label{sec:supp_robustness_quality}

\subsubsection{Temporal stability}
\label{sec:supp_temporal}
\begin{table}[tbp]
  \centering
  \omegatablestyle
  \caption{Switching along the same short camera paths as \cref{tab:supp_temporal}, mean over 13 scenes. All gated models use $\lambda=0.03$. Switch averages per-step rates: flipped gates over in-frustum Gaussian primitives for \paper, changed selections over in-view anchors for Octree-GS, and changed selections over Gaussian primitives selected at the current step for FLoD. For Seele, it is the fraction of steps with a group change; for Seele clusters + \paper, the two values are gate flips on steps without a group change / group changes. These rates have different denominators. Seele clusters + \paper renders each frame with the group Seele picks, trained with the gate as in Seele (full), and its pop compares the current and the previous frame's group and gates at the same camera. Octree-GS and FLoD use their own renderers.}
  \label{tab:supp_temporal_methods}
  \begin{tabular*}{\linewidth}{@{\extracolsep{\fill}}lcccc@{}}
    \toprule
    Method & Diff.\ ratio & Switch & Pop p99.9 & Visible \\
    \midrule
    Knee + \paper & 1.000 & 0.107\% & 6.54 & 0.250\% \\
    PUP (50\%) + \paper & 1.000 & 0.112\% & 5.85 & 0.231\% \\
    GHAP (50\%) + \paper & 1.000 & 0.103\% & 5.42 & 0.237\% \\
    Seele clusters & 1.006 & 1.442\% & 0.39 & 0.157\% \\
    Seele clusters + \paper & 1.003 & 0.111\% / 1.442\% & 7.28 & 0.420\% \\
    Octree-GS & 0.996 & 0.081\% & 0.33 & 0.005\% \\
    FLoD, selective 5--4--3 & 0.939 & 0.353\% & 7.37 & 0.288\% \\
    \bottomrule
  \end{tabular*}
\end{table}

\begin{table}[tbp]
  \centering
  \omegatablestyle
  \caption{Temporal stability on short camera paths, mean over scenes. Diff.\ ratio is the frame difference relative to K+ft. Short flip is the mean per-step gate flip rate on these short paths. Pop p99.9 averages the per-step 99.9th percentile of pixel pops, on a 0--255 scale. Visible is the mean share of pixels with a pop above 5 on the same scale.}
  \label{tab:supp_temporal}
  \begin{tabular*}{\linewidth}{@{\extracolsep{\fill}}p{58pt}c cccc@{}}
    \toprule
    Starting point & $\lambda$ & Diff.\ ratio & \shortstack{Short\\flip} & Pop p99.9 & Visible \\
    \midrule
    Global mask (knee) & 0.01 & 1.001 & 0.093\% & 4.17 & 0.135\% \\
                  & 0.03 & 1.000 & 0.107\% & 6.54 & 0.250\% \\
                  & 0.05 & 0.995 & 0.105\% & 7.91 & 0.314\% \\
    Global mask (aggressive) & 0.01 & 1.002 & 0.092\% & 4.08 & 0.144\% \\
                  & 0.03 & 0.999 & 0.114\% & 6.70 & 0.282\% \\
                  & 0.05 & 0.993 & 0.116\% & 8.12 & 0.336\% \\
    Speedy-Splat  & 0.01 & 1.001 & 0.089\% & 3.71 & 0.135\% \\
                  & 0.03 & 0.998 & 0.104\% & 5.82 & 0.210\% \\
    MaskGaussian  & 0.01 & 1.002 & 0.083\% & 3.99 & 0.124\% \\
                  & 0.03 & 1.001 & 0.081\% & 5.86 & 0.230\% \\
    \bottomrule
  \end{tabular*}
\end{table}

\begin{table*}[tp]
  \centering
  \omegatablestyle
  \caption{Temporal stability by scene at $\lambda=0.03$ on short camera paths. Group headings denote the starting points. Diff.\ ratio is relative to the corresponding K+ft; Visible is the share of pixels with a pop above $5/255$.}
  \label{tab:supp_temporal_per_scene}
  \begin{tabular*}{\linewidth}{@{\extracolsep{\fill}}l rr rr rr rr@{}}
    \toprule
     & \multicolumn{2}{c}{Knee} & \multicolumn{2}{c}{Aggressive} & \multicolumn{2}{c}{Speedy-Splat} & \multicolumn{2}{c}{MaskGaussian} \\
    \cmidrule(lr){2-3}\cmidrule(lr){4-5}\cmidrule(lr){6-7}\cmidrule(lr){8-9}
    Scene & Diff.\ ratio & Visible (\%) & Diff.\ ratio & Visible (\%) & Diff.\ ratio & Visible (\%) & Diff.\ ratio & Visible (\%) \\
    \midrule
    Bicycle & 1.000 & 0.309 & 0.998 & 0.299 & 1.000 & 0.251 & 1.006 & 0.282 \\
    Flowers & 1.010 & 0.492 & 1.006 & 0.474 & 1.003 & 0.448 & 1.007 & 0.495 \\
    Garden & 0.997 & 0.255 & 0.996 & 0.311 & 0.999 & 0.223 & 0.999 & 0.181 \\
    Stump & 1.004 & 0.255 & 1.003 & 0.293 & 1.004 & 0.280 & 1.005 & 0.311 \\
    Treehill & 0.998 & 0.387 & 0.996 & 0.309 & 0.992 & 0.351 & 1.002 & 0.362 \\
    Bonsai & 1.001 & 0.035 & 0.996 & 0.052 & 0.993 & 0.039 & 0.995 & 0.049 \\
    Counter & 0.997 & 0.074 & 0.995 & 0.087 & 0.996 & 0.073 & 0.998 & 0.061 \\
    Kitchen & 0.990 & 0.151 & 0.991 & 0.161 & 1.002 & 0.126 & 0.992 & 0.105 \\
    Room & 0.998 & 0.010 & 0.997 & 0.011 & 0.998 & 0.009 & 0.999 & 0.007 \\
    Truck & 0.998 & 0.181 & 0.998 & 0.169 & 1.001 & 0.146 & 1.000 & 0.125 \\
    Train & 1.003 & 0.159 & 0.998 & 0.301 & 0.997 & 0.091 & 1.003 & 0.261 \\
    DrJohnson & 1.008 & 0.834 & 1.007 & 1.094 & 0.994 & 0.616 & 1.001 & 0.694 \\
    Playroom & 0.996 & 0.111 & 0.999 & 0.100 & 1.000 & 0.081 & 1.007 & 0.054 \\
    \bottomrule
  \end{tabular*}
\end{table*}

Hard per-view decisions can switch Gaussian primitives on and off along a camera path.
\Cref{tab:supp_temporal} compares \paper with K+ft on the same short camera paths. For each scene, we sample eight pairs of adjacent test cameras and take 30 steps over the first fifth of each path.
The frame difference is the mean absolute RGB difference between successive renders, averaged over steps. The table reports its ratio to the corresponding value for K+ft.
At each step, we define the gate flip rate as the share of primitives in the current view frustum whose hard gate changes state relative to the previous step.
To isolate the effect of gate flips on pixels, we render the current camera twice, once with its own gate decisions and once with the previous step's decisions. We call the channel-averaged absolute RGB difference at each pixel the \emph{pop} and count it as visible above $5/255$ on the 0--1 scale.
The frame difference of \paper stays within $1\%$ of K+ft, and the share of pixels whose pop exceeds the visibility threshold stays below $0.35\%$ on average; the worst scene is DrJohnson, up to about $1.1\%$. \Cref{tab:supp_temporal_per_scene} gives the values by scene at $\lambda=0.03$.
PUP 3D-GS and GHAP + \paper ($50\%$ and $30\%$) stay in the same range: frame-difference ratios of $1.000$--$1.003$ and $0.11$--$0.26\%$ visible pops at $\lambda=0.03$.

Other methods that select primitives per view switch as well. On the same paths, Seele changes its group in $1.4\%$ of the steps, with $0.16\%$ visible pops; with \paper on each group, the gate flips add to the group changes, and visible pops reach $0.42\%$, about the sum of the two ($0.25\%$ for \paper alone); FLoD in selective mode changes its selected primitive set in $99\%$ of the steps, with $0.29\%$ visible pops; Octree-GS changes at least one anchor's selection in $65\%$ of the steps, with $0.005\%$ visible pops. For the latter two methods, \cref{tab:supp_temporal_methods} reports the mean fraction of objects that change selection per step. Methods that remove primitives from the model, such as PUP 3D-GS and GHAP alone, render the same model in every frame and do not switch.

\subsubsection{Sensitivity tests and per-view timing}
\label{sec:supp_robust}
\paragraph{Seeds.}
Over three fine-tuning seeds on Global mask (knee) + \paper at $\lambda = 0.01$, the mean change in PSNR over K+ft is $-0.014$\,dB, with a mean per-scene standard deviation of $0.021$\,dB.
At $\lambda=0.03$ the mean per-scene standard deviation is $0.045$\,dB for Global mask (knee) and $0.027$\,dB for MaskGaussian, at most $0.16$ and $0.06$\,dB on one scene.
\paragraph{Gate precision.}
Storing the four gate scalars in 16-bit floats or 8-bit integers instead of 32-bit floats halves or quarters their storage. At $\lambda=0.03$, 8-bit gates change PSNR by less than $0.001$\,dB and tile work by less than $0.01\%$, and flip $0.13\%$ of the gate decisions in the test views.
\paragraph{Timing noise.}
We use an A/A test to measure timing noise: we take the ratio of two timings of the same ungated rendering setup. The mean ratio is $1.000$--$1.001$ on gsplat, with single scenes within $0.9983$--$1.0074$, and $1.0003$ on HiGS, with single scenes within $0.991$--$1.009$.
\paragraph{Per-view speedup.}
\begin{figure*}[tp]
  \centering
  \includegraphics[width=\linewidth]{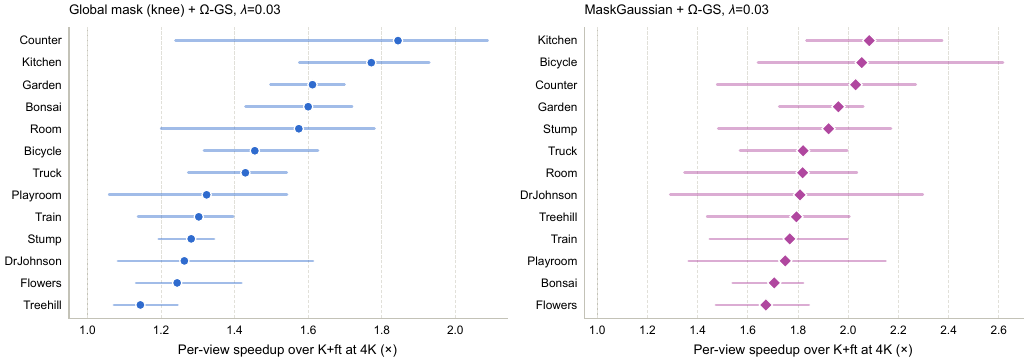}
  \caption{Per-view speedup over K+ft at 4K on gsplat at $\lambda = 0.03$. The line spans the slowest-to-fastest test view of each scene, and the marker is the median.}
  \label{fig:supp_perview}
\end{figure*}

At 4K, $20$ of $5670$ combinations of model and view are slower with the gate, the lowest at $0.934\times$.
\Cref{fig:supp_perview} shows the spread over views at $\lambda = 0.03$ for both starting points: every one of the $378$ test views is faster, by at least $1.06\times$ for Global mask (knee) + \paper and $1.29\times$ for MaskGaussian + \paper.

\paragraph{Slowest view.}
For Global mask (knee) + \paper at $\lambda = 0.05$, the slowest test view of each scene takes on average $2.97$\,ms with K+ft and $1.89$\,ms with the gate at 4K, a ratio of $1.56\times$ averaged over scenes and at least $1.18\times$ on every scene; at 8K the times are $9.40$ and $5.95$\,ms ($1.57\times$, at least $1.20\times$). With the gate, no scene has a test view slower than $2.18$\,ms at 4K.
\paragraph{Sensitivity.}
On the four parameter-evaluation scenes (\cref{sec:supp_setup}), starting from the Global mask (knee) models of the main experiment, we compare each variant with the main training settings at the same $\Delta$PSNR relative to K+ft, scene by scene.
Changing the final temperature $\tau_1$ to $0.01$ or $0.05$, the fraction of steps using soft gates to $0.6$ or $0.9$, or the cost to the tile-work variant in \cref{sec:supp_cost}, or doubling the gate learning rate, moves the speedup by at most $0.03\times$ on average, within the variation between seeds (up to $0.05\times$ on average and $0.11\times$ on a single scene).
Halving the gate learning rate lowers it by $0.05$--$0.07\times$, slightly more than the variation between seeds.
Because these scenes were used to choose the settings, all results in the main paper come from the main experiment instead.

\subsubsection{Fewer training views and camera displacement}
\label{sec:supp_coverage}
The gate learns activation directions from the training views. We test sensitivity to the coverage of these views in two ways.

\paragraph{Fewer training views.}
\begin{table}[tbp]
  \centering
  \omegatablestyle
  \caption{Fewer training views, mean over 13 scenes at $\lambda=0.03$. Changes are PSNR in dB relative to K+ft trained on all views; the last column compares \paper with K+ft trained on the same views.}
  \label{tab:supp_sparse}
  \begin{tabular*}{\linewidth}{@{\extracolsep{\fill}}lccc@{}}
    \toprule
    Training views & K+ft & \paper & \paper $-$ K+ft \\
    \midrule
    All & 0 & $-0.20$ & $-0.20$ \\
    Every second & $-0.29$ & $-0.75$ & $-0.45$ \\
    Every fourth & $-0.96$ & $-1.87$ & $-0.91$ \\
    \bottomrule
  \end{tabular*}
\end{table}

From the same Global mask (knee) starting model, we fine-tune \paper and K+ft on every second or every fourth training view of the 13 scenes and evaluate on the same test views.
The gap between \paper and K+ft trained on the same views grows from $0.20$\,dB with all views to $0.45$\,dB with half and $0.91$\,dB with a quarter in these fine-tuning tests (\cref{tab:supp_sparse}).

\paragraph{Cameras moved away from the training views.}
\begin{figure*}[tp]
  \centering
  \includegraphics[width=\linewidth]{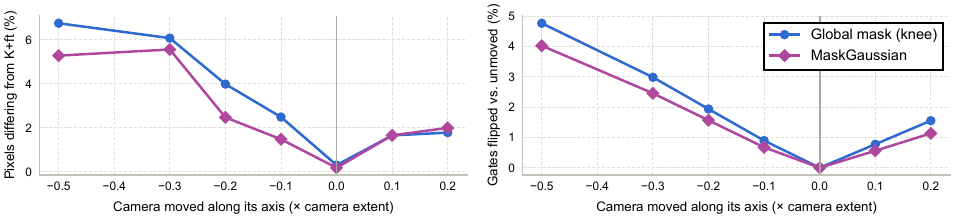}
  \caption{Cameras moved along their optical axes (negative is backward), eight training cameras per scene, mean over 13 scenes at $\lambda=0.03$. Left: share of pixels where \paper differs from K+ft by more than $0.1$. Right: share of gates that change state relative to the unmoved camera.}
  \label{fig:supp_dolly}
\end{figure*}

We move eight training cameras of each scene along their optical axes by up to $0.5$ of the camera extent (\cref{fig:supp_dolly}).
At the training positions, $0.3\%$ of the pixels of \paper differ from K+ft by more than $0.1$. Moving the camera changes which gates are open by up to $4.8\%$ and raises this share to $2.5\%$ at $0.1$ of the extent backward and $6.8\%$ at $0.5$; moving forward by $0.2$ raises it to $1.8\%$. Over the test views, the views farthest in angle from any training view lose $0.31$\,dB against K+ft, against $0.15$\,dB for the closest quarter.
These results characterize sensitivity to the viewing directions covered during fine-tuning and to camera displacement from the training positions.

\subsubsection{PSNR changes by image region}
\label{sec:supp_region}
\begin{table}[tbp]
  \centering
  \omegatablestyle
  \caption{PSNR change of \paper at $\lambda=0.03$ relative to K+ft by image region, mean over 13 scenes. Share is the share of pixels in the region.}
  \label{tab:supp_region}
  \begin{tabular*}{\linewidth}{@{\extracolsep{\fill}}lccc@{}}
    \toprule
    Region & Share & Global mask (knee) & MaskGaussian \\
    \midrule
    All pixels & $100\%$ & $-0.20$ & $-0.13$ \\
    Edges & $20\%$ & $-0.11$ & $-0.08$ \\
    Depth discontinuities & $10\%$ & $-0.06$ & $-0.03$ \\
    Flat regions & $41\%$ & $-0.32$ & $-0.19$ \\
    \bottomrule
  \end{tabular*}
\end{table}

We compute the PSNR change of \paper at $\lambda=0.03$ in edge, flat, and depth-discontinuity regions of every test view (\cref{tab:supp_region}). Edges and flat regions use GT image gradients at or above the 80th percentile and at or below the 40th percentile, respectively. Depth discontinuities use the top tenth of the K+ft expected-depth gradient magnitude normalized by depth. These regions may overlap and do not partition the image.
Edges lose $0.11$\,dB and depth discontinuities $0.06$\,dB; flat regions lose $0.32$\,dB.
The measured PSNR decrease is therefore smaller at edges and depth discontinuities than in flat regions.

\section{Hardware and resource experiments}
\label{sec:supp_hardware_resources}

\subsection{Resource-limited GPU}
\label{sec:supp_laptop}
\begin{figure*}[tp]
  \centering
  \includegraphics[width=\linewidth]{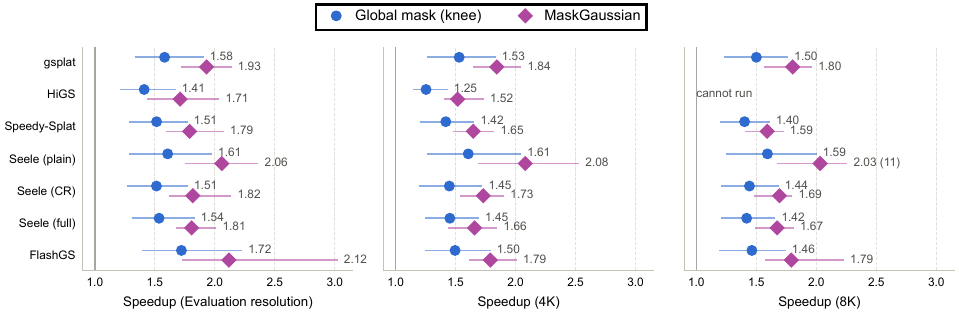}
  \caption{Speedup of \paper ($\lambda=0.03$) over K+ft on an RTX 3070 Ti Laptop GPU, each rasterizer with and without the gate, mean over 13 scenes, at the evaluation resolution, 4K, and 8K. Lines span the per-scene range; parentheses give the number of scenes where it is below 13. HiGS cannot render 8K.}
  \label{fig:supp_laptop}
\end{figure*}

\begin{table*}[tbp]
  \centering
  \omegatablestyle
  \caption{Speedup of \paper over K+ft on an RTX 3070 Ti Laptop GPU, mean over 13 scenes, each rasterizer with and without the gate. HiGS cannot render 8K (--, \cref{tab:supp_higs_smem}). $^\S$11 scenes; on DrJohnson and Bicycle, Seele (plain) exceeds the 8\,GB memory at 8K.}
  \label{tab:supp_laptop}
  \begin{tabular*}{\linewidth}{@{\extracolsep{\fill}}l ccc ccc@{}}
    \toprule
    & \multicolumn{3}{c}{Global mask (knee)} & \multicolumn{3}{c}{MaskGaussian} \\
    \cmidrule(lr){2-4}\cmidrule(l){5-7}
    Rasterizer, $\lambda$ & Eval. & 4K & 8K & Eval. & 4K & 8K \\
    \midrule
    gsplat, 0.01 & 1.28$\times$ & 1.24$\times$ & 1.23$\times$ & 1.49$\times$ & 1.43$\times$ & 1.41$\times$ \\
    gsplat, 0.03 & 1.58$\times$ & 1.53$\times$ & 1.50$\times$ & 1.93$\times$ & 1.84$\times$ & 1.80$\times$ \\
    HiGS, 0.01 & 1.21$\times$ & 1.15$\times$ & -- & 1.40$\times$ & 1.31$\times$ & -- \\
    HiGS, 0.03 & 1.41$\times$ & 1.25$\times$ & -- & 1.71$\times$ & 1.52$\times$ & -- \\
    Speedy-Splat, 0.01 & 1.25$\times$ & 1.19$\times$ & 1.18$\times$ & 1.42$\times$ & 1.34$\times$ & 1.31$\times$ \\
    Speedy-Splat, 0.03 & 1.51$\times$ & 1.42$\times$ & 1.40$\times$ & 1.79$\times$ & 1.65$\times$ & 1.59$\times$ \\
    Seele (plain), 0.01 & 1.28$\times$ & 1.27$\times$ & 1.27$\times$ & 1.55$\times$ & 1.56$\times$ & 1.53$\times$$^\S$ \\
    Seele (plain), 0.03 & 1.61$\times$ & 1.61$\times$ & 1.59$\times$ & 2.06$\times$ & 2.08$\times$ & 2.03$\times$$^\S$ \\
    Seele (CR), 0.01 & 1.26$\times$ & 1.22$\times$ & 1.21$\times$ & 1.45$\times$ & 1.39$\times$ & 1.38$\times$ \\
    Seele (CR), 0.03 & 1.51$\times$ & 1.45$\times$ & 1.44$\times$ & 1.82$\times$ & 1.73$\times$ & 1.69$\times$ \\
    Seele (full), 0.03 & 1.54$\times$ & 1.45$\times$ & 1.42$\times$ & 1.81$\times$ & 1.66$\times$ & 1.67$\times$ \\
    FlashGS, 0.01 & 1.39$\times$ & 1.25$\times$ & 1.22$\times$ & 1.62$\times$ & 1.43$\times$ & 1.40$\times$ \\
    FlashGS, 0.03 & 1.72$\times$ & 1.50$\times$ & 1.46$\times$ & 2.12$\times$ & 1.79$\times$ & 1.79$\times$ \\
    \bottomrule
  \end{tabular*}
\end{table*}

The main timings use an RTX 5090. We ask whether the speedup of \paper carries over to a GPU with less memory and compute.
We time the same 13-scene models on an RTX 3070 Ti Laptop GPU (8\,GB) with every rasterizer of the main paper, each with and without the gate, Global mask (knee) and MaskGaussian at $\lambda=0.01$ and $0.03$, at the evaluation resolution, 4K, and 8K.
Each ratio comes from a palindromic timing of the ungated and gated renders in one process, as on the RTX 5090. A/A tests before and after each rasterizer give $0.998$--$1.001$ on average and $0.995$--$1.006$ per scene at the evaluation resolution and 4K. At 8K, the corresponding ranges are $0.998$--$1.001$ and $0.990$--$1.014$.
FlashGS preallocates its buffers for the largest expected frame, so on this card we cap them at $2^{24}$--$2^{25}$ entries per frame, and at $2^{25}$--$2^{26}$ at 8K.

\Cref{fig:supp_laptop} and \cref{tab:supp_laptop} give the speedups.
At $\lambda=0.03$ and the evaluation resolution, \paper speeds up Global mask (knee) by $1.41$--$1.72\times$ and MaskGaussian by $1.71$--$2.12\times$ across the six rasterizers; with gsplat, K+ft renders at 249 and 141\,FPS and the gated models at 384 and 269\,FPS.
These speedups exceed those on the RTX 5090 at the same resolution (gsplat: $1.28\times$ and $1.64\times$), because the fixed per-frame overhead takes a smaller share of the frame time on the slower GPU (\cref{sec:supp_cost}).
At 4K they stay at $1.25$--$1.61\times$ and $1.52$--$2.08\times$, and at 8K at $1.40$--$1.59\times$ and $1.59$--$2.03\times$. Seele (full), which renders each view with the group model that Seele assigns to it, gains $1.54\times$ and $1.45\times$ from Global mask (knee) and $1.81\times$ and $1.66\times$ from MaskGaussian at the evaluation resolution and 4K.

\subsection{Memory and training time}
\label{sec:supp_memory_time}
\begin{table}[tbp]
  \centering
  \omegatablestyle
  \caption{Peak GPU memory (GB, mean and maximum over 13 scenes) on an A100 80\,GB GPU and training time (s) on an RTX 5090, Global mask (knee) at $\lambda=0.03$. Rendering memory uses the Python path that evaluates gates and copies the kept primitives; in-kernel memory is reported in the text. Training times count the training loop and the gate initialization of \paper, and the training loop of PUP 3D-GS and GHAP (keeping $50\%$ / $30\%$), which includes their pruning step; Seele fine-tunes 24 groups for 1,000 steps each.}
  \label{tab:supp_memory_time}
  \begin{tabular*}{\linewidth}{@{\extracolsep{\fill}}lcc@{}}
    \toprule
    Peak memory & K+ft & \paper \\
    \midrule
    Training, mean (max) & 1.84 (3.25) & 1.92 (3.44) \\
    Rendering, mean (max) & 0.50 (1.20) & 0.58 (1.43) \\
    \bottomrule
  \end{tabular*}

  \vspace{4pt}
  \begin{tabular*}{\linewidth}{@{\extracolsep{\fill}}lccccc@{}}
    \toprule
    Training time & Ungated & \paper & PUP & GHAP & Seele \\
    \midrule
    Garden & 71 & 75 & 82 / 70 & 86 / 78 & 257 \\
    Truck & 49 & 57 & 47 / 46 & 48 / 46 & 220 \\
    DrJohnson & 48 & 56 & 67 / 60 & 69 / 67 & 219 \\
    Mean of 13 scenes & 51 & 60 & 72 / 68 & 76 / 73 & 222 \\
    \bottomrule
  \end{tabular*}
\end{table}

The gate adds four scalars per Gaussian primitive, so its storage grows with the model: from 188 to 200\,MB for Global mask (knee) (\cref{tab:compare}). Deleting the primitives that stay closed in every training view brings it back below K+ft (\cref{sec:supp_delete}).
\Cref{tab:supp_memory_time} reports peak GPU memory on an A100 80\,GB GPU and training time on an RTX 5090, with Global mask (knee) + \paper at $\lambda=0.03$ and its K+ft. Rendering memory here uses the Python path that evaluates gates and copies the kept primitives.
Each memory case runs in its own process; training runs 300 steps with soft gates and includes everything the training loop holds, including the training images, and rendering covers all test views.
\paper raises peak training memory by $3.9\%$ on average and by at most $6.0\%$ on one scene. On this Python rendering path, where the model itself takes most of the memory, evaluating the gates and gathering the kept primitives raises the peak by $12\%$ on average and by at most $32\%$, to at most $1.43$\,GB.
For training time, we time the training loop of \paper and of the same number of ungated steps on all 13 scenes, alternating the two in one process (\paper, ungated, ungated, \paper) and averaging each pair, with nothing else on the GPU.
For Seele, we time fine-tuning of its 24 groups for 1,000 steps each, as in \cref{sec:supp_equal_steps}; grouping, export, and evaluation are excluded.
PUP 3D-GS and GHAP run their own code from the same K+ft for 5,000 steps, keeping $50\%$ and $30\%$; we count their training loop, which includes PUP's Fisher scoring and GHAP's sampling, with in-loop evaluation turned off.
All training times in this comparison are measured on an RTX 5090 and cover all 13 scenes.
\paper takes $1.16\times$ the time of the same number of ungated steps from Global mask (knee), $1.05$--$1.23\times$ per scene, and $1.10\times$ from MaskGaussian, $0.99$--$1.19\times$ per scene.
PUP 3D-GS takes $1.22\times$ and $1.14\times$ the time of \paper (keeping $50\%$ and $30\%$), and GHAP $1.29\times$ and $1.23\times$; per scene, both range from $0.8\times$ to $1.9\times$. Seele's group fine-tuning takes $3.4$--$4.0\times$ the time of \paper.

The rendering memory above uses the Python path, which evaluates the gates and then copies the kept primitives. The in-kernel gate of the main paper skips closed primitives inside the rasterizer instead, so it needs no copy and fewer primitive--tile pairs are sorted.
Measured on the RTX 5090 with gsplat on four scenes chosen to cover all three datasets and both outdoor and indoor capture (Bicycle and Room from Mip-NeRF 360, Truck from Tanks\&Temples, Playroom from Deep Blending), the memory that a frame allocates beyond the stored model falls with \paper at $\lambda=0.03$ from $0.091$ to $0.058$\,GB at the evaluation resolution, from $0.294$ to $0.242$\,GB at 4K, and from $0.969$ to $0.854$\,GB at 8K.

\section{Other}
\label{sec:supp_other}

\subsection{Rasterizer fixes for third-party code}
\label{sec:supp_patches}
Two rasterizers fail on our hardware without changes. We describe the cause
and our fix for each; all patches will be released with our code.

\paragraph{Speedy-Splat: inconsistent tile enumeration.}
\begin{table}[tbp]
  \centering
  \omegatablestyle
  \caption{Speedy-Splat before and after the fix. Fixed counts the test views
    rendered without error. Across these cases, the two passes disagree on 9
    frames, each by one primitive--tile pair, and images differ only on such
    frames. The subset case renders, in each view, the primitives that the
    gate keeps.}
  \label{tab:supp_patch_speedy}
  \begin{tabular*}{\linewidth}{@{\extracolsep{\fill}}lccc@{}}
    \toprule
    \multicolumn{4}{@{}l}{\emph{Cases that crash the official build (RTX 5090)}} \\
    Case & Views & Official & Fixed \\
    \midrule
    MaskGaussian, Playroom, 4K & 29 & crash & 29/29 \\
    MaskGaussian, Playroom, 8K & 29 & crash & 29/29 \\
    MaskGaussian, Counter, 8K & 30 & crash & 30/30 \\
    Knee $\lambda$=0.01 subset, Truck, 8K & 32 & crash & 32/32 \\
    \midrule
    \multicolumn{4}{@{}l}{\emph{Change in frame time, fixed over official}} \\
    Case & Official & Gated & A/A \\
    \midrule
    Truck, 4K (RTX 3070 Ti) & $-2.3\%$ & $-2.4\%$ & $\pm0.03\%$ \\
    Room, 4K (RTX 3070 Ti) & $-2.1\%$ & $-2.1\%$ & $\pm0.03\%$ \\
    Bicycle, eval. (RTX 3070 Ti) & $-0.1\%$ & $-0.1\%$ & $\pm0.03\%$ \\
    13 scenes, 4K (RTX 5090) & $-0.5\%$ & $-0.5\%$ & $\pm0.05\%$ \\
    \bottomrule
  \end{tabular*}
\end{table}

Like 3DGS, Speedy-Splat sorts one key per pair of a Gaussian primitive and a
tile it overlaps; the key holds the tile index in its upper 32 bits and the
depth in its lower 32 bits. Its tighter tile test enumerates these tiles
twice. In \texttt{preprocessCUDA}, \texttt{duplicateToTilesTouched} runs with
a null key array and only counts the tiles of primitive $i$; a prefix sum
over the counts gives each primitive the span $[o_{i-1}, o_i)$ of the key
array. In \texttt{duplicateWithKeys}, the same function runs again and writes
one key per tile from $o_{i-1}$ onward, without checking the end of the span.
Both passes evaluate the same floating-point ellipse--tile test, but in two
compilation units, where the compiler can contract and reorder the arithmetic
differently. When an ellipse is nearly tangent to a tile border, the two
passes can then disagree by a tile.
If the writing pass finds more tiles, it overwrites the first keys of the next
primitive, or writes past the array for the last one. If it finds fewer, the
end of the span keeps whatever the caching allocator left there. After
sorting, \texttt{identifyTileRanges} reads the upper 32 bits of each key as a
tile index and writes \texttt{ranges[tile]}; a stale key gives an index past
the tile grid, and the write is out of bounds. Whether this crashes depends on
the stale memory, so the official build fails only on some views, mostly at
4K and 8K on the RTX 5090.
We change only the writing pass. \texttt{duplicateWithKeys} passes the span
end $o_i$ to the enumeration, which caps each row of tiles so that writing
stops at $o_i$ and returns where it stopped. Any remaining slots receive the
key of a sentinel tile, \texttt{grid.x * grid.y}, one past the last real tile.
The sort width, $32$ bits plus the bit length of the tile count, can hold this
index, so these keys sort after all real tiles, and the rasterizer never
renders the sentinel tile. The counting pass is unchanged and compiles to
identical machine code. Wherever the two passes agree, the fixed rasterizer is
bit-identical to the official one; on the RTX 5090, every frame whose image
differs is one where the passes disagree. With the fix, no tested configuration
crashes, and compute-sanitizer reports no errors. Outside the mismatched frames,
the fix changes no image, but the capped
loop compiles to a faster key-writing kernel ($0.70$ instead of $0.86$\,ms on
Truck at 4K), so the frame time drops slightly (\cref{tab:supp_patch_speedy}).
The gated build drops by the same amount, and we use the fixed build for both
the reference and the gated timings of Speedy-Splat, so the reported speedup
compares two builds with the same fix.

\paragraph{FlashGS: off-by-one in the software pipeline.}
\begin{table}[tbp]
  \centering
  \omegatablestyle
  \caption{FlashGS before and after the fix on the RTX 5090. Frame-time
    changes are fixed over official, averaged over the scenes where the
    official build runs; the gsplat column is the change of the gsplat
    reference timed in the same runs, which bounds the timing noise. The fixed
    build also renders all MaskGaussian and Speedy-Splat models, and its images
    match gsplat at $46.8$\,dB mean PSNR, against $28.65$\,dB for one Treehill
    view with the official build.}
  \label{tab:supp_patch_flashgs}
  \begin{tabular*}{\linewidth}{@{\extracolsep{\fill}}lcccc@{}}
    \toprule
    & \multicolumn{2}{c}{Knee models rendered} & \multicolumn{2}{c}{Change in frame time} \\
    \cmidrule(lr){2-3}\cmidrule(l){4-5}
    Resolution & Official & Fixed & FlashGS & gsplat \\
    \midrule
    Eval. & 11/13 & 13/13 & $-0.04\%$ & $+0.4\%$ \\
    4K    & 8/13  & 13/13 & $+0.08\%$ & $+0.5\%$ \\
    8K    & 7/13  & 13/13 & $+0.02\%$ & $+0.3\%$ \\
    \bottomrule
  \end{tabular*}
\end{table}

FlashGS renders a tile with a warp that prefetches the next primitives while
it composites the current ones. At the start of \texttt{renderCUDA}, each lane
chooses an address and loads one word: lanes 0 and 4 load the indices of
primitives $2$ and $3$ of the tile's list, and the other lanes load feature
words of primitive $0$ (lanes with bit 2 clear) or primitive $1$ (lanes with
bit 2 set). The load is guarded by the correct bounds,
\texttt{point\_id + 0 < range.y} and \texttt{point\_id + 1 < range.y}, but the
branches that set the address require \texttt{point\_id + 1} and
\texttt{point\_id + 2}. In a tile with exactly one primitive, the lanes for
primitive $0$ skip the address assignment yet still load; in a tile with two
primitives, the lanes for primitive $1$ do the same. These lanes dereference an
uninitialized register. On the RTX 3070 Ti Laptop GPU, the address stays in
bounds and produces wrong pixels (one Treehill view reaches only
$28.65$\,dB against gsplat); on the RTX 5090, it causes an illegal memory
access. We change the two address conditions to \texttt{point\_id + 0} and
\texttt{point\_id + 1}, matching the load guards (base commit cdfc4e4).
Where the official build runs, the fix leaves the frame time unchanged within
timing noise, and every model now renders (\cref{tab:supp_patch_flashgs}).

\subsection{Unavailable results}
\label{sec:supp_missing}
\noindent\begin{minipage}{\columnwidth}
  \centering
  \omegatablestyle
  \captionof{table}{Shared memory per thread block of the HiGS binning kernel (commit 512d366), computed from its source as $8$ bytes per macro tile, over the 13 scenes. The per-block limit of the RTX 5090 is $99$\,KB.}
  \label{tab:supp_higs_smem}
  \begin{tabular*}{\linewidth}{@{\extracolsep{\fill}}lccc@{}}
    \toprule
    Resolution & Macro tiles & Shared memory (KB) & Within limit \\
    \midrule
    Eval.  & 288--825       & 2.3--6.4     & yes \\
    2.5K   & 1800--2160     & 14.1--16.9   & yes \\
    4K     & 4020--4860     & 31.4--38.0   & yes \\
    8K     & 16080--19320   & 125.6--150.9 & no \\
    \bottomrule
  \end{tabular*}
\end{minipage}\par

\medskip
\noindent\begin{minipage}{\columnwidth}
  \centering
  \omegatablestyle
  \captionof{table}{Table cells that are missing or cover fewer scenes, with their cause.}
  \label{tab:supp_missing}
  \begin{tabular*}{\linewidth}{@{\extracolsep{\fill}}>{\raggedright\arraybackslash}p{0.17\linewidth}>{\raggedright\arraybackslash}p{0.2\linewidth}>{\raggedright\arraybackslash}p{0.40\linewidth}>{\raggedright\arraybackslash}p{0.15\linewidth}@{}}
    \toprule
    Table & Cells & Cause & Status \\
    \midrule
    \multicolumn{4}{@{}l}{\emph{Hardware or data limit}} \\
    \Cref{tab:supp_rasterizers,tab:supp_kernel_maskgs,tab:supp_absolute,tab:supp_laptop} & HiGS, 8K & Binning exceeds the per-block shared memory (\cref{tab:supp_higs_smem}). & Cannot run \\
    High-res. refit & Tanks\&Temples, Deep Blending & No complete higher-resolution image set is available, so only the nine Mip-NeRF 360 scenes are refit. & Not run \\
    \Cref{tab:supp_lod} & FLoD, 4K (12 scenes) & One scene exceeds the 8\,GB memory of the laptop GPU on which FLoD runs. & Scene excluded \\
    \Cref{tab:supp_laptop} & Seele (plain), MaskGaussian, 8K (11 scenes) & On DrJohnson and Bicycle the frame exceeds the 8\,GB memory of the laptop GPU. & Scenes excluded \\
    \midrule
    \multicolumn{4}{@{}l}{\emph{Not comparable}} \\
    \Cref{tab:supp_lambda} & $\lambda=0.05$, eval.\ and 8K (12 scenes) & \paper is faster than the fastest further-pruning point on one scene (Train at the evaluation resolution, Stump at 8K), so that curve cannot be interpolated at its speed. & Scene excluded \\
    \Cref{tab:supp_variants} & Straight-through gate, $\lambda=0.03$, equal-work gap & The variant removes more work than any point of the main curve, so the curve cannot be interpolated at its work. & Not comparable \\
    \bottomrule
  \end{tabular*}
\end{minipage}\par

Some table cells are empty (``-'' or ``--'') because a run could not be completed on our hardware or software. \Cref{tab:supp_missing} lists each case with its cause; settings that we chose not to run are not listed.

HiGS cannot render at 8K. Its binning kernel groups $8\times4$ tiles into a macro tile, which covers $64\times32$ pixels with our $8\times8$-pixel tiles, and keeps two 4-byte counters per macro tile in the shared memory of one thread block. The requirement grows with image area and exceeds the per-block limit at 8K (\cref{tab:supp_higs_smem}).

\makeatletter\ifx\@deferlist\@empty\else\clearpage\fi\makeatother

\end{document}